\documentclass{article}

\usepackage{amsmath,amssymb,amsfonts}
\usepackage{tabularx}
\usepackage{array}
\usepackage{booktabs}
\usepackage{adjustbox}
\usepackage{graphicx}
\usepackage{booktabs}
\usepackage{multirow}
\usepackage{subcaption}
\usepackage{float}

\usepackage{microtype}
\usepackage{enumitem}

\usepackage{xcolor}
\definecolor{steelblue}{RGB}{70,130,180}

\usepackage{hyperref}

\usepackage[preprint]{icml2027}

\hypersetup{
    colorlinks=true,
    linkcolor=red,
    citecolor=steelblue,
    urlcolor=steelblue,
    filecolor=steelblue
}

\icmltitlerunning{Energy Neurons}

\setlist[itemize]{leftmargin=*,nosep}

\begin{document}

\twocolumn[
    \icmltitle{Energy Neurons: Learning with Adaptive Internal Energy Landscapes}

    \begin{icmlauthorlist}
        \icmlauthor{Maksim A Kazanskii}{ind}
    \end{icmlauthorlist}

    \icmlaffiliation{ind}{Independent Researcher}

    \icmlcorrespondingauthor{Maksim Kazanskii}
                            {mkazanskii@gmail.com}

    \icmlkeywords{
        Energy-Based Models,
        Hebbian Plasticity,
        Backpropagation,
        Continual Learning,
        Associative Memory
    }

    \vskip 0.3in
]

\printAffiliationsAndNotice{}

\begin{abstract}
	Conventional artificial neurons primarily encode
	learned information in network connections.
	We introduce Energy Neurons, computational units
	that acquire and retrieve associative memories
	through adaptive internal energy landscapes while
	remaining compatible with backpropagation.
	Individual neurons achieve perfect replay-free
	retrieval of sequentially acquired memories under
	controlled perturbations in both synthetic and
	natural-image representation spaces.
	We show that functional memory capacity depends
	not only on the number of stored components but
	also on the geometry of the energy landscape.
	When integrated into feedforward networks,
	Energy Neurons improve classification accuracy
	in narrow networks on Two Spirals and maintain
	comparable performance on Fashion-MNIST.
	At the reference storage budget of $256$~KiB,
	distributed Energy Neurons achieve the highest mean
	instance retrieval accuracy on Omniglot and gallery-free
	recovery rate on CIFAR-100 among the evaluated methods,
	with additional advantages in reconstruction and retention
	on CIFAR-100.
	Despite increased computational cost, these results
	demonstrate the potential of combining associative
	memory within individual neurons with
	gradient-based network learning.
\end{abstract}

\section{Introduction}
\label{sec:introduction}

Local plasticity and collective neural dynamics
have long inspired computational models of
learning and memory
\citep{hebb1949organization,hopfield1982}.
In conventional artificial neural networks,
learning primarily occurs through changes in
connection weights, while individual neurons
typically lack explicit associative memory.
Associative memory is instead commonly implemented
through collective network dynamics or dedicated
memory structures.

An alternative is to equip individual neurons
with their own adaptive associative memories.
This raises several questions: how much information
can an individual computational unit retain,
how does its internal memory influence computation,
and what can be gained by distributing memory
across such units? Addressing these questions
requires a neuronal architecture that supports
local memory acquisition while remaining compatible
with gradient-based network learning.

We introduce \emph{Energy Neurons}, computational
units whose internal states evolve within adaptive
Gaussian energy landscapes. Novelty-driven component
allocation and Hebbian reinforcement allow individual
neurons to acquire memories through experience.
The resulting landscapes can contain multiple stable
attractors, allowing neuronal responses to depend
on both current inputs and previously acquired
memories. Local plasticity adapts the internal
landscapes, while backpropagation optimizes the
connections between neurons.

We investigate Energy Neurons at three levels:

\begin{itemize}
	
	\item \textbf{Individual associative memory.}
	We characterize attractor formation, memory
	capacity, and robustness within individual
	neurons, demonstrating perfect replay-free
	retrieval of sequentially acquired memories
	under controlled perturbations in synthetic
	and natural-image representation spaces.
	We distinguish structural, attractor, and
	functional memory capacity, showing how
	attractor merging and insufficient component
	allocation can limit reliable retrieval.
	
	\item \textbf{Integration with backpropagation.}
	We investigate how internal energy landscapes
	participate in gradient-trained computation.
	Energy Neurons improve classification accuracy
	in narrow networks on Two Spirals while
	maintaining comparable performance on
	Fashion-MNIST \citep{xiao2017fashion}.
	We examine how local plasticity reorganizes
	internal attractors and how relaxation affects
	classification performance and computational
	cost.
	
	\item \textbf{Distributed continual memory.}
	We investigate how multiple Energy Neurons
	acquire and retain associative memories under
	fixed storage constraints. At the reference
	storage budget, Energy Neurons achieve the
	highest mean instance retrieval accuracy on
	Omniglot \citep{lake2015human} and gallery-free
	recovery rate on CIFAR-100
	\citep{krizhevsky2009learning} among the
	evaluated methods.
	We further examine reconstruction fidelity,
	memory retention, robustness, and the effects
	of memory partitioning and relaxation depth.
	
\end{itemize}

Energy Neurons extend the role of individual
neurons beyond input transformation by allowing
them to acquire and retrieve associative memories.
This architecture provides a way to study learning
both within individual neurons and through the
connections between them.
\section{Related Work}
\label{sec:related_work}

\paragraph{Associative memory and attractor networks.}
Classical Hopfield networks store memories through
collective recurrent dynamics
\citep{hopfield1982,hopfield1984neurons}.
Dense Associative Memory extends this framework
through nonlinear interaction energies
\citep{krotov2016dense}, while modern Hopfield
networks connect continuous associative retrieval
with attention mechanisms \citep{ramsauer2021hopfield}.
Energy Neurons instead associate an internal energy
landscape with each computational unit, allowing
individual neurons to acquire and retrieve multiple
memories without requiring a network-wide
associative energy function.

\paragraph{Flexible kernel memory.}
Flexible Kernel Memory (FKM) combines kernel-based
representations with Hopfield-like dynamics,
allowing attractors to be added, modified, and
removed online
\citep{nowicki2010flexible,nowicki2013modeling}.
FKM is particularly relevant to our approach because
of its ability to adapt continuous associative
memories. Whereas FKM constructs associative
dynamics through kernel projections involving
an inverse Gram matrix, Energy Neurons derive
relaxation dynamics directly from parameterized
Gaussian energy landscapes. Memory acquisition
and adaptation operate on individual Gaussian
components without requiring the inversion of
a Gram matrix.

\paragraph{Adaptive representations and attractor geometry.}
Gaussian basis functions have long been used for
function approximation \citep{broomhead1988},
while resource-allocating networks and Adaptive
Resonance Theory adapt their representations
in response to novel observations
\citep{platt1991resource,carpenter1987massively}.
Kernel activation functions introduce neuron-specific
nonlinearities through trainable kernel expansions
\citep{scardapane2019kafnets}.
The autonomous relaxation dynamics of Energy
Neurons are closely related to Gaussian mixture
mode-finding and mean-shift methods
\citep{carreira2000mode,carreira2007gaussian}.
Rather than directly defining neuronal outputs
through basis-function expansions, Gaussian
components in Energy Neurons jointly shape an
adaptive energy landscape. Its modes serve as
associative memories, and relaxation within this
landscape becomes part of neuronal computation.

\paragraph{Local plasticity and neural computation.}
Fast-weight networks and differentiable plasticity
combine local associative adaptation with global
gradient-based learning
\citep{ba2016fast,miconi2018differentiable}.
Memory-augmented architectures introduce explicit
memory structures alongside neural computation
\citep{graves2014neural,graves2016hybrid}.
In Energy Neurons, local plasticity acts on the
components of an internal energy landscape rather
than directly on connection weights or a separate
memory module. This allows individual neurons to
adapt their associative memories independently of
the gradient-based optimization of network
connections.

\paragraph{Energy-based and equilibrium computation.}
Equilibrium Propagation and Prospective
Configuration connect state relaxation with
synaptic learning
\citep{scellier2017equilibrium,song2024inferring}.
Deep Equilibrium Models formulate neural computation
through implicit fixed points \citep{bai2019deep}.
Energy Neurons assign a different role to relaxation:
it supports associative retrieval within individual
neurons. Local memory adaptation and task-dependent
optimization follow separate update rules, with
backpropagation operating through finite relaxation
trajectories.

\paragraph{Continual learning and memory retention.}
Continual-learning methods address forgetting
through regularization, replay, and architectural
adaptation
\citep{kirkpatrick2017overcoming,rolnick2019experience,
	rusu2016progressive,buzzega2020dark}.
Task-free approaches further consider learning
without explicit task boundaries
\citep{aljundi2019task,chrysakis2023simulating}.
Prototype-based classification methods represent
classes through stored representative vectors
\citep{mensink2013distance}.
Our focus is continual associative memory rather
than catastrophic forgetting in supervised learning.
Energy Neurons acquire memories from sequential
observations without replay, with retrieval
governed by the attractor structure of their
internal landscapes.

Energy Neurons bring together established ideas
from associative memory, local plasticity, and
energy-based computation within individual
neurons that can participate in gradient-trained
networks. A more detailed comparison with existing
architectures is provided in
Appendix~\ref{app:architecture_comparison}.
\section{Energy Neurons}
\label{sec:method}

In this section, we briefly present the mathematical
formulation of Energy Neurons, their local learning
rules, their integration into gradient-trained
networks, and their extension to distributed
associative memory. Detailed mathematical analyses,
proofs, and implementation details are provided
in the appendices.

\subsection{Internal Energy Landscape}

We consider a neuron with internal state
$z\in\mathbb{R}^d$ and autonomous energy
\begin{equation}
	E_w(z)=\frac{\kappa}{2}\|z\|^2
	-\sum_{j=1}^{M}w_j\phi_j(z),
	\label{eq:main_energy}
\end{equation}
where $M$ is the number of Gaussian components and
$\phi_j(z)=\exp(-\|z-c_j\|^2/(2\sigma^2))$.
Each Gaussian component has a center
$c_j\in\mathbb{R}^d$ and strength $w_j\geq0$.
The bandwidth $\sigma>0$ is shared within a neuron,
and $\kappa\geq0$ controls quadratic confinement.

Given an observation $u\in\mathbb{R}^d$,
the conditioned energy is
\begin{equation}
	E_w(z\mid u)=E_w(z)
	+\frac{\gamma}{2}\|z-u\|^2,
	\label{eq:main_conditioned}
\end{equation}
where $\gamma\geq0$ controls the influence of the
input, with $\gamma=0$ recovering autonomous dynamics.

The stationary condition yields the fixed-point
iteration
\begin{equation}
	z^{(t+1)}=
	\frac{
		\sum_j w_j\phi_j(z^{(t)})c_j
		+\gamma\sigma^2u
	}{
		\sum_j w_j\phi_j(z^{(t)})
		+(\kappa+\gamma)\sigma^2
	}.
	\label{eq:main_fixed_point}
\end{equation}
For $\kappa=\gamma=0$, this iteration reduces
to weighted Gaussian mean-shift dynamics
\citep{carreira2000mode,carreira2007gaussian}.
Starting from $z^{(0)}=u$, relaxation can be
performed using $T$ fixed-point iterations or
numerical minimization of the conditioned energy.
For fixed energy parameters and a positive
denominator, the fixed-point iteration in
Eq.~\eqref{eq:main_fixed_point} satisfies
\begin{equation}
	E_w(z^{(t+1)}\mid u)
	\leq E_w(z^{(t)}\mid u).
	\label{eq:main_energy_descent}
\end{equation}

Single-neuron retrieval combines conditioned
relaxation with subsequent autonomous relaxation
to approach a learned attractor. Energy descent
does not guarantee convergence to a global minimum
or successful retrieval.

A sufficient condition for local asymptotic
stability under autonomous gradient flow is
\begin{equation}
	\nabla_z E_w(z^*)=0,
	\qquad
	\lambda_{\min}
	\bigl(\nabla_z^2 E_w(z^*)\bigr)>0.
\end{equation}
The superposition of Gaussian components can
produce multiple attractors, but neighboring
components may also merge into a common minimum.
We therefore distinguish three measures of capacity:
structural capacity, defined by the number of allocated
Gaussian components; attractor capacity, defined by
the number of distinct stable attractors; and functional
memory capacity, defined by the number of reliably
retrievable memories under specified perturbations.

The mathematical formulation, stability analysis,
and energy descent proof are provided in
Appendix~\ref{app:multidimensional_neuron}.
Attractor formation, detection, and robustness
evaluation are described in Appendices~
\ref{app:1d_attractors},
\ref{app:2d_attractor_capacity},
and~\ref{sec:memory_robustness}.

\subsection{Hebbian Plasticity and Memory Allocation}

Given an observation $u_n$ and its relaxed state
$z_T(u_n)$, we update component strengths using
a local reinforcement rule inspired by Hebbian
plasticity
\citep{hebb1949organization,oja1982simplified}:
\begin{equation}
	\begin{aligned}
		w_j^{(n+1)}
		={}&(1-\lambda)w_j^{(n)}\\
		&+\eta\phi_j(u_n)
		\bigl[(1-\rho)\phi_j(z_T(u_n))
		+\rho\phi_j(u_n)\bigr],
	\end{aligned}
	\label{eq:main_hebbian}
\end{equation}
where $\eta>0$ is the plasticity learning rate,
$\lambda\in[0,1]$ controls decay, and
$\rho\in[0,1]$ controls Hebbian mixing.
The mixing coefficient balances reinforcement
associated with the relaxed state against
reinforcement driven directly by the observation.
At $\rho=0$, reinforcement depends on co-activation
by the input and relaxed state; at $\rho=1$,
it depends only on the input.
The update requires neither labels nor
task-dependent gradients.

Since the reinforcement signal is bounded by one,
positive decay $\lambda\in(0,1]$ ensures
\begin{equation}
	0 \leq w_j^{(n)}
	\leq \max\left\{w_{\mathrm{init}}, \frac{\eta}{\lambda}\right\},
	\label{eq:main_weight_bound}
\end{equation}
where $w_{\mathrm{init}}$ is the component
strength at allocation.
Some experimental configurations additionally
bound component strengths or scale reinforcement
by $\sigma^2$.

Following novelty-driven basis allocation
\citep{platt1991resource}, a new component is
introduced when
\begin{equation}
	\min_j\|u_n-c_j\|>\delta_{\mathrm{alloc}},
	\qquad M<M_{\max},
	\label{eq:main_allocation}
\end{equation}
where $\delta_{\mathrm{alloc}}$ is the novelty
threshold and $M_{\max}$ is the component budget.
The new component is initialized as
\begin{equation}
	c_{M+1}=u_n,
	\qquad
	w_{M+1}=w_{\mathrm{init}}>0.
	\label{eq:main_allocation_init}
\end{equation}
For an initially empty landscape, the first
observation defines the first Gaussian component.
Component centers remain fixed after allocation.

The basic allocation threshold is
$\delta_{\mathrm{alloc}}=\nu\sigma$, with
$\nu>0$ controlling novelty sensitivity.
To account for dimensionality and observational
noise, we also investigate dimension-dependent
bandwidths $\sigma(d)$ and noise-aware allocation,
\begin{equation}
	\delta_{\mathrm{alloc}}(d)
	=\nu\max\left\{
	\sigma(d),\sqrt{2d}\,\tau(d)
	\right\},
\end{equation}
where $\tau(d)$ is the per-coordinate noise
standard deviation. Under independent,
zero-mean isotropic additive noise, the term
$\sqrt{2d}\,\tau(d)$ corresponds to the
root-mean-square Euclidean distance between
two independently corrupted observations
of the same memory.
This accounts for the characteristic separation
induced by observational noise when allocating
new components.

For unit-normalized natural-image representations,
we additionally consider
$\delta_{\mathrm{alloc}}=2\epsilon$,
where $\epsilon$ denotes the perturbation
magnitude defined in the corresponding
experimental protocol.

The local surrogate objective and boundedness
proof are provided in
Appendix~\ref{app:multidimensional_neuron}.
Bandwidth and allocation strategies are described
in Appendices~\ref{sec:continual_learning}
and~\ref{sec:natural_representation_memory}.

\subsection{Integration with Neural Networks}

Each Energy Neuron maintains an independent
energy landscape whose dimensionality $d$
corresponds to the number of its inputs.
To integrate relaxation into gradient-trained
networks, we unroll $T$ explicit gradient
descent steps,
\begin{equation}
	z_i^{(t+1)}
	=z_i^{(t)}
	-s_i\nabla_z E_i(z_i^{(t)}\mid u),
\end{equation}
where $E_i$ denotes the energy function of
neuron $i$, $s_i>0$ is its landscape-dependent
relaxation step size, and $z_i^{(0)}=u$.

Inspired by residual connections
\citep{he2016deep}, we combine the relaxed state
with the original input,
\begin{equation}
	\widetilde{z}_i(u)=
	(1-\alpha)u+\alpha z_i^{(T)}(u),
	\label{eq:main_residual}
\end{equation}
where $\alpha\in[0,1]$ controls the contribution
of relaxation. The neuron produces a scalar
response through a trainable projection,
\begin{equation}
	r_i(u)=
	a_i^\top\widetilde{z}_i(u)+b_i,
	\label{eq:main_response}
\end{equation}
where $a_i\in\mathbb{R}^d$ and $b_i\in\mathbb{R}$
are the projection weights and bias, respectively.
The scalar responses are collected across neurons,
followed by layer normalization
\citep{ba2016layer} and nonlinear activation.

At $\alpha=0$, the response reduces to conventional
feedforward computation; at $\alpha=1$, the projection
operates entirely on the relaxed state.
The coupling coefficient thus provides a continuous
interpolation between conventional feedforward
computation and energy-mediated computation,
controlling the contribution of relaxation to both
the forward response and gradient propagation.
Interestingly, both the coupling coefficient and relaxation depth
can be varied at inference without retraining.

\subsection{Local Plasticity and Global Optimization}

Energy Neurons support two complementary learning
mechanisms: gradient-based optimization of network
parameters and local adaptation of internal
associative memories.

Let $\theta$ denote the gradient-trained network
parameters and $\Phi=\{\Phi_i\}_{i=1}^{N}$ the
internal memory parameters of $N$ Energy Neurons,
where
\begin{equation}
	\Phi_i=
	\left(
	\{(c_{ij},w_{ij})\}_{j=1}^{M_i},
	\sigma_i
	\right).
\end{equation}

When local plasticity is enabled, training
alternates between global optimization
with fixed $\Phi$ and local memory adaptation
with fixed $\theta$:
\begin{align}
	\theta &\leftarrow
	\mathcal{G}\left(
	\theta,\nabla_\theta\mathcal{L}(\theta,\Phi)
	\right),\\
	\Phi &\leftarrow
	\mathcal{H}(\Phi;\theta,\mathcal{D}),
\end{align}
where $\mathcal{L}$ is the task-dependent loss,
$\mathcal{G}$ denotes a gradient-based optimization
step, $\mathcal{D}$ contains observations used
for local adaptation, and $\mathcal{H}$ implements
Hebbian reinforcement and novelty-driven allocation.
Local adaptation does not require differentiation
of the task-dependent loss with respect to the
internal memory parameters.

Backpropagation operates through finite relaxation
trajectories and changes the representations
received by individual neurons, while local
adaptation modifies their responses and gradients.
The two learning mechanisms therefore interact
through neuronal computation while following
separate update rules.

Disabling local adaptation after initialization
yields fixed energy landscapes, separating the
effects of relaxation from continued plasticity.

Network architectures, initialization, relaxation
step sizes, and adaptation schedules are described
in Appendices~\ref{sec:two_spirals}
and~\ref{app:fashion_energy}.

\subsection{Distributed Associative Memory}

We distribute associative memory across Energy
Neurons that acquire sequential observations
without labels, task boundaries, replay, or
backpropagation under a fixed storage budget.

Each observation $\mathbf{u}\in\mathbb{R}^d$
is partitioned into $M$ disjoint blocks of
dimension $p=d/M$. Neurons independently acquire
and retrieve local memories, share the storage
budget equally, and concatenate their reconstructed
blocks.

We omit quadratic confinement ($\kappa=0$)
and scale the bandwidth by $\sqrt{p}$,
yielding component activations
\begin{equation}
	a_j(z)=w_j
	\exp\left(-\frac{D_j(z)}{2\sigma^2p}\right),
	\label{eq:main_distributed_activation}
\end{equation}
where $\sigma$ is the base bandwidth and
$D_j^{\mathrm{U}}(z)=\|z-c_j\|^2$.
For partially observed inputs, we consider
the mask-aware distance
\begin{equation}
	D_j^{\mathrm{M}}(z,b)=
	\frac{
		p\sum_{k=1}^{p}b_k(z_k-c_{jk})^2
	}{
		\max(1,\sum_{k=1}^{p}b_k)
	},
\end{equation}
where $b\in\{0,1\}^{p}$ indicates observed
coordinates, with $b=\mathbf{1}$ for fully
observed inputs.

To control variations in total activation,
we also consider normalized activations,
\begin{equation}
	\widetilde{a}_j(z)=
	\frac{a_j(z)}{\sum_\ell a_\ell(z)}.
	\label{eq:main_normalization}
\end{equation}
Normalization is defined for positive total activation.
For unmasked autonomous gradient flow, it preserves
stationary points and their local linear stability.
The normalized relaxation direction is proportional
to the weighted Gaussian mean-shift displacement
\citep{carreira2000mode,carreira2007gaussian}.

The relaxation vector field is
\begin{equation}
	\begin{aligned}
		g(z)={}&
		\frac{1}{\sigma^2p}
		\sum_j A_j(z)(z-c_j)\\
		&+\gamma b\odot(z-q),
	\end{aligned}
	\label{eq:main_distributed_direction}
\end{equation}
where $q$ is the corrupted input block,
$\gamma\geq0$ controls input conditioning,
$\odot$ denotes element-wise multiplication,
and $A_j$ denotes raw or normalized activation.
Mask-aware activations depend only on observed
coordinates, while attractive forces act on
the complete state.

Starting from $z^{(0)}=q$, retrieval performs
$T$ clipped updates,
\begin{equation}
	z^{(t+1)}=z^{(t)}
	-h\,\operatorname{clip}(g(z^{(t)}),-5,5),
\end{equation}
where $h>0$ is the step size and clipping is
element-wise. Mask-aware dynamics need not
derive from a scalar energy, and the descent
guarantee in Eq.~\eqref{eq:main_energy_descent}
does not generally extend to these updates.

During acquisition, components are allocated
using $\delta_{\mathrm{alloc}}=\nu\sigma\sqrt{p}$
until the storage capacity is reached, after
which Hebbian reinforcement can continue.
Acquisition uses raw activations and
full-dimensional distances; normalization and
mask-aware distances are applied during retrieval.

We evaluate five variants:
\begin{itemize}
	\item \textbf{EN:} original formulation.
	\item \textbf{EN-M:} mask-aware distances.
	\item \textbf{EN-N:} normalized activations.
	\item \textbf{EN-MN:} both modifications.
	\item \textbf{EN-MN-NoHebb:} EN-MN with
	component strengths fixed after allocation.
\end{itemize}
For fully observed representations and identical
hyperparameters, EN-M and EN are equivalent,
as are EN-MN and EN-N, yielding three
functionally distinct variants.

Complete update equations, baseline implementations,
storage accounting, and evaluation protocols are
provided in Appendices~\ref{app:distributed_architecture},
\ref{app:distributed_baselines},
and~\ref{app:distributed_protocol}.
\section{Results}
\label{sec:results}

We evaluate associative memory within individual neurons,
integration with backpropagation, and distributed retrieval
under fixed storage constraints.

\subsection{Associative Memory within a Single Neuron}

\paragraph{Sequential acquisition and retention.}
We first investigate whether individual Energy Neurons
can acquire and retain multiple associative memories
without replay. Since attractor formation depends
strongly on Gaussian bandwidth and representation
dimensionality (Appendix~\ref{sec:associative_capacity}),
we compare fixed and dimension-adaptive configurations.
We present 50 synthetic memories in ten successive
groups of five, evaluating retrieval from noisy
cues after each group.
With fixed bandwidth and noise-independent allocation,
the neuron exhausts its 361-component budget at
$d\geq8$, while retrieval deteriorates with increasing
dimensionality. At $d=32$--$512$, the adaptive configuration
achieves perfect retrieval at the reference
perturbation level using only 50 components,
compared with 361 in the fixed configuration.
At $d=4$--$8$, however, adaptation provides no
consistent retrieval advantage
(Table~\ref{tab:en_main_continual}).
At $d=128$--$512$, the fixed configuration achieves
100\% survival of previous retrieval states despite
zero retrieval accuracy.
Although the adaptive configuration maintains perfect
retrieval at the reference perturbation level,
its conditional noise tolerance $\epsilon_{50}$
peaks at $1.504$ at $d=64$ and decreases to $0.674$
at $d=512$.
Thus, survival of previous retrieval states does
not guarantee memory accessibility, and perfect
retrieval at a fixed perturbation level can conceal
substantial differences in robustness
(Appendix~\ref{sec:continual_learning}).
\begin{table*}[t]
	\centering
	\caption{Sequential acquisition of 50 synthetic memories
		without replay. Fixed uses constant bandwidth and
		noise-independent allocation; Adaptive uses
		dimension-dependent bandwidth and noise-aware allocation.
		Retrieval is evaluated at a relative perturbation of $0.2$.
		Survival measures the stability of previous retrieval
		states between the final two learning stages.
		$\epsilon_{50}$ denotes the relative perturbation
		at 50\% conditional retrieval of exclusively represented
		memories. Mean $\pm$ SD over five seeds.
		Dashes indicate undefined values.}
	\label{tab:en_main_continual}
	\scriptsize
	\setlength{\tabcolsep}{4pt}
	\begin{adjustbox}{max width=\textwidth}
		\begin{tabular}{@{}rcccccccc@{}}
			\toprule
			& \multicolumn{2}{c}{Components}
			& \multicolumn{2}{c}{Retrieval (\%)}
			& \multicolumn{2}{c}{Survival (\%)}
			& \multicolumn{2}{c}{$\epsilon_{50}$} \\
			\cmidrule(lr){2-3}
			\cmidrule(lr){4-5}
			\cmidrule(lr){6-7}
			\cmidrule(lr){8-9}
			$d$ & Fixed & Adaptive
			& Fixed & Adaptive
			& Fixed & Adaptive
			& Fixed & Adaptive \\
			\midrule
			4
			& $123.8\pm8.8$ & $52.0\pm0.7$
			& $99.8\pm0.2$ & $89.6\pm3.4$
			& $96.9\pm3.7$ & $93.8\pm3.3$
			& $0.889\pm0.024$ & $0.800\pm0.014$ \\
			8
			& $361.0\pm0.0$ & $50.0\pm0.0$
			& $88.8\pm6.4$ & $90.0\pm4.5$
			& $100.0\pm0.0$ & $96.0\pm2.4$
			& $0.863\pm0.026$ & $1.326\pm0.059$ \\
			16
			& $361.0\pm0.0$ & $50.0\pm0.0$
			& $10.0\pm0.0$ & $81.6\pm15.4$
			& $100.0\pm0.0$ & $91.1\pm5.7$
			& $0.750\pm0.000$ & $1.389\pm0.049$ \\
			32
			& $361.0\pm0.0$ & $50.0\pm0.0$
			& $10.0\pm0.0$ & $100.0\pm0.0$
			& $100.0\pm0.0$ & $99.1\pm1.2$
			& $0.724\pm0.018$ & $1.441\pm0.012$ \\
			64
			& $361.0\pm0.0$ & $50.0\pm0.0$
			& $10.0\pm0.0$ & $100.0\pm0.0$
			& $100.0\pm0.0$ & $100.0\pm0.0$
			& $0.350\pm0.000$ & $1.504\pm0.004$ \\
			128
			& $361.0\pm0.0$ & $50.0\pm0.0$
			& $0.0\pm0.0$ & $100.0\pm0.0$
			& $100.0\pm0.0$ & $100.0\pm0.0$
			& -- & $1.438\pm0.015$ \\
			256
			& $361.0\pm0.0$ & $50.0\pm0.0$
			& $0.0\pm0.0$ & $100.0\pm0.0$
			& $100.0\pm0.0$ & $100.0\pm0.0$
			& -- & $0.682\pm0.015$ \\
			512
			& $361.0\pm0.0$ & $50.0\pm0.0$
			& $0.0\pm0.0$ & $100.0\pm0.0$
			& $100.0\pm0.0$ & $100.0\pm0.0$
			& -- & $0.674\pm0.014$ \\
			\bottomrule
		\end{tabular}
	\end{adjustbox}
\end{table*}

\begin{figure*}[t]
	\centering
	\includegraphics[width=0.32\textwidth]
	{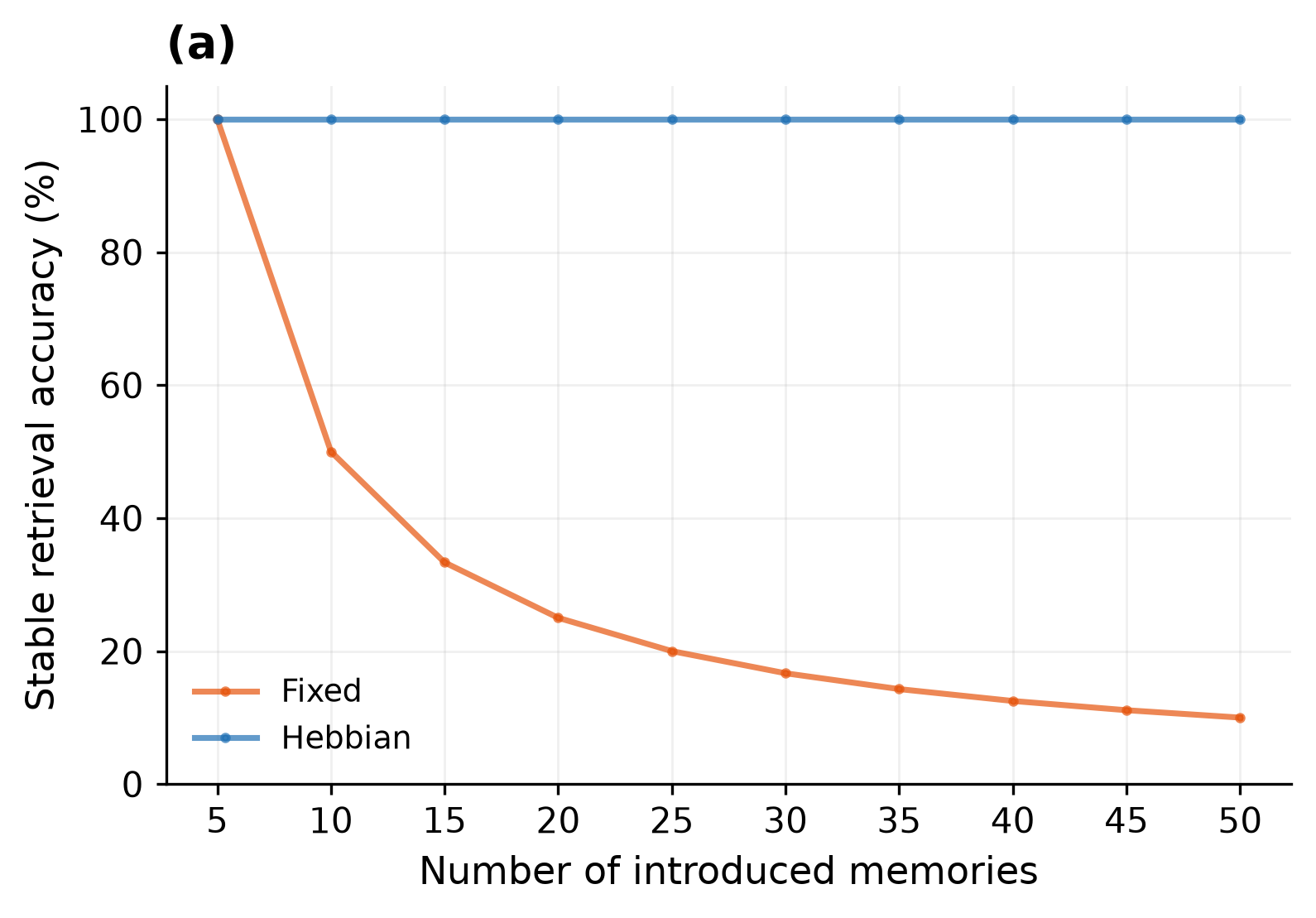}
	\hfill
	\includegraphics[width=0.32\textwidth]
	{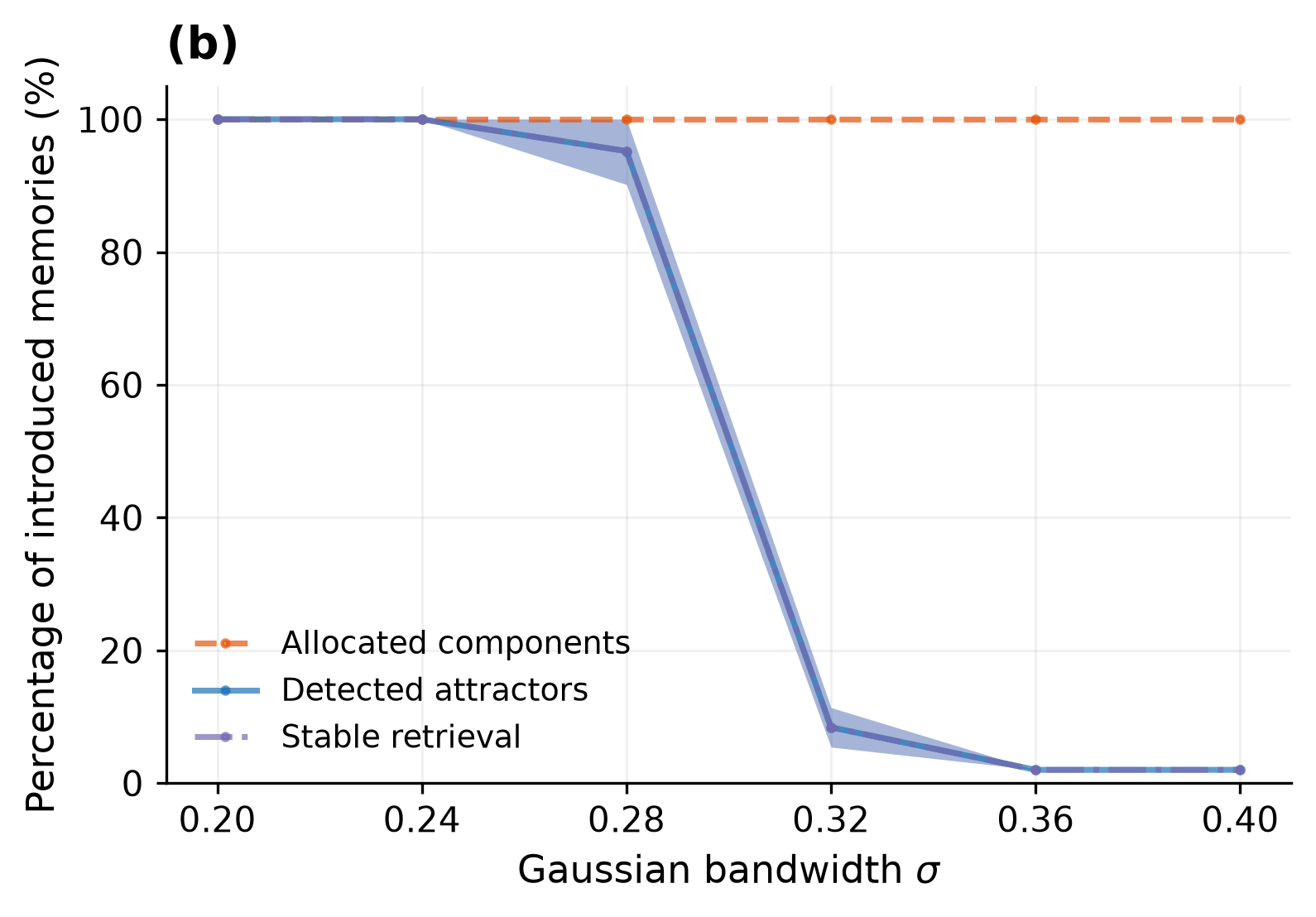}
	\hfill
	\includegraphics[width=0.32\textwidth]
	{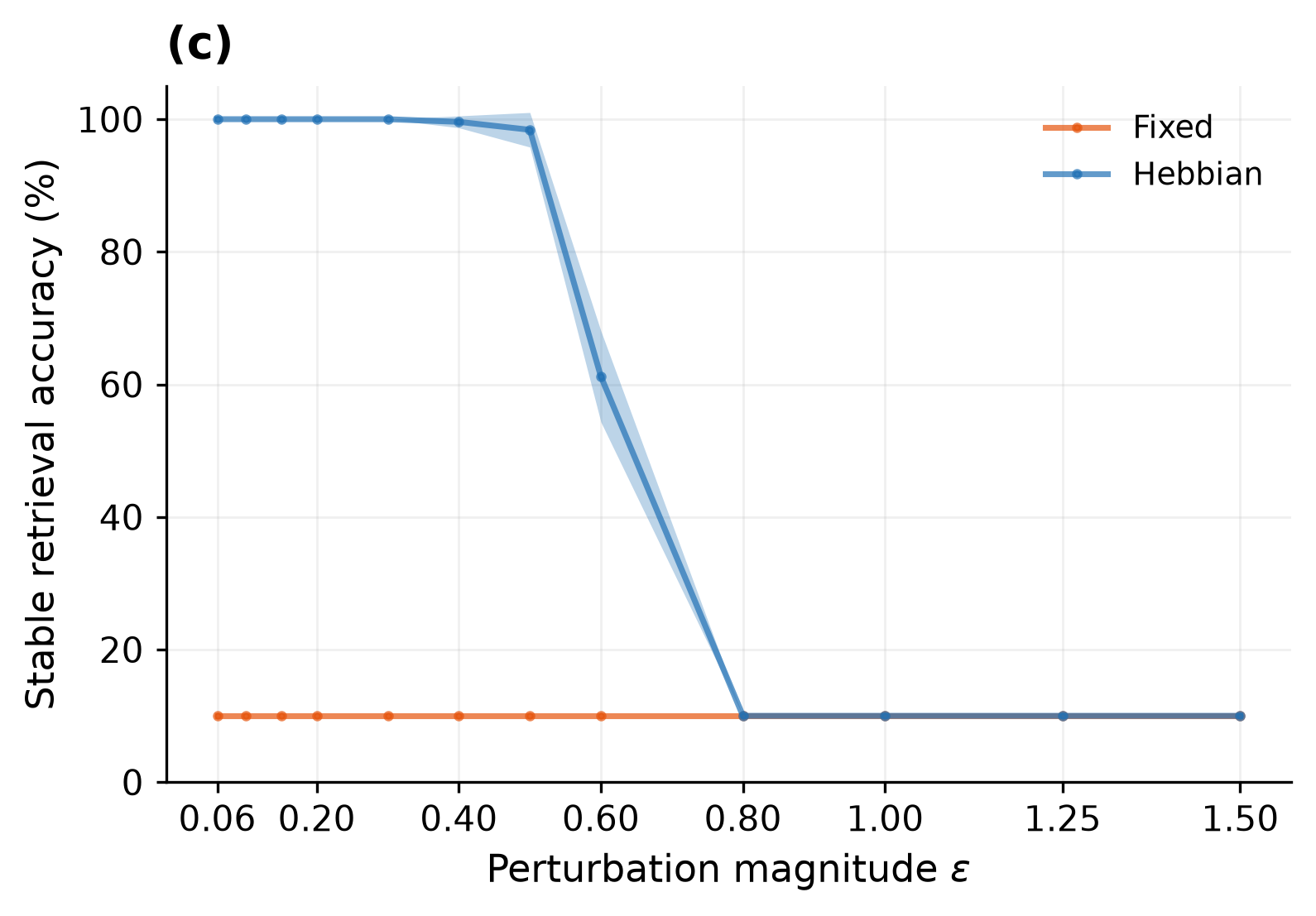}
	\caption{Associative memory within individual Energy
		Neurons using natural-image representations.
		(a) Sequential retrieval with fixed and adaptive
		landscapes ($\sigma=0.15$, $\epsilon=0.06$).
		(b) Allocated components, detected attractors
		and stable retrieval accuracy as percentages
		of the 50 introduced memories, as functions
		of Gaussian bandwidth.
		(c) Stable retrieval accuracy as a function of
		perturbation magnitude, with a noise-dependent
		novelty threshold for the adaptive neuron.
		Curves show means and shaded regions indicate
		one standard deviation over ten seeds in (a,b)
		and five seeds in (c).}
	\label{fig:en_main_single}
\end{figure*}
To examine whether these findings extend beyond
synthetic memories, we sequentially present
50 unit-normalized, 2048-dimensional CIFAR-100
representations obtained from a frozen ResNet-50
encoder.
Without imposing minimum memory separation, the adaptive
neuron maintains 100\% retrieval throughout all ten
learning stages, whereas the fixed-landscape neuron
retains only its five initial memories (10\% final
retrieval; Fig.~\ref{fig:en_main_single}a).

\paragraph{Structural and functional capacity.}
Increasing bandwidth from $\sigma=0.24$ to $0.32$
reduces the number of detected attractors from 50
to $4.2\pm1.5$ and retrieval accuracy from 100\%
to $8.4\pm3.0\%$, despite retaining all 50 components.
At $\sigma=0.36$, only a single stable attractor
is detected,
yielding 2\% retrieval accuracy
(Fig.~\ref{fig:en_main_single}b).
The number of allocated components therefore does not
necessarily reflect the number of memories that can
be independently retrieved.

\paragraph{Perturbation magnitude and memory allocation.}
The adaptive neuron maintains nearly perfect retrieval
up to $\epsilon=0.40$, but performance deteriorates
under larger perturbations
(Fig.~\ref{fig:en_main_single}c).
Increasing the perturbation magnitude together with
the noise-dependent novelty threshold suppresses
component allocation: at $\epsilon=0.60$, only
$30.6\pm3.4$ components are allocated, yielding
$61.2\pm6.9\%$ retrieval.
At $\epsilon\geq0.80$, retrieval falls to 10\%,
matching the fixed-landscape baseline.
These experiments distinguish two mechanisms limiting
functional memory capacity: attractor merging and
insufficient component allocation
(Appendix~\ref{sec:natural_representation_memory}).

\paragraph{Hebbian mixing.}
For 20 two-dimensional memories at $\sigma=0.18$,
increasing $\rho$ from 0 to 0.95 increases detected
minima from $15.4\pm2.1$ to $18.8\pm1.1$ and retrieval
under Gaussian noise (standard deviation $0.04$)
from $52.6\pm15.4\%$ to $83.1\pm14.2\%$.
However, the mean energy-barrier proxy decreases from
33.76 to 19.24 and conditional noise tolerance
$\epsilon_{50}$ from 0.692 to 0.488.
These results reveal a trade-off between overall
retrieval performance and the robustness of
exclusively represented memories under Hebbian
adaptation
(Appendix~\ref{app:2d_attractor_capacity}).

Together, these experiments demonstrate that
functional memory capacity within an individual
Energy Neuron is governed not only by the number
of allocated components but also by attractor
geometry, allocation sensitivity, and local
plasticity.
\begin{figure*}[t]
	\centering
	\includegraphics[width=0.32\textwidth]
	{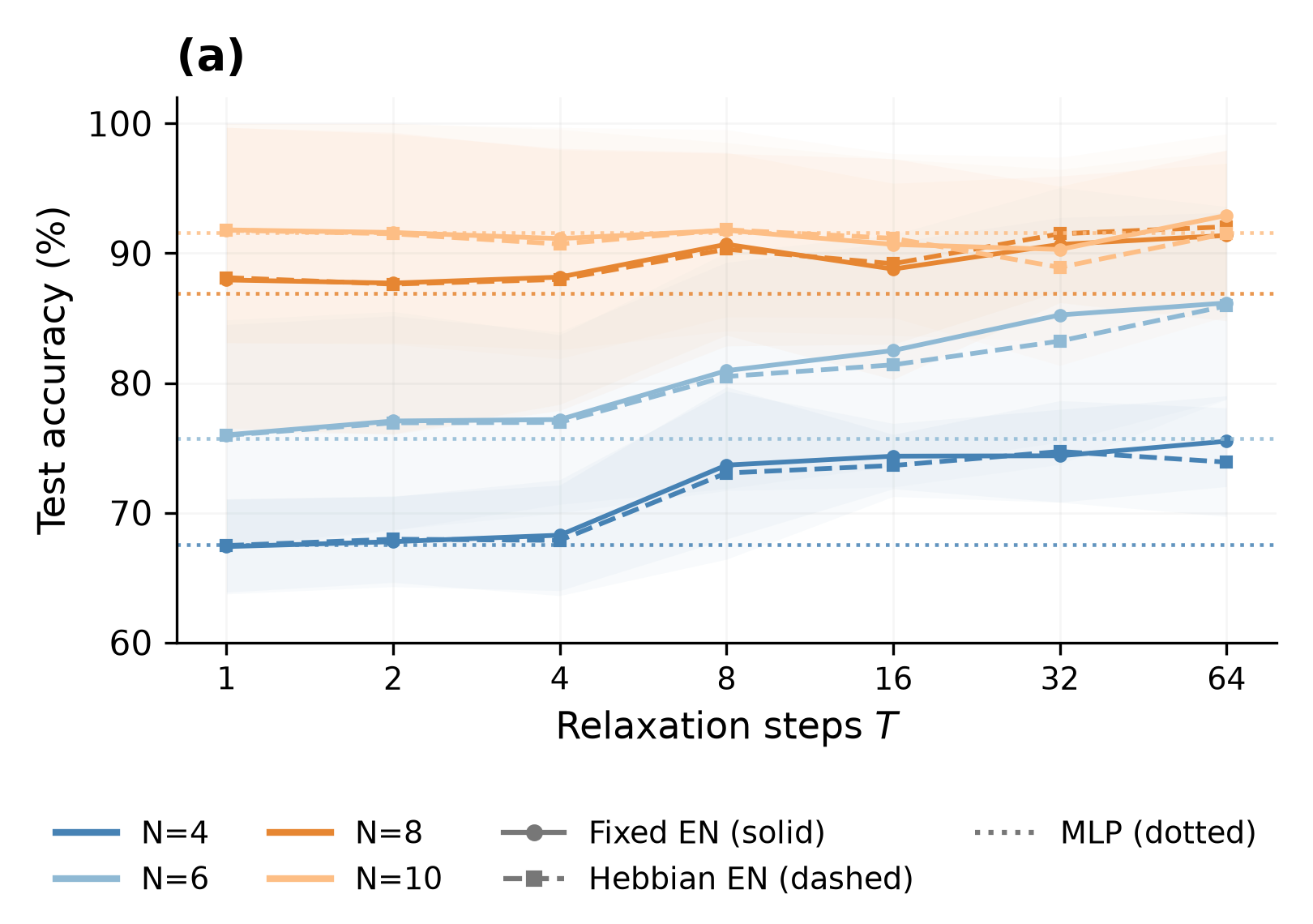}
	\hfill
	\includegraphics[width=0.32\textwidth]
	{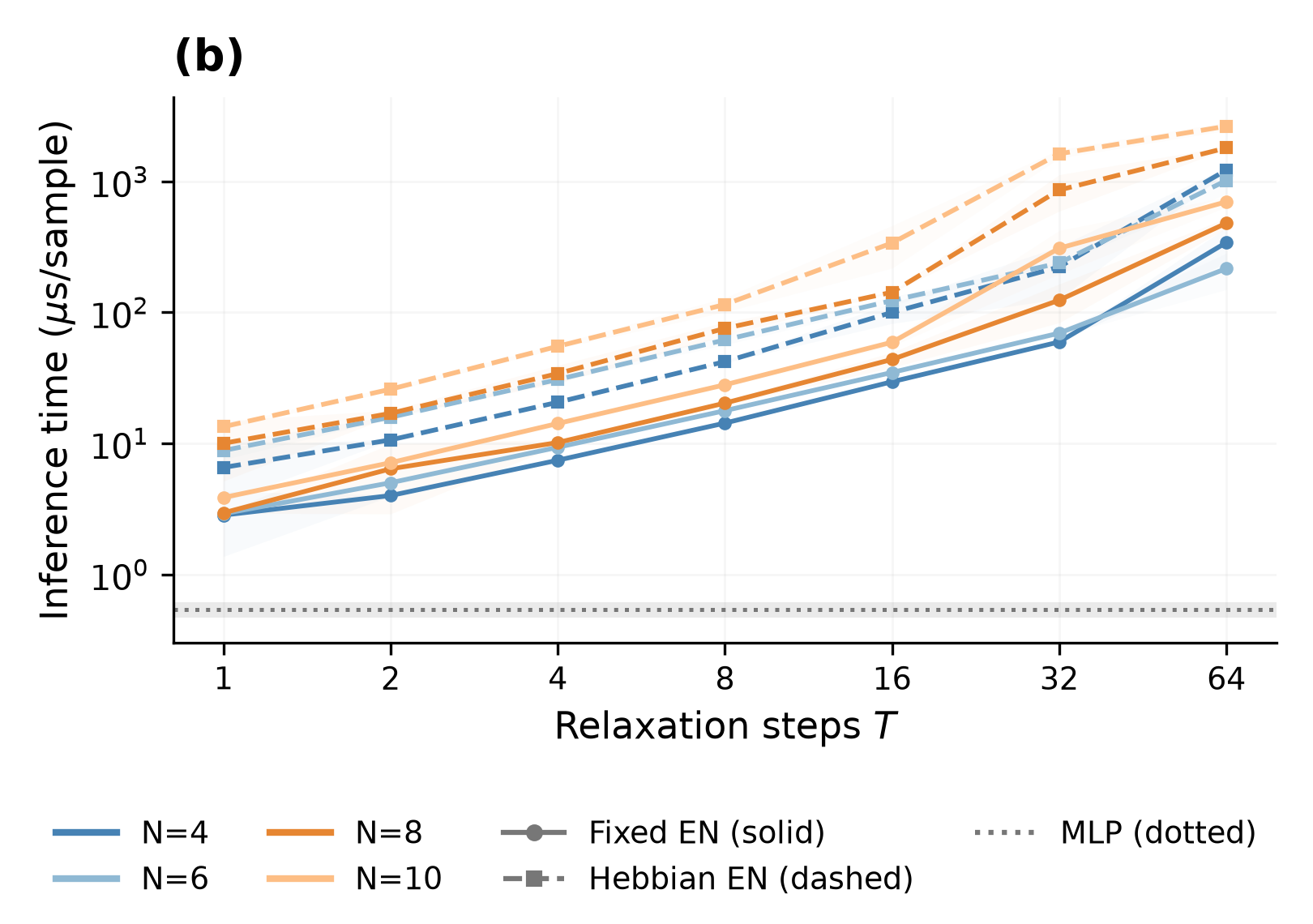}
	\hfill
	\includegraphics[width=0.32\textwidth]
	{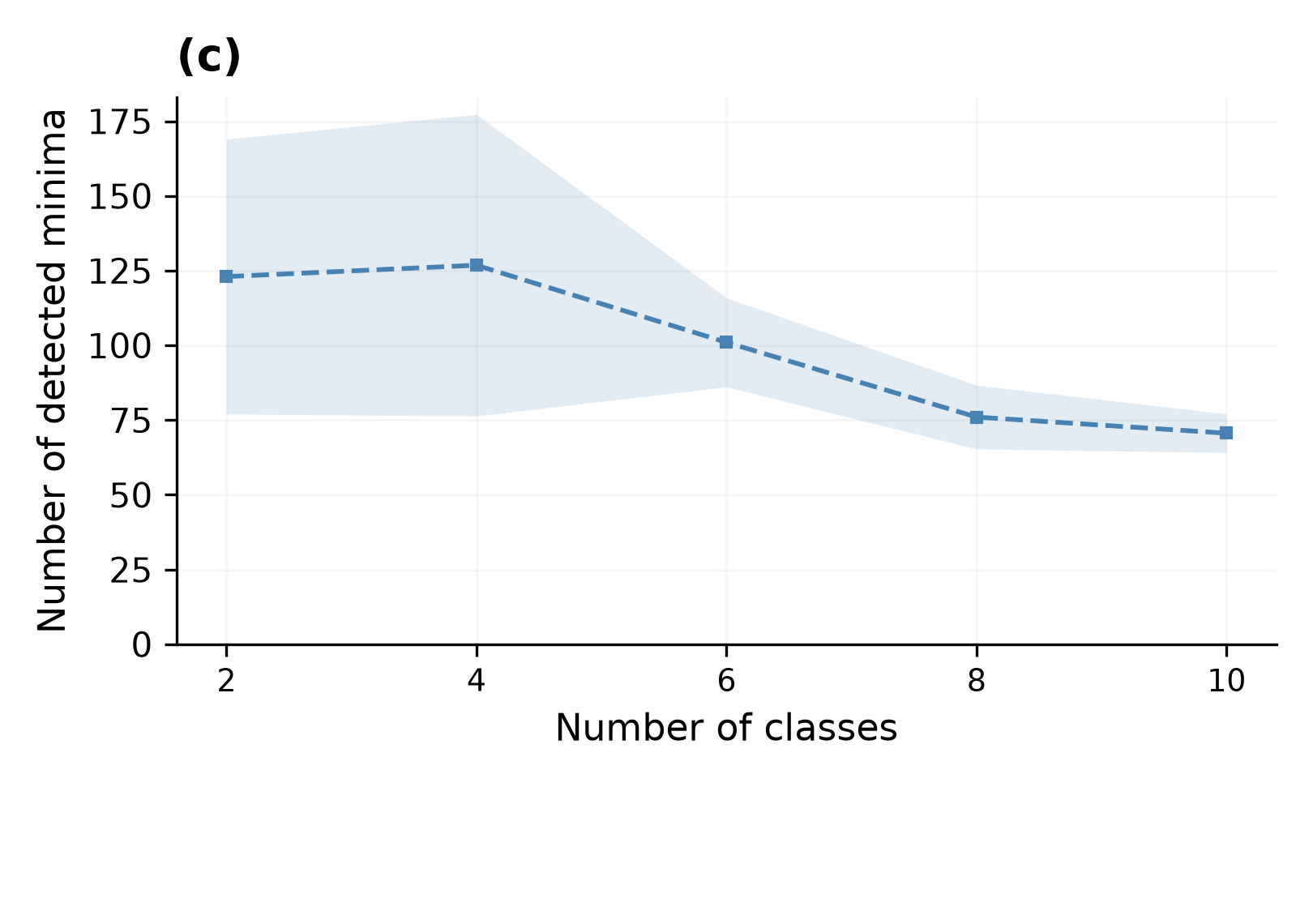}
	\caption{Integration of local plasticity with backpropagation.
		(a) Two Spirals test accuracy and
		(b) inference time per sample as functions of
		relaxation depth for widths 4, 6, 8, and 10
		at $\alpha=1$.
		Dotted lines indicate MLP baselines.
		(c) Number of detected minima across both
		Fashion-MNIST energy layers as a function of
		class count for Hebbian EN ($T=8$, $\alpha=0.25$).
		Curves and shaded regions show means and
		standard deviations over ten seeds in (a,b)
		and five seeds in (c).}
	\label{fig:en_main_network}
\end{figure*}
\subsection{Integration of Local Plasticity with Backpropagation}

\paragraph{Classification and relaxation.}
On Two Spirals, increasing relaxation depth improves
accuracy in narrow networks without increasing the
number of gradient-trained parameters.
At width 6 and $\alpha=1$, increasing $T$ from 1 to 32
improves Fixed EN accuracy from $76.00\pm8.86\%$
to $85.24\pm9.81\%$ and Hebbian EN accuracy from
$75.96\pm8.54\%$ to $83.23\pm9.51\%$, compared
with $75.71\pm8.89\%$ for the MLP.
At width 4, Fixed EN reaches $75.51\pm3.50\%$
at $T=64$, versus $67.56\pm3.61\%$ for the MLP.
At width 10, all three models attain approximately
92\% with just one relaxation step in the energy
models (Fig.~\ref{fig:en_main_network}a).
Stronger energy coupling also generally benefits
narrow networks.

These gains do not require Hebbian plasticity,
although adapting every five epochs after a 150-epoch
warm-up raises Hebbian EN accuracy at width 6 from
83.23\% to 88.45\%, relative to the reference
schedule (300 epochs, interval 25).
Cumulative adaptation time increases from 6.15
to 53.19~s.
Increasing relaxation depth also substantially
increases inference time, with Hebbian EN generally
more expensive than Fixed EN
(Fig.~\ref{fig:en_main_network}b).
Additional results are provided in
Appendix~\ref{sec:two_spirals}.

\paragraph{Reorganization of internal landscapes.}
On Fashion-MNIST, changing energy coupling has little
effect on classification accuracy.
Hebbian adaptation increases the component count
from 256 to 1,024, yet reduces the number of detected
minima from approximately 247 to 70--72, even when
relaxation is bypassed ($\alpha=0$).
Enabling relaxation substantially increases inference
time (Table~\ref{tab:en_main_fashion}).
At $\alpha=1$, increasing the update interval from
one to five epochs increases the number of minima
to $123.2\pm20.5$ with little change in test accuracy.

\begin{table}[t]
	\centering
	\caption{Fashion-MNIST at $T=1$. Hebbian adaptation
		starts at epoch 10 and occurs every epoch.
		At $\alpha=0$, relaxation is bypassed in the
		forward response. Counts are summed over both
		energy layers at the best-validation checkpoint.
		Inference time is per sample. Mean $\pm$ SD over
		five seeds.}
	\label{tab:en_main_fashion}
	\scriptsize
	\setlength{\tabcolsep}{3pt}
	\begin{adjustbox}{max width=\columnwidth}
		\begin{tabular}{@{}lcccc@{}}
			\toprule
			Model & Acc. (\%) & Centers & Minima & Infer. ($\mu$s) \\
			\midrule
			Fixed, $\alpha=0$   & $87.97\pm0.25$ & 256   & $247.2\pm6.5$ & $1.21\pm0.05$ \\
			Hebbian, $\alpha=0$ & $87.97\pm0.25$ & 1,024 & $70.2\pm7.7$ & $1.20\pm0.07$ \\
			Fixed, $\alpha=1$   & $87.80\pm0.30$ & 256   & $247.4\pm3.6$ & $21.00\pm6.50$ \\
			Hebbian, $\alpha=1$ & $87.95\pm0.22$ & 1,024 & $71.8\pm7.1$ & $51.75\pm18.47$ \\
			\bottomrule
		\end{tabular}
	\end{adjustbox}
\end{table}

In separate ablations, varying the fraction of
examples available for Hebbian adaptation from
10\% to 100\% changes mean test accuracy by at
most 0.09 percentage points, while the mean number
of detected minima remains between 70.2 and 71.6.
Increasing the class count from four to ten,
however, reduces the number of minima from
$126.8\pm50.45$ to $70.6\pm6.47$
(Fig.~\ref{fig:en_main_network}c).
With a fixed number of Hebbian presentations per
update, landscape organization varies more strongly
with class count than with the fraction of training
data available for local adaptation.
The detected minima need not correspond to semantic
classes (Appendix~\ref{app:fashion_energy}).

Together, these results demonstrate that local
plasticity can reorganize internal energy landscapes
while remaining compatible with gradient-based
learning, but do not establish an improvement
in classification efficiency.

\subsection{Distributed Continual Associative Memory}

We acquire memories from unlabeled streams of
Omniglot images and CIFAR-100 representations
obtained from a frozen ResNet-18 encoder.
On Omniglot, instance retrieval is evaluated by
nearest-neighbor matching against a gallery of
previously observed clean images.
On CIFAR-100, successful recovery requires a
reconstruction error not exceeding a fixed
threshold, without using an external gallery.
For each memory-based model and dataset, two
hyperparameters are tuned on held-out development
streams (Appendix~\ref{app:distributed_protocol}).

\begin{table*}[t]
	\centering
	\caption{$N=5000$ observations under a storage budget
		of 256~KiB ($M=16$ memory units and $T=8$
		for Energy Neurons).
		Acc. denotes instance retrieval accuracy,
		Rec. gallery-free recovery rate, MSE mean
		squared reconstruction error per coordinate,
		and F. forgetting.
		Results are mean $\pm$ SD over five seeds,
		each averaged over 30 corruption conditions.
		Bold indicates the best mean retrieval or
		recovery rate and lowest MSE.}
	\label{tab:en_main_retrieval}
	\scriptsize
	\setlength{\tabcolsep}{3pt}
	\renewcommand{\arraystretch}{1.05}
	\begin{tabular}{@{}lcccccc@{}}
		\toprule
		& \multicolumn{3}{c}{Omniglot}
		& \multicolumn{3}{c}{CIFAR-100 embeddings} \\
		\cmidrule(lr){2-4}
		\cmidrule(lr){5-7}
		Model
		& Acc. $\uparrow$ & MSE $\downarrow$ & F. $\downarrow$
		& Rec. $\uparrow$ & MSE $\downarrow$ & F. $\downarrow$ \\
		\midrule
		Identity
		& $35.50\pm0.20$ & $1.662\pm0.004$ & $16.53\pm0.77$
		& $33.73\pm0.54$ & $0.214\pm0.004$ & $0.00\pm0.00$ \\
		Running Mean
		& -- & -- & --
		& $0.00\pm0.00$ & $0.535\pm0.002$ & $0.00\pm0.00$ \\
		kNN
		& $5.86\pm0.51$ & $\mathbf{0.528\pm0.003}$ & $56.08\pm1.56$
		& $3.18\pm1.11$ & $0.667\pm0.011$ & $59.81\pm0.89$ \\
		RBF
		& $30.37\pm0.22$ & $0.574\pm0.005$ & $8.72\pm0.54$
		& $19.23\pm0.84$ & $0.349\pm0.003$ & $10.41\pm1.64$ \\
		Local RBF
		& $32.38\pm0.50$ & $0.692\pm0.007$ & $12.90\pm0.57$
		& $11.23\pm0.37$ & $0.300\pm0.001$ & $13.38\pm0.47$ \\
		Hopfield
		& $27.69\pm0.71$ & $0.732\pm0.003$ & $14.96\pm1.41$
		& $17.64\pm0.51$ & $0.192\pm0.002$ & $38.52\pm0.97$ \\
		Local Hopfield
		& $26.96\pm0.80$ & $0.812\pm0.007$ & $14.30\pm1.61$
		& $8.66\pm0.49$ & $0.205\pm0.002$ & $4.39\pm0.29$ \\
		FKM
		& $36.37\pm0.23$ & $0.928\pm0.002$ & $15.19\pm0.66$
		& $27.45\pm0.44$ & $0.194\pm0.003$ & $15.43\pm0.76$ \\
		AE
		& $28.86\pm0.47$ & $0.727\pm0.007$ & $7.93\pm0.70$
		& $0.00\pm0.00$ & $0.448\pm0.012$ & $0.00\pm0.00$ \\
		AE-Replay
		& $25.86\pm0.88$ & $0.735\pm0.004$ & $15.44\pm1.01$
		& $0.00\pm0.00$ & $0.474\pm0.004$ & $0.00\pm0.00$ \\
		\midrule
		EN
		& $35.50\pm0.20$ & $1.662\pm0.007$ & $17.10\pm0.81$
		& $36.01\pm0.69$ & $0.207\pm0.004$ & $0.02\pm0.03$ \\
		EN-M
		& $35.74\pm0.14$ & $1.572\pm0.003$ & $13.63\pm0.87$
		& $36.01\pm0.69$ & $0.207\pm0.004$ & $0.02\pm0.03$ \\
		EN-N
		& $36.50\pm0.19$ & $1.460\pm0.003$ & $16.15\pm0.81$
		& $37.10\pm0.68$ & $0.183\pm0.003$ & $0.47\pm0.08$ \\
		EN-MN
		& $40.18\pm0.32$ & $1.071\pm0.003$ & $14.11\pm0.70$
		& $37.10\pm0.68$ & $0.183\pm0.003$ & $0.47\pm0.08$ \\
		EN-MN-NoHebb
		& $\mathbf{40.38\pm0.32}$ & $1.068\pm0.003$ & $13.72\pm0.73$
		& $\mathbf{37.16\pm0.66}$ & $\mathbf{0.183\pm0.003}$ & $0.36\pm0.09$ \\
		\bottomrule
	\end{tabular}
\end{table*}

\begin{figure*}[t]
	\centering
	\includegraphics[width=0.32\textwidth]
	{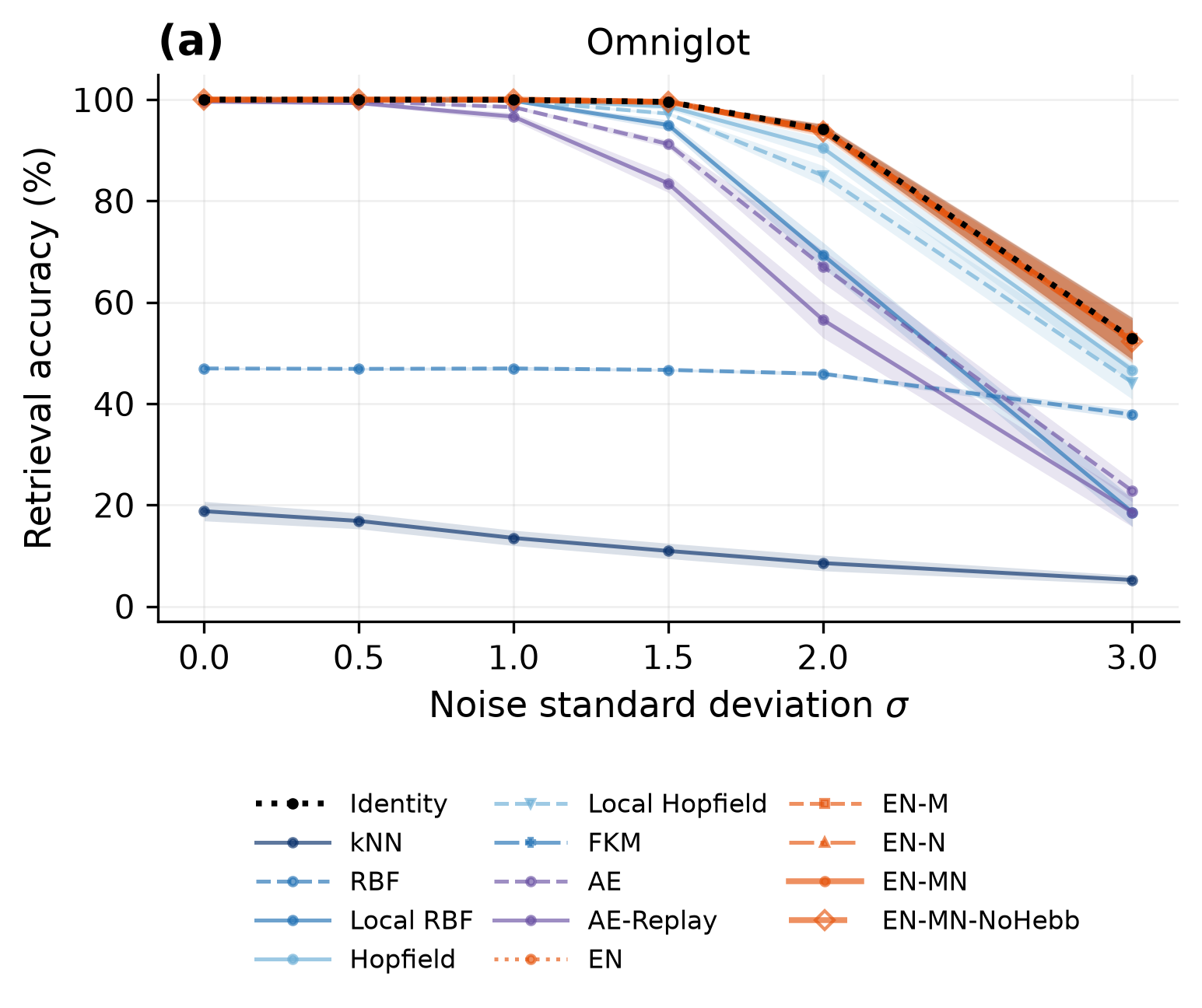}
	\hfill
	\includegraphics[width=0.32\textwidth]
	{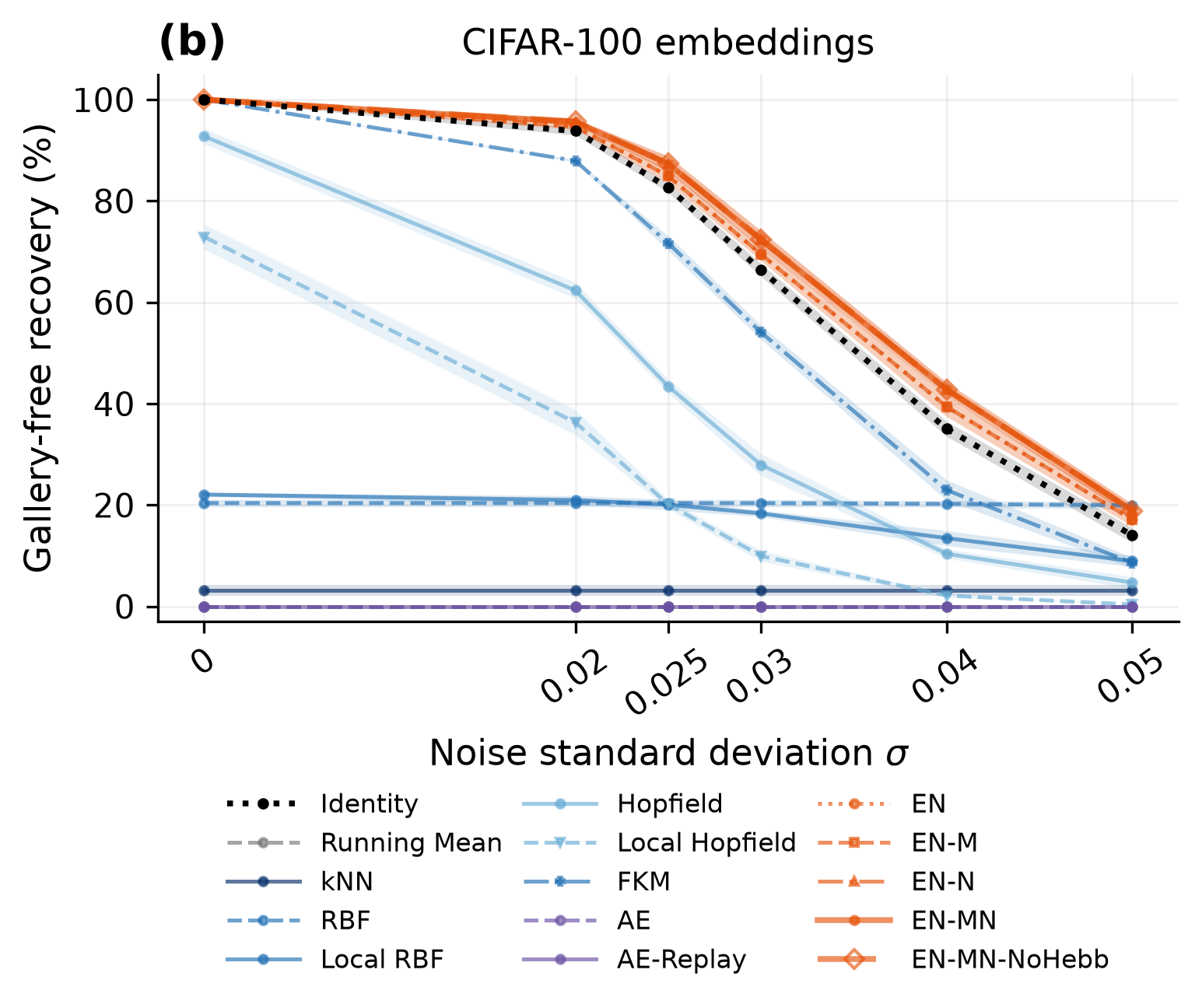}
	\hfill
	\includegraphics[width=0.32\textwidth]
	{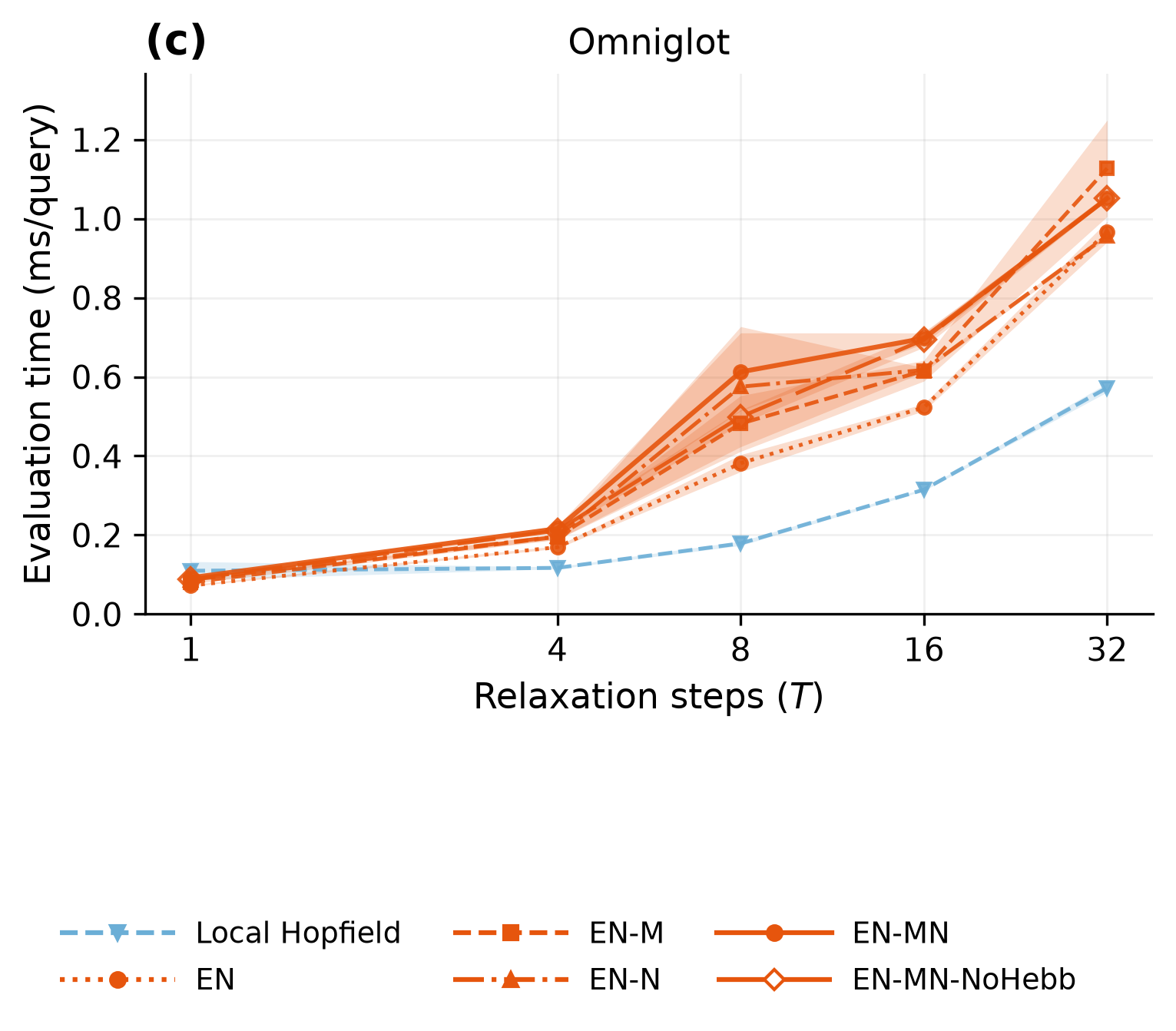}
	\caption{
		Distributed associative memory under storage
		constraints.
		(a) Instance retrieval accuracy on Omniglot
		under additive Gaussian noise.
		(b) Gallery-free recovery rate on CIFAR-100
		embeddings under additive Gaussian noise
		applied to the input images.
		(c) Evaluation time per query as a function
		of relaxation depth on Omniglot.
		All experiments use $N=5000$ observations
		and $B=256$~KiB.
		Curves represent means across five seeds,
		with shaded regions indicating one standard
		deviation.
	}
	\label{fig:en_main_distributed}
\end{figure*}
\paragraph{Retrieval and reconstruction.}
At 5,000 observations and 256~KiB, normalized
Energy Neurons achieve the highest mean retrieval
and recovery rates among the evaluated methods
(Table~\ref{tab:en_main_retrieval}).
On Omniglot, EN-MN-NoHebb outperforms FKM by
4.01 percentage points (pp), although several
baselines achieve lower reconstruction errors.
On CIFAR-100, EN-MN-NoHebb improves recovery
over Identity by 3.43~pp and over FKM by 9.71~pp.
Normalized Energy Neurons also achieve the lowest
mean reconstruction errors on CIFAR-100.
Their advantages vary across corruption conditions
(Fig.~\ref{fig:en_main_distributed}a,b;
Appendix~\ref{app:distributed_robustness}).

\paragraph{Memory capacity and retention.}
As the number of acquired observations increases
from 1,000 to 10,000, normalized Energy Neurons
remain competitive on both datasets.
While Omniglot retrieval decreases with memory
load, CIFAR-100 recovery remains relatively stable,
with lower forgetting than most memory-based
baselines.
Increasing storage from 64 to 512~KiB produces
relatively small changes in EN performance.
On CIFAR-100, EN-MN-NoHebb achieves 35.32\%
recovery at 64~KiB, exceeding FKM at 512~KiB
(31.65\%).
However, RBF achieves the highest recovery rate
at 512~KiB (41.43\%), suggesting that Energy
Neurons are particularly competitive under tight
storage constraints
(Appendix~\ref{app:distributed_efficiency}).

\paragraph{Mechanisms and computational cost.}
Combining mask-aware distances and activation
normalization improves retrieval over EN by
4.69~pp on Omniglot, while normalization improves
recovery by 1.10~pp on CIFAR-100.
Disabling Hebbian reinforcement reduces acquisition
time by factors of approximately 8.9 and 7.5,
respectively, while maintaining comparable performance.
These comparisons are descriptive because the
variants are independently tuned.

\begin{table}[t]
	\centering
	\caption{Computational costs at $N=5000$ and
		$B=256$~KiB.
		Update and evaluation times are reported
		per observation and per query, respectively.
		Evaluation includes gallery matching only
		for Omniglot.
		CIFAR-100 timings exclude feature extraction.
		Mean $\pm$ SD over five seeds, in milliseconds.}
	\label{tab:en_main_efficiency}
	\scriptsize
	\setlength{\tabcolsep}{2pt}
	\begin{adjustbox}{max width=\columnwidth}
		\begin{tabular}{@{}lcccc@{}}
			\toprule
			& \multicolumn{2}{c}{Omniglot}
			& \multicolumn{2}{c}{CIFAR-100} \\
			\cmidrule(lr){2-3}
			\cmidrule(lr){4-5}
			Model & Update & Eval. & Update & Eval. \\
			\midrule
			Identity
			& $0.001\pm0.000$ & $0.054\pm0.009$
			& $0.000\pm0.000$ & $0.001\pm0.001$ \\
			Local RBF
			& $0.339\pm0.017$ & $0.104\pm0.011$
			& $0.288\pm0.004$ & $0.020\pm0.002$ \\
			FKM
			& $0.007\pm0.002$ & $0.081\pm0.013$
			& $0.012\pm0.001$ & $0.052\pm0.003$ \\
			\midrule
			EN
			& $2.438\pm0.146$ & $0.382\pm0.022$
			& $1.474\pm0.030$ & $0.134\pm0.011$ \\
			EN-MN
			& $2.646\pm0.161$ & $0.612\pm0.099$
			& $1.496\pm0.047$ & $0.172\pm0.011$ \\
			EN-MN-NoHebb
			& $0.298\pm0.042$ & $0.499\pm0.017$
			& $0.199\pm0.014$ & $0.165\pm0.008$ \\
			\bottomrule
		\end{tabular}
	\end{adjustbox}
\end{table}

Among the evaluated configurations, EN-MN and
EN-MN-NoHebb achieve their highest mean performance
with 16 memory units and eight relaxation steps
on both datasets.
Longer relaxation trajectories reduce retrieval
and recovery while increasing evaluation time.
EN-MN requires approximately $7.6$ and $3.3$
times the evaluation time of FKM on Omniglot
and CIFAR-100, respectively
(Table~\ref{tab:en_main_efficiency};
Appendix~\ref{app:distributed_mechanisms}).
The asymptotic computational complexity of
Energy Neurons is analyzed in
Appendix~\ref{app:distributed_complexity}.

Together, these results demonstrate that distributed
Energy Neurons support continual associative memory
under tight storage constraints, although their
computational cost remains higher than that of
several conventional methods.

\section{Discussion and Limitations}
\label{sec:discussion}

The experiments show that storing more memories
does not necessarily make them easier to retrieve. Allocating additional Gaussian components does
not necessarily produce distinct attractors,
consistent with established results on the
modality of Gaussian mixtures
\citep{carreiraperpinan2003number,carreira2007gaussian}.
Functional memory capacity depends on both landscape
geometry and the allocation strategy.
Furthermore, Hebbian mixing can improve overall
retrieval while reducing the robustness of exclusively
represented memories, revealing a trade-off between
memory accessibility and robustness.

The classification experiments demonstrate that
internal associative memory and local plasticity
are compatible with gradient-based learning.
Iterative relaxation improves classification accuracy
in narrow networks on Two Spirals but provides no
substantial advantage on Fashion-MNIST despite
considerably higher computational cost.
These results do not establish an improvement in
classification efficiency.
Moreover, the experiments are restricted to relatively
small fully connected networks, leaving the benefits
of internal associative memory in larger architectures
unestablished.

The benefits of continued Hebbian adaptation are
task-dependent. Although local plasticity substantially
reorganizes internal energy landscapes, its effects
on classification and associative retrieval are not
consistently positive.
Disabling Hebbian reinforcement considerably reduces
acquisition time while maintaining comparable retrieval
in the reference distributed-memory configuration.
Understanding when local plasticity contributes to
learning, rather than merely increasing computational
cost, remains an open question.

Distributed Energy Neurons achieve the highest mean
retrieval performance among the evaluated methods
at the reference storage budget.
However, their advantages depend on the dataset,
corruption type, and available storage.
The current architecture partitions representations
into independent blocks, limiting its ability to
explicitly capture dependencies across blocks.
Our numerical procedure may not detect all
stable attractors in high-dimensional landscapes.

The continual associative memory experiments use
fixed input representations. In networks that
continually learn new tasks, representation drift
may render previously acquired memories inaccessible
even when their internal attractors remain stable
\citep{yu2020semantic}.

Promising directions for future work include improving
computational efficiency, exploring the benefits of
local plasticity, and investigating how internal
associative memories interact with evolving
representations during continual learning.

\section{Conclusion}
\label{sec:conclusion}

We introduced Energy Neurons, artificial neurons
that can acquire and retrieve associative memories
within their own energy landscapes.
Our experiments show that individual neurons can
learn multiple memories without replay and that
reliable retrieval depends on the geometry of
the landscape, memory allocation, and local plasticity.
We also showed that Energy Neurons can be integrated
into networks trained by backpropagation while
retaining their ability to learn locally.
When memory is distributed across multiple neurons,
Energy Neurons achieve the highest mean retrieval
and recovery rates among the evaluated methods on
Omniglot and CIFAR-100, respectively, at the
reference storage budget.
Together, these results suggest that learning
and memory in artificial neural networks can take
place not only through connections between neurons
but also within individual neurons themselves.

\clearpage
\onecolumn
\appendix
\section{Comparison with Existing Architectures}
\label{app:architecture_comparison}
\begin{table}[H]
	\centering
	\caption{
		Comparison of Energy Neurons with representative
		associative-memory, adaptive-network, and energy-based
		architectures. The comparison concerns the mechanisms
		explicitly supported by the cited formulations rather
		than all possible extensions.
	}
	\label{tab:related_work_comparison}
	
	\scriptsize
	\setlength{\tabcolsep}{3.5pt}
	\renewcommand{\arraystretch}{1.15}
	
	\begin{tabularx}{\textwidth}{
			@{}
			p{0.145\textwidth}
			p{0.145\textwidth}
			c
			c
			c
			c
			X
			@{}
		}
		
		\toprule
		
		\textbf{Architecture}
		&
		\textbf{Memory representation}
		&
		\shortstack{\textbf{Local memory}\\\textbf{adaptation}}
		&
		\shortstack{\textbf{Structural}\\\textbf{growth}}
		&
		\shortstack{\textbf{Associative}\\\textbf{attractors}}
		&
		\shortstack{\textbf{Task-gradient}\\\textbf{learning}}
		&
		\textbf{Relation to Energy Neurons}
		\\
		
		\midrule
		
		\multicolumn{7}{@{}l}{
			\textit{Associative memory and attractor networks}
		}\\
		\addlinespace[2pt]
		
		Classical Hopfield networks
		\citep{hopfield1982,hopfield1984neurons}
		&
		Recurrent synaptic weights
		&
		Yes & No & Yes & No
		&
		Associative memories encoded through collective
		recurrent dynamics and Hebbian connectivity.
		\\
		
		Dense Associative Memory
		\citep{krotov2016dense}
		&
		Stored patterns
		&
		No & No & Yes & Yes
		&
		Higher-order interaction energies increase
		associative capacity and support supervised learning.
		\\
		
		Modern Hopfield networks
		\citep{ramsauer2021hopfield}
		&
		Continuous vector patterns
		&
		No & No & Yes & Yes
		&
		Continuous associative retrieval with
		attention-like updates and differentiable
		network integration.
		\\
		
		Flexible Kernel Memory
		\citep{nowicki2010flexible}
		&
		Adaptive kernel memory
		&
		Yes & Yes & Yes & No
		&
		Adaptive kernel attractors with online memory
		modification and inverse Gram-matrix updates.
		\\
		
		Sparse Distributed Memory
		\citep{kanerva1988sparse}
		&
		Distributed memory counters
		&
		Yes & No & Partial & No
		&
		Distributed associative storage and retrieval
		through content-addressable memory locations.
		\\
		
		\midrule
		
		\multicolumn{7}{@{}l}{
			\textit{Adaptive representations and memory allocation}
		}\\
		\addlinespace[2pt]
		
		Resource-allocating networks
		\citep{platt1991resource}
		&
		Adaptive radial-basis units
		&
		No & Yes & No & Yes
		&
		Novelty- and error-driven basis allocation
		for function approximation.
		\\
		
		Adaptive Resonance Theory
		\citep{carpenter1987massively}
		&
		Adaptive category representations
		&
		Yes & Partial & Partial & No
		&
		Experience-dependent recruitment of uncommitted
		category units through vigilance, resonance,
		and reset.
		\\
		
		Self-organizing maps
		\citep{kohonen1982self}
		&
		Topological prototypes
		&
		Yes & No & No & No
		&
		Competitive prototype adaptation with
		topological neighborhood organization.
		\\
		
		Growing Neural Gas
		\citep{fritzke1995growing}
		&
		Adaptive prototype graph
		&
		Yes & Yes & No & No
		&
		Experience-dependent insertion and adaptation
		of prototypes and graph connectivity.
		\\
		
		Kernel activation functions
		\citep{scardapane2019kafnets}
		&
		Neuron-specific kernel expansions
		&
		No & No & No & Yes
		&
		Neuron-specific trainable kernel nonlinearities
		without explicit associative state relaxation.
		\\
		
		\midrule
		
		\multicolumn{7}{@{}l}{
			\textit{Plastic and memory-augmented neural networks}
		}\\
		\addlinespace[2pt]
		
		Fast weights
		\citep{ba2016fast}
		&
		Fast associative weights
		&
		Yes & No & Partial & Yes
		&
		Activity-dependent associative connectivity
		combined with gradient-trained slow weights.
		\\
		
		Differentiable plasticity
		\citep{miconi2018differentiable}
		&
		Plastic synaptic traces
		&
		Yes & No & Not req. & Yes
		&
		Local Hebbian synaptic adaptation combined
		with gradient-based optimization of network
		and plasticity parameters.
		\\
		
		Neural Turing Machines
		\citep{graves2014neural}
		&
		External differentiable memory
		&
		Yes & No & No & Yes
		&
		Learned read and write operations within
		a separate differentiable memory module.
		\\
		
		Differentiable Neural Computers
		\citep{graves2016hybrid}
		&
		Structured external memory
		&
		Yes & No & No & Yes
		&
		Dynamic memory-slot allocation and temporal
		linkage within a fixed external memory matrix.
		\\
		
		\midrule
		
		\multicolumn{7}{@{}l}{
			\textit{Energy-based learning and implicit computation}
		}\\
		\addlinespace[2pt]
		
		Equilibrium Propagation
		\citep{scellier2017equilibrium}
		&
		Energy-network parameters
		&
		No & No & Not req. & Yes
		&
		Local synaptic updates implementing
		gradient-based credit assignment through
		energy relaxation.
		\\
		
		Prospective Configuration
		\citep{song2024inferring}
		&
		Activity and synaptic weights
		&
		No & No & Not req. & Yes
		&
		Internal activity inference preceding
		task-dependent synaptic adaptation.
		\\
		
		Deep Equilibrium Models
		\citep{bai2019deep}
		&
		Implicit transformation parameters
		&
		No & No & Not req. & Yes
		&
		Fixed-point computation with implicit
		differentiation through equilibrium states.
		\\
		
		\midrule
		
		\textbf{Energy Neurons (ours)}
		&
		Neuron-specific adaptive Gaussian-energy landscapes
		&
		Yes & Yes & Yes & Yes
		&
		Associative state relaxation and local Hebbian
		adaptation within individual computational units,
		combined with gradient-trained network interactions.
		\\
		
		\bottomrule
		
	\end{tabularx}
	
	\vspace{3pt}
	
	\begin{minipage}{\textwidth}
		\scriptsize
		
		\textit{Notes.}
		``Yes'' indicates that the mechanism is explicitly
		supported by the cited formulation.
		``No'' indicates that the mechanism is not explicitly
		implemented in that formulation.
		``Partial'' denotes a related mechanism that does not
		fully satisfy the operational definition.
		``Not req.'' indicates that the mechanism is not
		required by the formulation.
		
		\textit{Local memory adaptation} refers to
		experience-dependent modification of memory
		representations through activity-dependent or
		online memory-update mechanisms, independently
		of direct task-gradient optimization.
		This category does not imply that all such
		mechanisms are Hebbian or spatially local.
		
		\textit{Structural growth} refers to the
		experience-dependent introduction of new
		representational components, regardless of
		whether their storage is preallocated.
		Simply writing to an existing memory slot
		does not constitute structural growth.
		
		\textit{Associative attractors} refer to stable
		states of retrieval dynamics that support
		associative recall, rather than fixed points
		of computation in general.
		
		\textit{Task-gradient learning} refers to
		optimization of task-dependent objectives
		through gradient-based methods, including
		backpropagation, equilibrium-based learning,
		and implicit differentiation.
		
		The categories are descriptive rather than
		evaluative. Their presence does not imply
		superior performance, biological plausibility,
		or computational efficiency. The comparison
		is representative rather than exhaustive.
		
	\end{minipage}
	
\end{table}
\section{Single Energy Neuron }
\subsection{Multidimensional Energy Neuron}
\label{app:multidimensional_neuron}

\paragraph{Neuron model.}
We consider an energy-based neuron with a continuous
multidimensional internal state $z\in\mathbb{R}^{d}$.
Its autonomous energy function is defined as
\begin{equation}
	E_w(z)=
	\frac{\kappa}{2}\|z\|^2
	-\sum_{j=1}^{M}w_j
	\exp\left(
	-\frac{\|z-c_j\|^2}{2\sigma^2}
	\right),
	\label{eq:app_md_energy}
\end{equation}
where $M$ denotes the current number of Gaussian
components, $c_j\in\mathbb{R}^{d}$ denotes the center
of the $j$-th Gaussian basis function,
$\sigma>0$ is the Gaussian bandwidth,
$\kappa\geq0$ controls quadratic confinement,
and $w_j\geq0$ is the corresponding
learnable basis strength. The number of components $M$ may be fixed
or dynamically increased through novelty-driven
memory allocation, starting from an initial
number $M_0$ and subject to a prescribed
capacity limit $M_{\max}$. For fixed, finite energy parameters and $\kappa>0$,
the quadratic confinement term ensures coercivity,
since
\begin{equation}
	E_w(z)\geq
	\frac{\kappa}{2}\|z\|^2-\sum_{j=1}^{M}w_j
	\longrightarrow+\infty
	\quad\text{as }\|z\|\to\infty.
\end{equation}
Consequently, the energy function has compact
sublevel sets and admits at least one global
minimizer \citep{beck2017first}.
The confinement term also provides a restoring
force $-\kappa z$ in regions where the Gaussian
contributions become negligible.
Excessive confinement, however, may distort
or suppress associative attractors.

\paragraph{Adaptive basis allocation.}
Inspired by resource-allocating networks
\citep{platt1991resource}, we construct the
Gaussian basis incrementally by allocating
new components in response to novel inputs.
This allows the neuron to adapt its internal
representational structure to the observed data
without requiring prior knowledge of their
spatial distribution.

For an input $u\in\mathbb{R}^{d}$,
a new center is allocated when
\begin{equation}
	\min_{1\leq j\leq M}
	\|u-c_j\|>\nu\sigma,
	\label{eq:app_md_allocation}
\end{equation}
provided that $M<M_{\max}$.
When $M=0$, the first input initializes
the basis. Here, $\nu>0$ is a dimensionless
novelty threshold and $M_{\max}$ is the maximum
number of Gaussian centers. Scaling the allocation threshold by $\sigma$
relates structural growth to the characteristic
spatial extent of existing Gaussian components.
Nearby inputs share existing Gaussian components,
while inputs farther from existing centers create
new components if the capacity limit has not been
reached. Each new component is assigned an initial
weight $w_{\mathrm{init}}>0$.
In this way, the number and locations of Gaussian
components adapt to the input data.

 For simplicity, we use the same bandwidth $\sigma$
for all Gaussian components. Nevertheless, the
resulting energy landscape can exhibit minima
with different depths, curvatures, and basin sizes
due to differences in component strengths, spatial
arrangement, and overlap.
\paragraph{Conditioned state relaxation.}
For an input $u\in\mathbb{R}^{d}$,
the neuron evolves toward a local minimum
of the input-conditioned energy
\begin{equation}
E_w(z\mid u)=
E_w(z)+\frac{\gamma}{2}\|z-u\|^2,
\label{eq:app_md_conditioned}
\end{equation}
where $\gamma\geq0$ controls the strength
of temporary input attraction.

The relaxed state is
\begin{equation}
z^*(u)=
\operatorname*{local\,argmin}_{z\in\mathbb{R}^{d}}
E_w(z\mid u).
\label{eq:app_md_relaxation}
\end{equation}

The corresponding energy gradient is
\begin{equation}
\nabla_z E_w(z\mid u)
=\kappa z
+\frac{1}{\sigma^2}\sum_{j=1}^{M}w_j\phi_j(z)(z-c_j)
+\gamma(z-u),
\label{eq:app_md_gradient}
\end{equation}

where
\begin{equation}
\phi_j(x)=
\exp\left(
-\frac{\|x-c_j\|^2}{2\sigma^2}
\right).
\end{equation}

The input-conditioning term affects state
relaxation but does not modify the
autonomous energy function directly.

\paragraph{Discrete relaxation and energy dissipation.}
\label{app:discrete_relaxation}

The continuous-time gradient flow and the discrete
fixed-point iteration are distinct dynamical systems.
To establish energy dissipation for the latter, we
construct a quadratic majorizer of the conditioned
energy.

Let
\begin{equation}
	q_j(z)=\frac{\|z-c_j\|^2}{2\sigma^2}.
\end{equation}
Since the function $-e^{-q}$ is concave, its
first-order Taylor expansion provides an upper bound:
\begin{equation}
	-e^{-q}
	\leq
	-e^{-q_0}+e^{-q_0}(q-q_0).
\end{equation}

For nonnegative Gaussian strengths $w_j$, applying
this inequality at the current state $z^{(t)}$
gives the quadratic majorizer
\begin{align}
	Q(z\mid z^{(t)})
	={}&
	\frac{\kappa}{2}\|z\|^2
	+\frac{\gamma}{2}\|z-u\|^2
	\nonumber\\
	&+
	\frac{1}{2\sigma^2}
	\sum_{j=1}^{M}
	w_j\phi_j(z^{(t)})\|z-c_j\|^2
	+C_t,
\end{align}
where $C_t$ is independent of $z$ and chosen such that
\begin{equation}
	E_w(z^{(t)}\mid u)
	=Q(z^{(t)}\mid z^{(t)}).
\end{equation}

The majorizer satisfies
\begin{equation}
	E_w(z\mid u)\leq Q(z\mid z^{(t)}).
\end{equation}

Provided that
\begin{equation}
	\kappa+\gamma+
	\frac{1}{\sigma^2}
	\sum_j w_j\phi_j(z^{(t)})>0,
\end{equation}
the majorizer is strictly convex, and its unique
minimizer is
\begin{equation}
	z^{(t+1)}
	=
	\frac{
		\sum_j w_j\phi_j(z^{(t)})c_j
		+\gamma\sigma^2u
	}{
		\sum_j w_j\phi_j(z^{(t)})
		+(\kappa+\gamma)\sigma^2
	},
\end{equation}
which recovers the fixed-point iteration in
Eq.~\eqref{eq:main_fixed_point}.

Consequently,
\begin{align}
	E_w(z^{(t+1)}\mid u)
	&\leq Q(z^{(t+1)}\mid z^{(t)})
	\nonumber\\
	&\leq Q(z^{(t)}\mid z^{(t)})
	\nonumber\\
	&=E_w(z^{(t)}\mid u).
\end{align}

Thus, the discrete relaxation produces a
non-increasing energy sequence. Since the energy
is bounded below by $-\sum_j w_j$, the sequence
of energy values converges.

The same argument applies to autonomous relaxation
by setting $\gamma=0$, provided that the update
remains well-defined. These results establish energy
dissipation but do not guarantee convergence to a
global minimum or successful associative retrieval.
\paragraph{Local plasticity.}
Following conditioned relaxation, the Gaussian
basis strengths are updated through local
activity-dependent plasticity. We introduce
the following local surrogate objective for
each Gaussian component:
\begin{equation}
	\mathcal{L}_j(w_j)=
	\frac{\lambda}{2\eta}w_j^2
	-w_j\phi_j(u_t)
	\left[(1-\rho)\phi_j(z^*(u_t))
	+\rho\phi_j(u_t)\right],
	\label{eq:app_md_plasticity_objective}
\end{equation}
where $\eta>0$ is the plasticity learning rate,
$\lambda\in[0,1]$ is the decay coefficient,
and $\rho\in[0,1]$ controls the relative
contributions of state-dependent and
input-driven reinforcement.

The first term penalizes excessive growth of
the basis strength, while the second rewards
component activation by the incoming input
and the relaxed internal state.

Treating the relaxed state $z^*(u_t)$ as fixed
during the plasticity update, differentiation
with respect to $w_j$ gives
\begin{equation}
	\frac{\partial\mathcal{L}_j}{\partial w_j}
	=\frac{\lambda}{\eta}w_j
	-\phi_j(u_t)
	\left[(1-\rho)\phi_j(z^*(u_t))
	+\rho\phi_j(u_t)\right].
	\label{eq:app_md_plasticity_gradient}
\end{equation}

Applying a gradient descent step,
\begin{equation}
	w_j^{(t+1)}=w_j^{(t)}
	-\eta\left.
	\frac{\partial\mathcal{L}_j}{\partial w_j}
	\right|_{w_j=w_j^{(t)}},
\end{equation}
yields the local plasticity rule
\begin{equation}
	w_j^{(t+1)}=(1-\lambda)w_j^{(t)}
	+\eta\phi_j(u_t)
	\left[(1-\rho)\phi_j(z^*(u_t))
	+\rho\phi_j(u_t)\right].
	\label{eq:app_md_hebbian}
\end{equation}

This update depends only on the activities
of the corresponding Gaussian component
and requires neither class labels nor
task-dependent gradients.

At $\rho=0$, the update couples input
activity to the relaxed internal state:
\begin{equation}
	\Delta w_j
	=
	-\lambda w_j
	+\eta\phi_j(u_t)\phi_j(z^*(u_t)).
\end{equation}

Classical Hebbian learning modifies synaptic
strengths based on the co-activation of neurons
\citep{hebb1949organization,oja1982simplified}.
In contrast, the proposed rule operates within
an individual neuron, reinforcing Gaussian
components according to their co-activation
by the incoming input and the relaxed internal
state. Thus, plasticity modifies the neuron's
internal energy landscape rather than its
connections to other neurons.

At $\rho=0$, reinforcement depends on the
co-activation of a Gaussian component by the
incoming observation and the internally relaxed
state, whereas $\rho=1$ reduces the rule to
input-only reinforcement.

State-dependent reinforcement favors components
involved in the neuron's current relaxation dynamics,
whereas input-driven reinforcement allows components
activated by incoming observations to be reinforced
even when existing attractors dominate the relaxed
state. The mixing coefficient therefore controls
the balance between reinforcing established internal
dynamics and accommodating new experience.

Unlike classical synaptic Hebbian learning,
which reinforces connections based on the
co-activation of distinct neurons, the proposed
rule operates within an individual computational
unit.
At $\rho=1$, the update becomes purely
input-driven:
\begin{equation}
	\Delta w_j
	=
	-\lambda w_j
	+\eta\phi_j(u_t)^2.
\end{equation}

Intermediate values interpolate between
these two forms of local reinforcement,
controlling the influence of internal
relaxation on memory formation. The decay term gradually weakens components
that receive little reinforcement.
\paragraph{Boundedness of Gaussian strengths.}
\label{app:weight_boundedness}

Since Gaussian activations belong to $[0,1]$ and
$\rho\in[0,1]$, the reinforcement term satisfies
\begin{equation}
	0\leq A_j^{(t)}\leq1.
\end{equation}
The plasticity update can therefore be written as
\begin{equation}
	w_j^{(t+1)}
	=(1-\lambda)w_j^{(t)}+\eta A_j^{(t)}.
\end{equation}

For $w_j^{(0)}\geq0$, $\eta>0$, and
$\lambda\in(0,1]$, nonnegativity is preserved, and
\begin{equation}
	w_j^{(t+1)}
	\leq(1-\lambda)w_j^{(t)}+\eta.
\end{equation}

Iterating this inequality gives
\begin{align}
	w_j^{(t)}
	&\leq(1-\lambda)^t w_j^{(0)}
	+\eta\sum_{k=0}^{t-1}(1-\lambda)^k\\
	&=(1-\lambda)^t w_j^{(0)}
	+\frac{\eta}{\lambda}
	\left[1-(1-\lambda)^t\right].
\end{align}

Consequently,
\begin{equation}
	0\leq w_j^{(t)}
	\leq
	\max\left\{w_j^{(0)},\frac{\eta}{\lambda}\right\},
\end{equation}
establishing uniform boundedness of the Gaussian
strengths under positive decay.

For dynamically allocated components, the same
bound applies with $w_j^{(0)}=w_{\mathrm{init}}$
and $t$ measured from the time of allocation.

In the absence of decay ($\lambda=0$), the
corresponding bound becomes
\begin{equation}
	0\leq w_j^{(t)}
	\leq w_j^{(0)}+\eta t.
\end{equation}
Thus, without decay, component strengths may grow
indefinitely under persistent reinforcement.

\paragraph{Autonomous dynamics and attractors.}
Through basis allocation and local plasticity,
the neuron gradually constructs an internal energy
landscape that reflects its previous experience.
Once input conditioning is removed, the internal
state evolves according to this learned landscape
alone. With the energy parameters held fixed,
the autonomous dynamics can be described by
continuous-time gradient flow:
\begin{equation}
	\frac{dz}{dt}=-\nabla_z E_w(z).
	\label{eq:app_md_dynamics}
\end{equation}

The state therefore moves in the direction of
decreasing energy. By the chain rule,
\begin{equation}
	\frac{dE_w(z)}{dt}
	=-\|\nabla_z E_w(z)\|^2
	\leq0.
	\label{eq:app_md_dissipation}
\end{equation}
Thus, the autonomous energy acts as a Lyapunov
function for the internal dynamics.

Of particular interest are stationary states
at which the internal dynamics vanish:
\begin{equation}
	\nabla_z E_w(z^*)=0.
\end{equation}
Not all stationary states, however, correspond
to stable attractors. A sufficient condition
for local asymptotic stability is that the
energy has positive curvature in every direction
around the equilibrium:
\begin{equation}
	\lambda_{\min}
	\left(\nabla_z^2 E_w(z^*)\right)>0.
	\label{eq:app_md_stability}
\end{equation}

To understand how the Gaussian components
contribute to this local stability, we examine
the Hessian of the autonomous energy:
\begin{equation}
	\nabla_z^2 E_w(z)
	=\kappa I_d
	+\sum_{j=1}^{M}w_j\phi_j(z)
	\left[
	\frac{I_d}{\sigma^2}
	-\frac{(z-c_j)(z-c_j)^\top}{\sigma^4}
	\right].
	\label{eq:app_md_hessian}
\end{equation}

The quadratic confinement provides a uniform
positive contribution to the curvature, while
the Gaussian components modify it locally.
Their strengths, relative positions, and overlap
determine the number, locations, and stability
of the resulting equilibria. Multiple stable equilibria may therefore coexist
within a single neuron, forming an internal
attractor landscape. Through local plasticity,
previous experience can reshape this landscape
and thereby influence the neuron's subsequent
autonomous dynamics.

\paragraph{Associative retrieval.}
Associative memory relies on the ability of a
dynamical system to recover stored representations
from partial or perturbed inputs
\citep{hopfield1982,hopfield1984neurons,ramsauer2021hopfield}.
In Energy Neurons, this process takes place within
the internal energy landscape of an individual
neuron.

Given a cue $u$, retrieval proceeds through
conditioned relaxation followed by autonomous
relaxation. The first stage allows the incoming
cue to guide the internal state toward a region
of the learned energy landscape. Once the
conditioned state $z^*(u)$ is reached, the input
attraction is removed, and the neuron continues
to evolve autonomously:
\begin{equation}
	\frac{dz}{dt}=-\nabla_z E_w(z),
	\qquad z(0)=z^*(u).
\end{equation}

The retrieved state is defined as the limiting
state of this autonomous relaxation:
\begin{equation}
	\hat z(u)=\lim_{t\to\infty}z(t),
	\label{eq:app_md_retrieval}
\end{equation}
provided that the limit exists.

The motivation for separating retrieval into two
stages is to distinguish cue-guided initialization
from autonomous memory reconstruction. Conditioned
relaxation balances the incoming observation against
the learned energy landscape, while subsequent
autonomous relaxation removes the remaining input
bias and allows the state to approach a learned
attractor.

Removing the input attraction allows the internal
state to approach a learned attractor without
being continuously constrained by the incoming cue.
Consequently, incomplete or perturbed inputs may
lead to the same retrieved state if their conditioned
states belong to the same basin of attraction.

In practice, retrieval is approximated by a finite
number of autonomous relaxation steps.

\subsection{One-Dimensional Attractor Formation and Capacity}
\label{app:1d_attractors}

We investigate how adaptive basis allocation
and local plasticity produce associative attractors
 within a
single Energy Neuron, and how its capacity depends
on the Gaussian basis budget and memory density.

First, we consider the one-dimensional case ($d=1$) of
Eq.~\eqref{eq:app_md_energy}, with autonomous energy
\begin{equation}
	E_w(z)=\frac{\kappa}{2}z^2
	-\sum_{j=1}^{M}w_j
	\exp\left(-\frac{(z-c_j)^2}{2\sigma^2}\right).
	\label{eq:app_1d_energy}
\end{equation}
Here, $M$ denotes the number of allocated Gaussian
components, and $N$ denotes the maximum basis budget,
such that $M\leq N$.

\begin{figure*}[t]
	\centering
	\includegraphics[width=\textwidth]
	{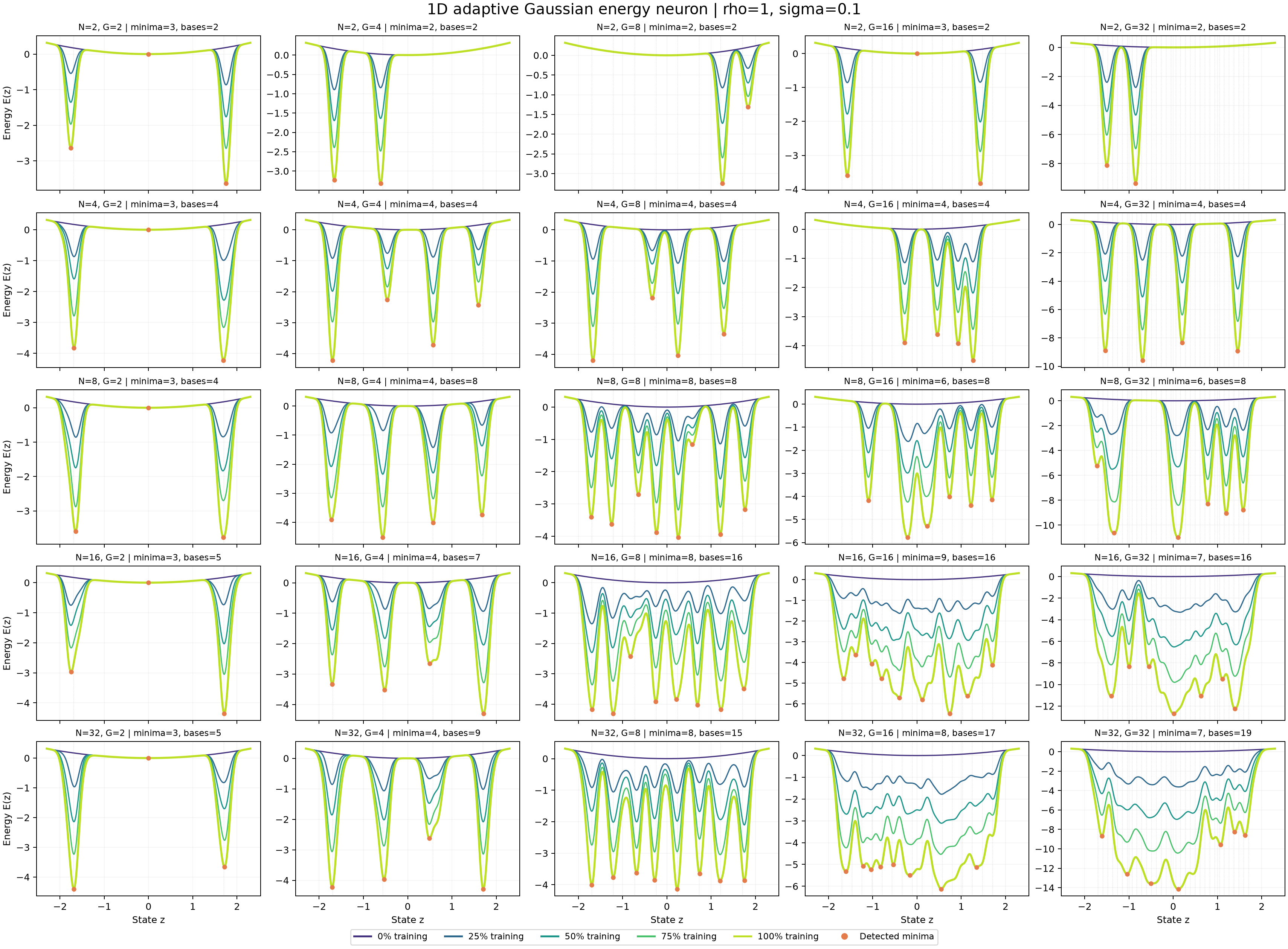}
	\caption{
		Evolution of one-dimensional adaptive Gaussian
		energy landscapes.
		Rows vary the maximum Gaussian basis budget
		$N$, while columns vary the number of input
		groups $G$. Colored curves show five training
		checkpoints, and orange markers indicate
		detected local minima.
		Distinct energy wells emerge through local
		plasticity, while high memory density can
		produce overlapping wells, attractor merging,
		and capacity saturation.
	}
	\label{fig:app_1d_evolution}
\end{figure*}

\paragraph{Experimental setup.}
The task is to learn a set of distinct scalar
memories from noisy observations without explicit
memory labels. We define $G$ target values
$\{\mu_g\}_{g=1}^{G}$ uniformly spaced within
$[-1.7,1.7]$. Each target value defines a memory
group from which observations are generated as
\begin{equation}
	u_t=\mu_{g_t}+\epsilon_t,
	\qquad \epsilon_t\sim\mathcal{N}(0,\tau^2),
\end{equation}
where $g_t$ is sampled uniformly from
$\{1,\ldots,G\}$.

We vary the
maximum Gaussian basis budget
$N\in\{2,4,8,16,32\}$ and the number of
target memories $G\in\{2,4,8,16,32\}$, yielding
25 experimental configurations. We use $M_0=0$,
$\sigma=0.1$, $\kappa=0.12$,
$\gamma=1.2$, $\eta=0.035$, $\lambda=0$,
$\nu=1.5$, $w_{\mathrm{init}}=0.05$, and $\rho=1$.
Allocation and plasticity follow
Eqs.~\eqref{eq:app_md_allocation}
and~\eqref{eq:app_md_hebbian}, respectively.
Setting $\rho=1$ isolates input-driven reinforcement.
Each configuration receives $150G$ training inputs.
At each step, a target memory is selected uniformly
at random and perturbed by Gaussian noise with
standard deviation $\tau=0.06$.
Each configuration is evaluated once using a
configuration-specific random seed for reproducibility.
Energy landscapes are recorded at 0\%, 25\%, 50\%,
75\%, and 100\% of training.

\paragraph{Attractor detection.}
After training, the energy landscape is evaluated
on a fixed grid of 1601 uniformly spaced points
over $[-2.3,2.3]$. The evaluation interval extends
beyond the target memory range to allow detection
of minima outside this range.
Local minima are identified using peak detection
on the negative energy profile
(\texttt{scipy.signal.find\_peaks};
\citealp{virtanen2020scipy}), with minimum prominence
$\max\{0.01,0.015(E_{\max}-E_{\min})\}$
and minimum separation of approximately $0.04$.
The resulting counts represent numerically
distinguishable minima rather than all mathematical
local minima. These thresholds were chosen to resolve distinct
energy wells while excluding minor fluctuations.

\paragraph{Attractor formation and capacity.}
Figure~\ref{fig:app_1d_evolution} shows the formation
of energy wells during training.
For example, with $N=8$ and $G=8$, eight minima are
detected, whereas with $N=32$ and $G=32$, the neuron
allocates 19 Gaussian components ($M=19$), forming
seven minima.
The separation between neighboring target memories
relative to the Gaussian width ($\Delta/\sigma$)
decreases from $4.86$ at $G=8$ to $1.10$ at $G=32$.
At higher memory densities, the novelty criterion
may limit component allocation, while Gaussian overlap
can lead to the merging of energy wells.
The number of allocated Gaussian components
therefore need not coincide with the number
of detected attractors, consistent with established
results on the modality of Gaussian mixtures
\citep{carreiraperpinan2003number}.

\subsection{Two-Dimensional Attractor Capacity and Hebbian Mixing}
\label{app:2d_attractor_capacity}

We investigate how Hebbian reinforcement, Gaussian
width, and memory load affect attractor formation,
associative memory capacity, and retrieval robustness
in a two-dimensional Energy Neuron.
\begin{figure*}[!b]
	\centering
	\includegraphics[width=0.95\textwidth]
	{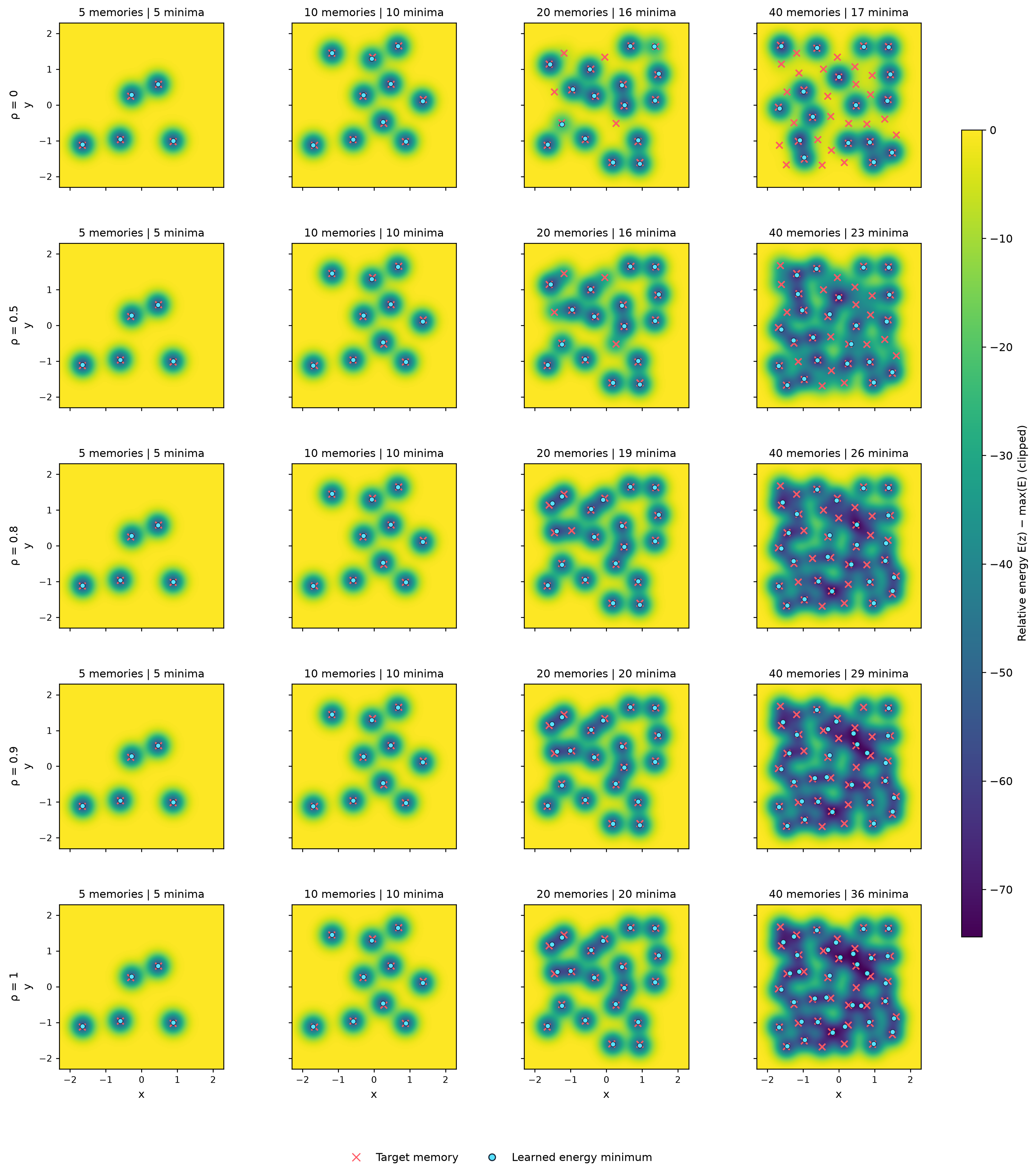}
\caption{Two-dimensional attractor formation under
	Hebbian mixing ($\sigma=0.22$).
	Columns correspond to memory loads
	$G\in\{5,10,20,40\}$, while rows vary the mixing
	coefficient $\rho\in\{0,0.5,0.8,0.9,1\}$.
	Red crosses indicate target memories, and cyan
	circles denote detected stable minima.
	Darker regions correspond to lower relative
	autonomous energy.
	At low memory loads, distinct attractors form
	across all tested values of $\rho$.
	At higher memory loads, larger values of $\rho$
	generally yield more detected minima in this
	realization,, reaching
	36 for $G=40$ at $\rho=1$. Results are shown
	for a single random seed.}
	\label{fig:app_2d_capacity}
\end{figure*}
\paragraph{Experimental setup.}
We consider a neuron with internal state
$z\in\mathbb{R}^{2}$ and the autonomous energy function
defined in Eq.~\eqref{eq:app_md_energy}.
The task is to store $G$ target memories
$\{\mu_g\}_{g=1}^{G}$, where $\mu_g\in\mathbb{R}^{2}$.
Target memories are sampled from the square
$[-1.7,1.7]^2$, subject to a minimum pairwise
Euclidean distance of $0.35$ in the quantitative
experiments. As in the one-dimensional experiment, training inputs
are generated by uniformly sampling target memories
and adding Gaussian noise,
\begin{equation}
	u_t=\mu_{g_t}+\epsilon_t,
	\qquad
	\epsilon_t\sim\mathcal{N}(0,\tau^2 I_2),
\end{equation}
where $g_t$ is sampled uniformly from
$\{1,\ldots,G\}$.
Gaussian centers are allocated adaptively during
training, without explicit memory labels. We first visualize the learned energy landscapes for
$G\in\{5,10,20,40\}$ and
$\rho\in\{0,0.5,0.8,0.9,1.0\}$ at
$\sigma=0.22$.
For the visualization, we use a minimum pairwise
memory separation of $0.48$, training noise
$\tau=0.02$, and $1{,}600G$ training presentations
with a single random seed.
We then perform quantitative sweeps over the same
memory loads, using
$\rho\in\{0,0.5,0.8,0.9,0.95,0.975,1.0\}$
and
$\sigma\in\{0.15,0.18,0.22,0.26,0.30\}$. We use a maximum Gaussian basis budget $N=361$,
$\kappa=0.025$, $\gamma=0.12$, $\eta=0.035$,
$\lambda=0$, $\nu=1.5$, and
$w_{\mathrm{init}}=0.05$.
The quantitative experiments use training-input noise
standard deviation $\tau=0.015$, and $1{,}600G$
training presentations.
Smaller memory sets are subsets of larger ones.
For each memory load and seed, all reinforcement
configurations receive identical training inputs.
Results are reported as mean and sample standard
deviation over five independent seeds.  After training, autonomous energy minimization
is initialized from target memories, allocated Gaussian
centers, clean retrieval states, and 80 additional
points sampled uniformly from $[-2,2]^2$.
Candidate minima are retained if the gradient norm
does not exceed $10^{-4}$ and the smallest Hessian
eigenvalue exceeds $10^{-6}$.
Candidates within $0.08$ of an already detected
minimum are discarded. Clean retrieval is performed by initializing retrieval
at the target memory itself.
Each retrieved state is assigned to its nearest
detected minimum if the distance is less than $0.16$.
Noisy retrieval is evaluated using ten independent
Gaussian perturbations per memory with per-coordinate
standard deviation $0.04$.
Retrieval is successful if the resulting state lies
within $0.16$ of the minimum uniquely assigned to
the target memory during clean retrieval.
Memories without a uniquely assigned minimum are
counted as retrieval failures.
Overall retrieval accuracy is computed across all
target memories.

\paragraph{Robustness and energy diagnostics.}
We test retrieval robustness by adding Gaussian noise
to target memories,
\begin{equation}
	u=\mu_g+\epsilon s\xi,
	\qquad
	\xi\sim\mathcal{N}(0,I_2),
\end{equation}
where $s$ is the median nearest-neighbor distance
between target memories and $\epsilon$ controls
the noise level.
We test
$\epsilon\in\{0,0.05,0.1,0.2,0.3,0.5,0.75,1,1.5,2\}$,
with ten perturbations per memory at each level. Conditional recovery is the fraction of successful
retrievals among memories with uniquely assigned
attractors.
We estimate the noise level $\epsilon_{50}$ at which
conditional recovery first drops to 50\% by linear
interpolation.
If no such crossing occurs, $\epsilon_{50}$ is left
undefined.
At $\epsilon=0.2$, we report retrieval accuracy
across all target memories (Retrieval@0.2) and
among memories with uniquely assigned attractors
(Conditional@0.2). To characterize energy well curvature, we report
the smallest Hessian eigenvalue across all detected
minima. For each minimum, we estimate energy barriers along
straight-line paths to its three nearest neighboring
minima (or fewer if unavailable).
The energy is evaluated at $K=101$ uniformly
spaced points along each path.
Each barrier is the maximum energy along the path
minus the energy at the starting minimum.
We retain the smallest barrier for each minimum
and report their median.
\paragraph{Effect of Hebbian mixing.}
Figure~\ref{fig:app_2d_capacity} shows the learned
energy landscapes for different values of $\rho$
at fixed Gaussian bandwidth $\sigma=0.22$.
At low memory loads ($G=5,10$), the number of
detected minima matches the number of target
memories across all tested mixing coefficients.
At higher memory loads, increasing $\rho$
increases the number of detected minima from
16 to 20 for $G=20$ and from 17 to 36 for $G=40$.
These results illustrate how Hebbian mixing
influences attractor formation under increasing
memory load.
\begin{table*}[t]
	\centering
	\caption{
		Effect of Hebbian mixing at fixed Gaussian width
		$\sigma=0.18$.
		$G$ is the number of target memories and $\rho$
		is the Hebbian mixing coefficient.
		Minima denotes the number of detected stable minima.
		Retrieval is the overall retrieval accuracy under
		Gaussian noise with standard deviation $0.04$.
		$\epsilon_{50}$ is the normalized noise level at which
		conditional recovery drops to 50\%.
		Barrier proxy is the median of the smallest estimated
		straight-line barriers from each minimum to its
		neighboring minima.
		Curvature is the smallest Hessian eigenvalue across
		all detected minima.
		Retrieval@0.2 and Conditional@0.2 denote retrieval
		accuracy at $\epsilon=0.2$ across all target memories
		and only those with uniquely assigned attractors,
		respectively.
		Results are reported as mean $\pm$ sample standard
		deviation across five seeds, excluding undefined values.
	}
	\label{tab:rho_at_sigma018}
	
	\begingroup
	\scriptsize
	\setlength{\tabcolsep}{3pt}
	\renewcommand{\arraystretch}{1.18}
	
	\begin{adjustbox}{max width=\textwidth}
		\begin{tabular}{@{}cclllllll@{}}
			\toprule
			$G$ & $\rho$ & Minima & Retrieval
			& $\epsilon_{50}$ & Barrier proxy & Curvature
			& Retrieval@0.2 & Conditional@0.2 \\
			\midrule
			
			5 & 0
			& $5.4 \pm 0.9$
			& $0.832 \pm 0.230$
			& $0.763 \pm 0.085$
			& $42.87 \pm 11.44$
			& $606.1 \pm 835.1$
			& $0.768 \pm 0.216$
			& $0.912 \pm 0.069$ \\
			
			& 0.5
			& $5.4 \pm 0.9$
			& $0.824 \pm 0.241$
			& $0.737 \pm 0.118$
			& $42.86 \pm 10.41$
			& $602.7 \pm 829.6$
			& $0.752 \pm 0.242$
			& $0.885 \pm 0.116$ \\
			
			& 0.95
			& $5.6 \pm 0.5$
			& $0.980 \pm 0.028$
			& $0.742 \pm 0.104$
			& $39.60 \pm 15.43$
			& $459.0 \pm 708.4$
			& $0.900 \pm 0.085$
			& $0.900 \pm 0.085$ \\
			
			\midrule
			
			10 & 0
			& $8.8 \pm 0.8$
			& $0.758 \pm 0.167$
			& $0.706 \pm 0.184$
			& $49.07 \pm 5.91$
			& $1583.0 \pm 84.0$
			& $0.682 \pm 0.149$
			& $0.898 \pm 0.029$ \\
			
			& 0.5
			& $9.2 \pm 0.8$
			& $0.836 \pm 0.166$
			& $0.692 \pm 0.167$
			& $46.46 \pm 4.56$
			& $1272.7 \pm 124.7$
			& $0.758 \pm 0.146$
			& $0.906 \pm 0.057$ \\
			
			& 0.95
			& $10.0 \pm 0.0$
			& $0.988 \pm 0.016$
			& $0.633 \pm 0.154$
			& $41.36 \pm 8.70$
			& $925.2 \pm 460.2$
			& $0.880 \pm 0.038$
			& $0.880 \pm 0.038$ \\
			
			\midrule
			
			20 & 0
			& $15.4 \pm 2.1$
			& $0.526 \pm 0.154$
			& $0.692 \pm 0.136$
			& $33.76 \pm 4.78$
			& $887.4 \pm 465.8$
			& $0.485 \pm 0.127$
			& $0.922 \pm 0.049$ \\
			
			& 0.5
			& $17.2 \pm 2.3$
			& $0.659 \pm 0.192$
			& $0.564 \pm 0.112$
			& $23.59 \pm 6.05$
			& $798.3 \pm 402.0$
			& $0.594 \pm 0.163$
			& $0.891 \pm 0.043$ \\
			
			& 0.95
			& $18.8 \pm 1.1$
			& $0.831 \pm 0.142$
			& $0.488 \pm 0.040$
			& $19.24 \pm 9.49$
			& $403.7 \pm 252.8$
			& $0.728 \pm 0.129$
			& $0.843 \pm 0.040$ \\
			
			\midrule
			
			40 & 0
			& $21.0 \pm 1.7$
			& $0.215 \pm 0.064$
			& $0.691 \pm 0.097$
			& $29.83 \pm 4.43$
			& $872.7 \pm 286.8$
			& $0.203 \pm 0.054$
			& $0.913 \pm 0.056$ \\
			
			& 0.5
			& $24.8 \pm 1.9$
			& $0.313 \pm 0.042$
			& $0.505 \pm 0.044$
			& $17.99 \pm 5.00$
			& $655.1 \pm 223.8$
			& $0.275 \pm 0.033$
			& $0.834 \pm 0.028$ \\
			
			& 0.95
			& $30.8 \pm 3.1$
			& $0.498 \pm 0.086$
			& $0.420 \pm 0.025$
			& $9.52 \pm 2.89$
			& $177.6 \pm 118.8$
			& $0.425 \pm 0.066$
			& $0.768 \pm 0.017$ \\
			
			\bottomrule
		\end{tabular}
	\end{adjustbox}
	\endgroup
\end{table*}
Table~\ref{tab:rho_at_sigma018} quantifies the effect
of Hebbian mixing at fixed Gaussian width $\sigma=0.18$.
Larger values of $\rho$ generally lead to higher
retrieval accuracy and more detected minima.
At fixed $\rho$, retrieval accuracy generally decreases
as the memory load increases. For example, at $G=20$, increasing $\rho$ from
$0$ to $0.95$ improves noisy retrieval accuracy
from $0.526\pm0.154$ to $0.831\pm0.142$.
At $G=40$, retrieval accuracy increases from
$0.215\pm0.064$ to $0.498\pm0.086$, while the
number of detected minima increases from
$21.0\pm1.7$ to $30.8\pm3.1$. Increasing $\rho$ also reduces the estimated energy
barriers and minimum curvature across all tested
memory loads. Thus, larger values of $\rho$ favor
the formation of distinct attractors and improve
overall retrieval, but produce weaker local
energy confinement.

\begin{figure*}[!b]
	\centering
	\includegraphics[width=\textwidth]{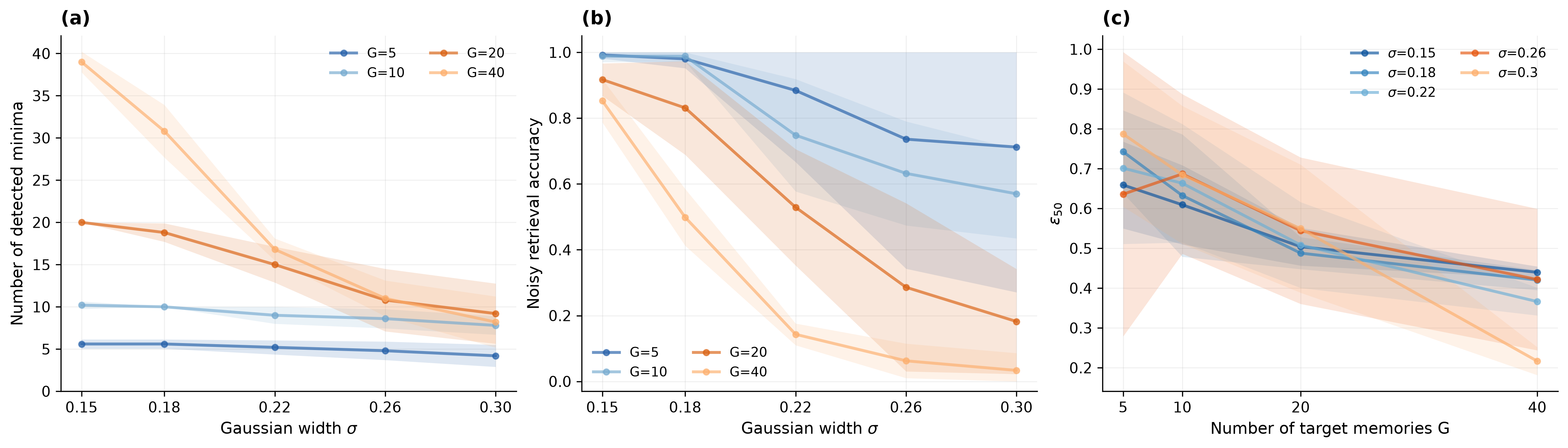}
	\caption{
		Effect of Gaussian width on attractor formation,
		associative retrieval, and robustness at fixed
		Hebbian mixing coefficient $\rho=0.95$.
		(a) Number of detected stable minima as a function
		of Gaussian width.
		(b) Noisy retrieval accuracy as a function of
		Gaussian width.
		(c) Conditional recovery threshold $\epsilon_{50}$
		as a function of memory load.
		Curves represent different memory loads
		$G\in\{5,10,20,40\}$ in (a,b), and Gaussian widths
		$\sigma\in\{0.15,0.18,0.22,0.26,0.30\}$ in (c).
		Solid lines indicate means and shaded regions
		indicate $\pm 1$ sample standard deviation across
		five seeds, excluding undefined values.
	}
	\label{fig:sigma_sweep_1x3}
\end{figure*}

\paragraph{Effect of Gaussian width.}
We next examine the effect of Gaussian width at
fixed $\rho=0.95$.
Table~\ref{tab:sigma_at_rho095_n20} reports the results
for $G=20$.
Increasing $\sigma$ generally reduces both the number
of detected minima and retrieval accuracy, with a
more pronounced reduction at higher memory loads. For example, at $G=20$, increasing $\sigma$ from
$0.15$ to $0.30$ reduces the number of detected
minima from $20.0\pm0.0$ to $9.2\pm3.6$,
while noisy retrieval accuracy falls from
$0.917\pm0.049$ to $0.182\pm0.160$.
At $G=40$, retrieval accuracy decreases from
$0.853$ to $0.034$ over the same range of
Gaussian widths. The same trend holds for noise scaled by memory
spacing ($\epsilon=0.2$) instead of a fixed
standard deviation of $0.04$.
Overall retrieval accuracy decreases sharply with
increasing $\sigma$, whereas conditional recovery
declines more gradually.
This suggests that broader Gaussian components
primarily reduce the number of individually
retrievable memories, while memories that retain
uniquely assigned attractors remain relatively
robust to noise.

Figure~\ref{fig:sigma_sweep_1x3} shows that
increasing $\sigma$ reduces the number of detected
minima, particularly at higher memory loads (a),
and decreases retrieval accuracy (b).
Conditional noise tolerance $\epsilon_{50}$
generally decreases with increasing memory load (c),
while its dependence on $\sigma$ is not monotonic.
At larger $\sigma$, neighboring Gaussian components
overlap more strongly, which may explain the merging
of energy wells. At $G=20$ and $\rho=0.95$, $\epsilon_{50}$
varies between approximately $0.49$ and $0.55$,
despite a sharp decrease in overall retrieval accuracy.
At fixed $\sigma=0.18$ and $G=40$, increasing $\rho$
from $0$ to $0.95$ reduces $\epsilon_{50}$ from
$0.691\pm0.097$ to $0.420\pm0.025$, even though
overall retrieval accuracy improves.
Note that $\epsilon_{50}$ is computed only for memories
with uniquely assigned attractors, and these memories
may differ between configurations. At $G=20$ and $\rho=0.95$, increasing $\sigma$
from $0.15$ to $0.30$ reduces the minimum curvature
from $1311.4\pm374.3$ to $145.6\pm69.0$.
The estimated energy barriers also vary with $\sigma$,
but not monotonically.
These estimates are based on straight-line paths
between minima rather than minimum-energy paths.

\begin{table*}[t]
	\centering
	\caption{
		Effect of Gaussian width $\sigma$ at fixed Hebbian
		mixing $\rho=0.95$ and memory load $G=20$.
		Minima denotes the number of detected stable minima.
		Retrieval is the overall retrieval accuracy under
		Gaussian noise with standard deviation $0.04$.
		$\epsilon_{50}$ is the normalized noise level at which
		conditional recovery first drops to 50\%.
		Barrier proxy is the median of the smallest estimated
		straight-line barriers from each minimum to its
		neighboring minima.
		Curvature is the smallest Hessian eigenvalue across
		all detected minima.
		Retrieval@0.2 and Conditional@0.2 denote retrieval
		accuracy under Gaussian noise with standard deviation
		$0.2s$, where $s$ is the median nearest-neighbor
		distance between target memories.
		The former is evaluated across all target memories,
		and the latter only across memories with uniquely
		assigned attractors.
		Results are reported as mean $\pm$ sample standard
		deviation across five seeds, excluding undefined values.
	}
	\label{tab:sigma_at_rho095_n20}
	
	\begingroup
	\scriptsize
	\setlength{\tabcolsep}{3pt}
	\renewcommand{\arraystretch}{1.12}
	
	\begin{adjustbox}{max width=\textwidth}
		\begin{tabular}{@{}cclllllll@{}}
			\toprule
			$G$ & $\sigma$ & Minima & Retrieval
			& $\epsilon_{50}$ & Barrier proxy & Curvature
			& Retrieval@0.2 & Conditional@0.2 \\
			\midrule
			
			20 & 0.15
			& $20.0 \pm 0.0$
			& $0.917 \pm 0.049$
			& $0.504 \pm 0.047$
			& $28.48 \pm 10.90$
			& $1311.4 \pm 374.3$
			& $0.816 \pm 0.048$
			& $0.869 \pm 0.033$ \\
			
			& 0.18
			& $18.8 \pm 1.1$
			& $0.831 \pm 0.142$
			& $0.488 \pm 0.040$
			& $19.24 \pm 9.49$
			& $403.7 \pm 252.8$
			& $0.728 \pm 0.129$
			& $0.843 \pm 0.040$ \\
			
			& 0.22
			& $15.0 \pm 2.1$
			& $0.529 \pm 0.177$
			& $0.508 \pm 0.108$
			& $15.00 \pm 6.16$
			& $245.0 \pm 75.9$
			& $0.457 \pm 0.150$
			& $0.809 \pm 0.087$ \\
			
			& 0.26
			& $10.8 \pm 3.7$
			& $0.286 \pm 0.256$
			& $0.544 \pm 0.184$
			& $21.82 \pm 9.24$
			& $207.1 \pm 96.2$
			& $0.249 \pm 0.203$
			& $0.795 \pm 0.123$ \\
			
			& 0.30
			& $9.2 \pm 3.6$
			& $0.182 \pm 0.160$
			& $0.549 \pm 0.161$
			& $20.10 \pm 12.72$
			& $145.6 \pm 69.0$
			& $0.153 \pm 0.135$
			& $0.753 \pm 0.099$ \\
			
			\bottomrule
		\end{tabular}
	\end{adjustbox}
	\endgroup
\end{table*}

Both Hebbian mixing and Gaussian width affect
associative memory capacity.
Larger values of $\rho$ improve memory separation
under high load, but interference remains.
Narrower Gaussian kernels preserve more distinct
attractors, whereas broader kernels reduce memory
capacity and retrieval accuracy.
The number of detected minima alone is therefore
insufficient to characterize associative memory.
Memory assignment, retrieval accuracy, and
robustness must also be considered.

\subsection{Multidimensional Attractor Capacity and Gaussian-Width Sensitivity}
\label{sec:associative_capacity}

We extend the previous analysis to multidimensional
energy landscapes, examining how associative memory
capacity and retrieval depend on representation
dimensionality, memory load, and Gaussian width.

\paragraph{Experimental setup.}
In this subsection, $N$ denotes the number of target
memories (denoted by $G$ in the preceding experiments),
while $M_{\max}$ denotes the maximum Gaussian basis
budget.
We perform two parameter sweeps, both using
representation dimensionalities
$d\in\{2,4,8,16,32,64,128,256,512\}$.
In the first sweep, we fix the Gaussian width
$\sigma=0.3$ and vary the number of target memories
$N\in\{10,20,40,80\}$ for each dimensionality.
In the second sweep, we fix the number of target
memories at $N=20$ and vary the Gaussian width
$\sigma\in\{0.1,0.3,0.5,0.7,0.9,0.95,1.0\}$
for each dimensionality.

Target memories are sampled uniformly from
$[-1.7,1.7]^2$ for $d=2$, retaining the sampling
domain of the preceding two-dimensional experiment,
and from a ball of radius $1.7$ for $d>2$ to
maintain rotational symmetry and a dimension-independent
bound on the memory norm.
In both cases, a minimum pairwise Euclidean
distance of $0.25$ is enforced between target
memories.
Each neuron starts without Gaussian components
($M_0=0$), with a maximum basis budget of
$M_{\max}=361$, inherited from the
two-dimensional experimental setup and kept
fixed across all dimensions.
We use $\rho=0.95$, $\kappa=0.12$, $\gamma=1.2$,
$\eta=0.035$, $\lambda=0$, $\nu=1.5$, and
$w_{\mathrm{init}}=0.05$.
Each configuration receives $1{,}600N$ training
inputs generated by uniformly sampling target
memories and adding isotropic Gaussian noise:
\begin{equation}
	\mathbf{x}=\mathbf{m}_i+\boldsymbol{\epsilon},
	\qquad
	\boldsymbol{\epsilon}\sim
	\mathcal{N}\left(
	\mathbf{0},
	\frac{\sigma_{\mathrm{noise}}^2}{d}\mathbf{I}_d
	\right),
\end{equation}
where $\sigma_{\mathrm{noise}}=0.085$ and
$\mathbf{I}_d$ is the $d$-dimensional identity matrix.
The expected squared noise norm is
\begin{equation}
	\mathbb{E}\|\boldsymbol{\epsilon}\|_2^2
	=\sum_{j=1}^{d}\mathbb{E}[\epsilon_j^2]
	=d\frac{\sigma_{\mathrm{noise}}^2}{d}
	=\sigma_{\mathrm{noise}}^2.
\end{equation}
Thus, the root-mean-square noise norm remains
constant across dimensions:
\begin{equation}
	\sqrt{\mathbb{E}\|\boldsymbol{\epsilon}\|_2^2}
	=\sigma_{\mathrm{noise}}.
\end{equation}
Without this normalization, a fixed per-coordinate
noise variance would result in a root-mean-square
noise norm growing as $\sqrt{d}$.

For each dimension, memory load, and seed,
the target memories and training inputs are
identical across Gaussian widths within each sweep.

Stable minima are detected using the procedure
described in the preceding experiment, with
100 additional random starting points and a
merging tolerance of $0.08s$, where $s$ is the
median nearest-neighbor distance between target
memories.

Retrieval is evaluated using perturbed memories
\begin{equation}
	\mathbf{u}=\mathbf{m}_i+
	\epsilon s\frac{\boldsymbol{\xi}}{\|\boldsymbol{\xi}\|_2},
	\qquad
	\boldsymbol{\xi}\sim\mathcal{N}(\mathbf{0},\mathbf{I}_d),
\end{equation}
We evaluate perturbation magnitudes
$\epsilon\in\{0,0.05,0.1,0.2,0.3,0.5,0.75,1,1.5,2\}$,
with ten trials per memory at each level.
We report overall retrieval accuracy at $\epsilon=0.2$
and estimate $\epsilon_{50}$ by linear interpolation
at the first 50\% crossing of the conditional
recovery curve.
If no crossing occurs, $\epsilon_{50}$ is left undefined.
Retrieval is successful if the resulting state
lies within $0.16s$ of the uniquely assigned
attractor. Memories without uniquely assigned
attractors are counted as retrieval failures.
Results are reported as mean and sample standard
deviation across five seeds.

\begin{figure*}[!t]
    \centering
    \includegraphics[width=\textwidth]
        {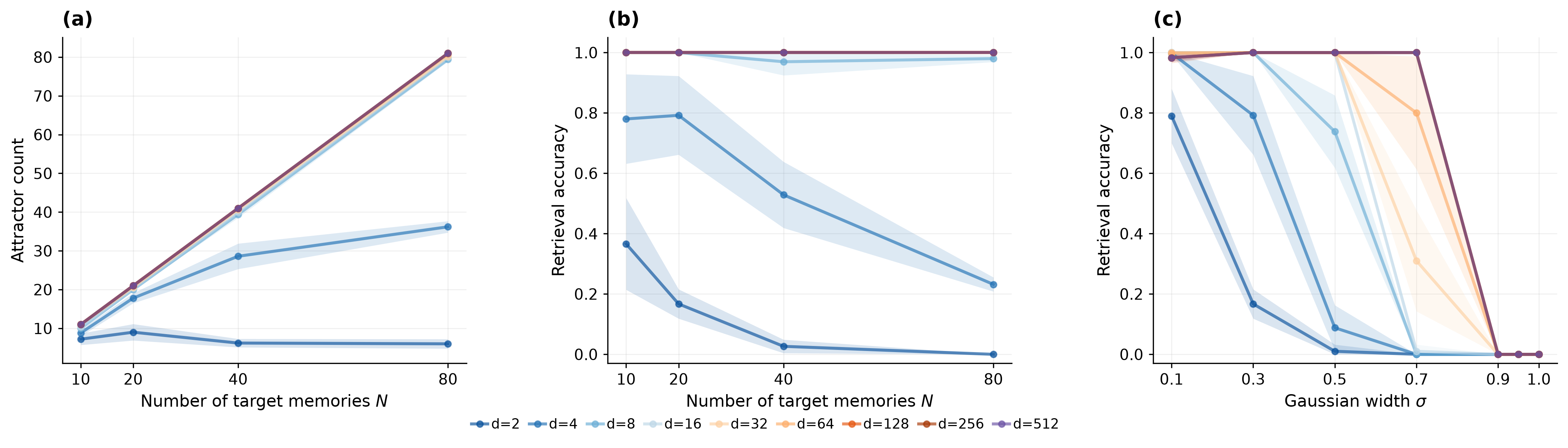}

    \caption{
    	\textbf{Multidimensional attractor capacity and Gaussian-width
    		sensitivity.}
    	(a) Number of detected stable attractors and
    	(b) retrieval accuracy as functions of the target
    	memory count $N$ at fixed Gaussian width $\sigma=0.3$.
    	(c) Retrieval accuracy as a function of Gaussian width
    	$\sigma$ at fixed $N=20$.
    	Dimensionality varies from $d=2$ to $d=512$,
    	with consistent colors across panels.
    	Higher-dimensional representations exhibit
    	approximately linear attractor scaling and
    	maintain high retrieval accuracy over a
    	broader range of Gaussian widths.
    	Curves show means across five independent runs;
    	shaded regions indicate one standard deviation.
    }
    \label{fig:hebbian_capacity}
\end{figure*}

\paragraph{Dimensional scaling of attractor formation.}
Figure~\ref{fig:hebbian_capacity}(a) shows the
dependence of attractor formation on representation
dimensionality at fixed $\sigma=0.3$, while
Table~\ref{tab:multidimensional_capacity} provides
additional diagnostics at the highest memory load
($N=80$).
At $d=2$, the number of detected attractors remains
between 6 and 9 as the number of target memories
increases from 10 to 80, indicating capacity saturation.

At $d=4$, the number of detected attractors increases
with memory load but scales sublinearly at larger $N$,
reaching $36.2\pm1.5$ at $N=80$.

For $d\geq128$, 81 stable minima are consistently
detected despite having only 80 allocated Gaussian
components, showing that the number of attractors
need not equal the number of components.

These results show a transition from attractor
saturation in low-dimensional representations to
approximately linear scaling with memory load
in higher dimensions.

\begin{table*}[t]
	\centering
	\caption{
		Associative memory capacity and energy landscape
		properties at fixed memory load $N=80$ and Gaussian
		width $\sigma=0.3$.
		Results are reported as mean $\pm$ sample standard
		deviation over five seeds.
		A dash indicates an undefined value.
	}
	\label{tab:multidimensional_capacity}
	\scriptsize
	\begin{tabular}{rrrrrr}
		\toprule
		$d$ & Attractors & Allocated centers &
		Retrieval accuracy & $\epsilon_{50}$ &
		Min. curvature \\
		\midrule
		2
		& $6.0\pm1.2$
		& $47.0\pm1.7$
		& $0.000\pm0.000$
		& --
		& $218.09\pm36.20$ \\
		4
		& $36.2\pm1.5$
		& $77.6\pm2.2$
		& $0.232\pm0.023$
		& $0.786\pm0.042$
		& $61.47\pm12.58$ \\
		8
		& $79.4\pm0.5$
		& $80.0\pm0.0$
		& $0.980\pm0.011$
		& $1.249\pm0.069$
		& $148.05\pm72.37$ \\
		16
		& $80.0\pm0.0$
		& $80.0\pm0.0$
		& $1.000\pm0.000$
		& $1.193\pm0.017$
		& $485.94\pm10.42$ \\
		32
		& $80.2\pm0.4$
		& $80.0\pm0.0$
		& $1.000\pm0.000$
		& $0.889\pm0.005$
		& $393.95\pm220.31$ \\
		64
		& $80.8\pm0.4$
		& $80.0\pm0.0$
		& $1.000\pm0.000$
		& $0.861\pm0.005$
		& $101.38\pm226.45$ \\
		128
		& $81.0\pm0.0$
		& $80.0\pm0.0$
		& $1.000\pm0.000$
		& $0.744\pm0.009$
		& $0.117\pm0.001$ \\
		256
		& $81.0\pm0.0$
		& $80.0\pm0.0$
		& $1.000\pm0.000$
		& $0.834\pm0.002$
		& $0.120\pm0.000$ \\
		512
		& $81.0\pm0.0$
		& $80.0\pm0.0$
		& $1.000\pm0.000$
		& $0.643\pm0.008$
		& $0.121\pm0.000$ \\
		\bottomrule
	\end{tabular}
\end{table*}
\paragraph{Retrieval accuracy and memory capacity.}
Figure~\ref{fig:hebbian_capacity}(b) shows how
retrieval accuracy depends on representation
dimensionality and memory load.
For $d=2$, retrieval accuracy decreases from
approximately 0.36 at $N=10$ to nearly zero at
$N=80$. At $d=4$, retrieval accuracy reaches
approximately 0.79 at $N=20$ but decreases to
0.23 at $N=80$.

At $d=8$, retrieval accuracy remains approximately
0.97 or higher across all tested memory loads.
For $d\geq16$, retrieval is nearly perfect
throughout the tested range, including at $N=80$.

Thus, at fixed $\sigma=0.3$, retrieval accuracy
decreases with memory load in low-dimensional
representations, whereas for $d\geq8$ it remains
high throughout the tested range.

Interestingly, despite perfect retrieval at $\epsilon=0.2$ for
$d\geq16$ at $N=80$, conditional noise robustness
does not increase monotonically with dimensionality
(Table~\ref{tab:multidimensional_capacity}).
The highest $\epsilon_{50}$ is observed at $d=8$
($1.249\pm0.069$), compared with $0.643\pm0.008$
at $d=512$.

\paragraph{Gaussian-width sensitivity.}
Figure~\ref{fig:hebbian_capacity}(c) shows retrieval
accuracy as a function of Gaussian width at $N=20$.
At $\sigma=0.1$, retrieval is nearly perfect for most
dimensions, except for $d=2$.
At $\sigma=0.3$, retrieval accuracy is approximately
0.17 for $d=2$ but remains near-perfect for $d\geq8$.
At $\sigma=0.5$, accuracy falls to approximately
0.05 for $d=4$, while $d=8$ retains 0.71.
At $\sigma=0.7$, retrieval remains perfect for
$d\geq128$. However, at $\sigma\geq0.9$, retrieval
accuracy drops to zero across all tested dimensions.

In our experiments, higher-dimensional representations
support approximately linear attractor scaling with
memory count and tolerate broader Gaussian components.
A possible contributing factor is the concentration
of pairwise distances in high-dimensional spaces
\citep{vershynin2018high}.
Increasing $\sigma$ increases both Gaussian overlap
and the distance threshold for allocating new components.
Both effects may contribute to retrieval failure,
which occurs at sufficiently large $\sigma$ in all
tested dimensions.
Effective memory capacity thus depends on dimensionality,
Gaussian width, and the geometry and separation of
the target memories.

\subsection{Continual Learning and Resistance to Catastrophic Forgetting}
\label{sec:continual_learning}

Sequential learning can interfere with previously
acquired information
\citep{mccloskey1989,parisi2019}.
We investigate whether a single Energy Neuron
can acquire new associative memories through
Hebbian learning without replay while retaining
previously acquired memories.
The central challenge is preserving existing
attractors as new memories modify the shared
energy landscape.
\paragraph{Experimental setup.}
Each neuron starts without Gaussian components
($M_0=0$), with a maximum basis budget of
$M_{\max}=361$. We use $\rho=0.95$, $\eta=0.035$,
$\kappa=0.12$, $\gamma=1.2$, $\lambda=0$,
$\nu=1.5$, and $w_{\mathrm{init}}=0.05$.

State relaxation is implemented using L-BFGS-B
\citep{byrd1995limited} with analytical energy
gradients, coordinate bounds of $[-2.3,2.3]$,
and a maximum of 65 iterations per relaxation phase.
Retrieval consists of conditioned relaxation
followed by autonomous relaxation.

After each task, we evaluate retrieval of all
previously introduced patterns without providing
task identity.
We consider $T=10$ sequential tasks, each introducing
$K=5$ new patterns ($50$ memories in total), with
$d\in\{4,8,16,32,64,128,256,512\}$.
Patterns are sampled from a ball of radius $1.7$,
with a minimum pairwise separation of $0.68$
enforced across all memories.
Each task contains $8{,}000$ Hebbian updates,
using only its five new patterns sampled uniformly
and perturbed by isotropic Gaussian noise with
per-coordinate standard deviation
\begin{equation}
	\tau(d)=0.06\min\left(1,\sqrt{\frac{256}{d}}\right).
\end{equation}
The corresponding root-mean-square noise norm is
\begin{equation}
	\sqrt{d}\,\tau(d)=0.06\min(\sqrt{d},16).
\end{equation}
This maintains a constant per-coordinate noise
standard deviation up to $d=256$ and caps the
total root-mean-square noise norm thereafter.

Each neuron starts without Gaussian components
($M_0=0$), with a maximum basis budget of
$M_{\max}=361$.
We use $\rho=0.95$, $\eta=0.035$, $\kappa=0.12$,
$\gamma=1.2$, $\lambda=0$, $\nu=1.5$, and
$w_{\mathrm{init}}=0.05$.

After each task, we evaluate retrieval of all
previously introduced patterns without providing
task identity.
Each pattern is tested with ten noisy cues
at a perturbation distance of $0.2\Delta_t$,
where $\Delta_t$ is the median nearest-neighbor
distance between the patterns introduced so far.
We measure retrieval separately for old and new
memories, the number of exclusive attractors,
and the number of allocated Gaussian components.
Between successive tasks, we also track attractor
survival, displacement, cue retention, and changes
in old-memory retrieval.
For each previously introduced memory, we initialize
autonomous relaxation from its preceding clean
retrieval state. Survival is recorded if the new
state is a stable minimum and its Euclidean
displacement is less than $0.25$.
The reported survival rate is computed across old
memories between tasks 9 and 10.
Energy barriers and conditional noise robustness
$\epsilon_{50}$ are used to further characterize
attractor stability. We estimate $\epsilon_{50}$ using perturbation
levels $\epsilon\in\{0,0.2,0.5,1,2,4\}$,
with ten trials per memory at each level.

Results are reported as mean and sample standard
deviation across five seeds.
\paragraph{Dimension-adaptive Gaussian width.}
The energy landscape is
\begin{equation}
E(z)=\frac{\kappa}{2}\|z\|^2-
\sum_{j=1}^{M}w_j
\exp\left(-\frac{\|z-c_j\|^2}{2\sigma(d)^2}\right).
\end{equation}
At fixed per-coordinate noise variance, Gaussian
activation decreases with increasing dimensionality
when the Gaussian width is held constant.
For isotropic perturbations
$\xi\sim\mathcal{N}(0,\tau^2 I_d)$,
\begin{equation}
\mathbb{E}\|\xi\|^2=d\tau^2,
\qquad
\mathbb{E}\left[
e^{-\|\xi\|^2/(2\sigma^2)}
\right]
=
\left(1+\frac{\tau^2}{\sigma^2}\right)^{-d/2}.
\label{eq:gaussian_overlap_dimension}
\end{equation}
Thus, at fixed $\sigma$ and $\tau$, Gaussian activation
decays exponentially with dimension. Maintaining
approximately constant activation requires
$\sigma^2\propto d\tau^2$, motivating
$\sigma\propto\sqrt{d}$ when $\tau$ is constant.

We therefore examine
\begin{equation}
\boxed{
\sigma(d)=\min\left(
0.20\sqrt{\frac{d}{2}},\,0.60
\right).
}
\label{eq:adaptive_sigma_continual}
\end{equation}
The cap $0.60$ limits excessive overlap between
neighboring memories; its numerical value is a
design choice rather than a theoretically optimal bound.

\paragraph{Noise-aware allocation.}
Observational noise may cause different observations
of the same memory to be treated as distinct memories,
leading to redundant Gaussian allocation.
For two independent Gaussian perturbations
$\xi_1,\xi_2\sim\mathcal{N}(0,\tau^2 I_d)$,
the expected squared distance between two
observations of the same memory is
\begin{equation}
	\mathbb{E}\|\xi_1-\xi_2\|^2=2d\tau^2.
\end{equation}
Thus, the characteristic noise-induced separation
is $\sqrt{2d}\,\tau$.

To reduce redundant allocation, we adjust the
minimum distance required to create a new Gaussian.
Given an input $\mathbf{x}$ and existing Gaussian
centers $\{\boldsymbol{\mu}_j\}_{j=1}^{M}$,
a new Gaussian is allocated if
\begin{equation}
	\min_{1\leq j\leq M}
	\|\mathbf{x}-\boldsymbol{\mu}_j\|
	>\delta_{\mathrm{alloc}}.
\end{equation}
We define the noise-aware allocation threshold as
\begin{equation}
	\delta_{\mathrm{alloc}}(d)
	=\kappa_{\mathrm{alloc}}
	\max\left(\sigma(d),\sqrt{2d}\,\tau(d)\right),
	\label{eq:noise_aware_allocation}
\end{equation}
where $\kappa_{\mathrm{alloc}}=1.5$ controls the
minimum separation required for allocation.

\begin{table*}[t]
	\centering
	\caption{
		Replay-free continual associative memory after
		ten sequential tasks of five memories each
		($50$ total), with $\rho=0.95$.
		The fixed configuration uses $\sigma=0.20$
		and noise-independent allocation.
		The adaptive configuration uses
		$\sigma(d)=\min(0.20\sqrt{d/2},0.60)$
		and noise-aware allocation.
		$M$ denotes the number of allocated Gaussian
		centers, Exclusive the number of memories
		assigned to distinct stable attractors,
		and Survival the percentage of old memories
		whose preceding clean retrieval states relax
		to stable minima within the displacement
		tolerance between tasks 9 and 10.
		Values are mean $\pm$ standard deviation
		over five seeds.
	}
	\label{tab:continual_memory}
	\begingroup
	\scriptsize
	\setlength{\tabcolsep}{4pt}
	\renewcommand{\arraystretch}{1.15}
	\begin{adjustbox}{max width=\textwidth}
		\begin{tabular}{@{}c|cc|cc|cc|cc@{}}
			\toprule
			& \multicolumn{2}{c|}{$M$}
			& \multicolumn{2}{c|}{Exclusive (/50)}
			& \multicolumn{2}{c|}{Retrieval (\%)}
			& \multicolumn{2}{c}{Survival (\%)} \\
			
			\cmidrule(lr){2-3}
			\cmidrule(lr){4-5}
			\cmidrule(lr){6-7}
			\cmidrule(lr){8-9}
			
			$d$
			& Fixed & Adaptive
			& Fixed & Adaptive
			& Fixed & Adaptive
			& Fixed & Adaptive \\
			\midrule
			
			4
			& $123.8\pm8.8$ & $52.0\pm0.7$
			& $50.0\pm0.0$ & $45.6\pm1.7$
			& $99.8\pm0.2$ & $89.6\pm3.4$
			& $96.9\pm3.7$ & $93.8\pm3.3$ \\
			
			8
			& $361.0\pm0.0$ & $50.0\pm0.0$
			& $44.4\pm3.2$ & $45.0\pm2.2$
			& $88.8\pm6.4$ & $90.0\pm4.5$
			& $100.0\pm0.0$ & $96.0\pm2.4$ \\
			
			16
			& $361.0\pm0.0$ & $50.0\pm0.0$
			& $5.0\pm0.0$ & $40.8\pm7.7$
			& $10.0\pm0.0$ & $81.6\pm15.4$
			& $100.0\pm0.0$ & $91.1\pm5.7$ \\
			
			32
			& $361.0\pm0.0$ & $50.0\pm0.0$
			& $5.0\pm0.0$ & $50.0\pm0.0$
			& $10.0\pm0.0$ & $100.0\pm0.0$
			& $100.0\pm0.0$ & $99.1\pm1.2$ \\
			
			64
			& $361.0\pm0.0$ & $50.0\pm0.0$
			& $5.0\pm0.0$ & $50.0\pm0.0$
			& $10.0\pm0.0$ & $100.0\pm0.0$
			& $100.0\pm0.0$ & $100.0\pm0.0$ \\
			
			128
			& $361.0\pm0.0$ & $50.0\pm0.0$
			& $0.0\pm0.0$ & $50.0\pm0.0$
			& $0.0\pm0.0$ & $100.0\pm0.0$
			& $100.0\pm0.0$ & $100.0\pm0.0$ \\
			
			256
			& $361.0\pm0.0$ & $50.0\pm0.0$
			& $0.0\pm0.0$ & $50.0\pm0.0$
			& $0.0\pm0.0$ & $100.0\pm0.0$
			& $100.0\pm0.0$ & $100.0\pm0.0$ \\
			
			512
			& $361.0\pm0.0$ & $50.0\pm0.0$
			& $0.0\pm0.0$ & $50.0\pm0.0$
			& $0.0\pm0.0$ & $100.0\pm0.0$
			& $100.0\pm0.0$ & $100.0\pm0.0$ \\
			
			\bottomrule
		\end{tabular}
	\end{adjustbox}
	\endgroup
\end{table*}
\begin{figure*}[t]
    \centering

    \begin{subfigure}[t]{0.325\textwidth}
        \centering
        \includegraphics[width=\linewidth,draft=false]
        {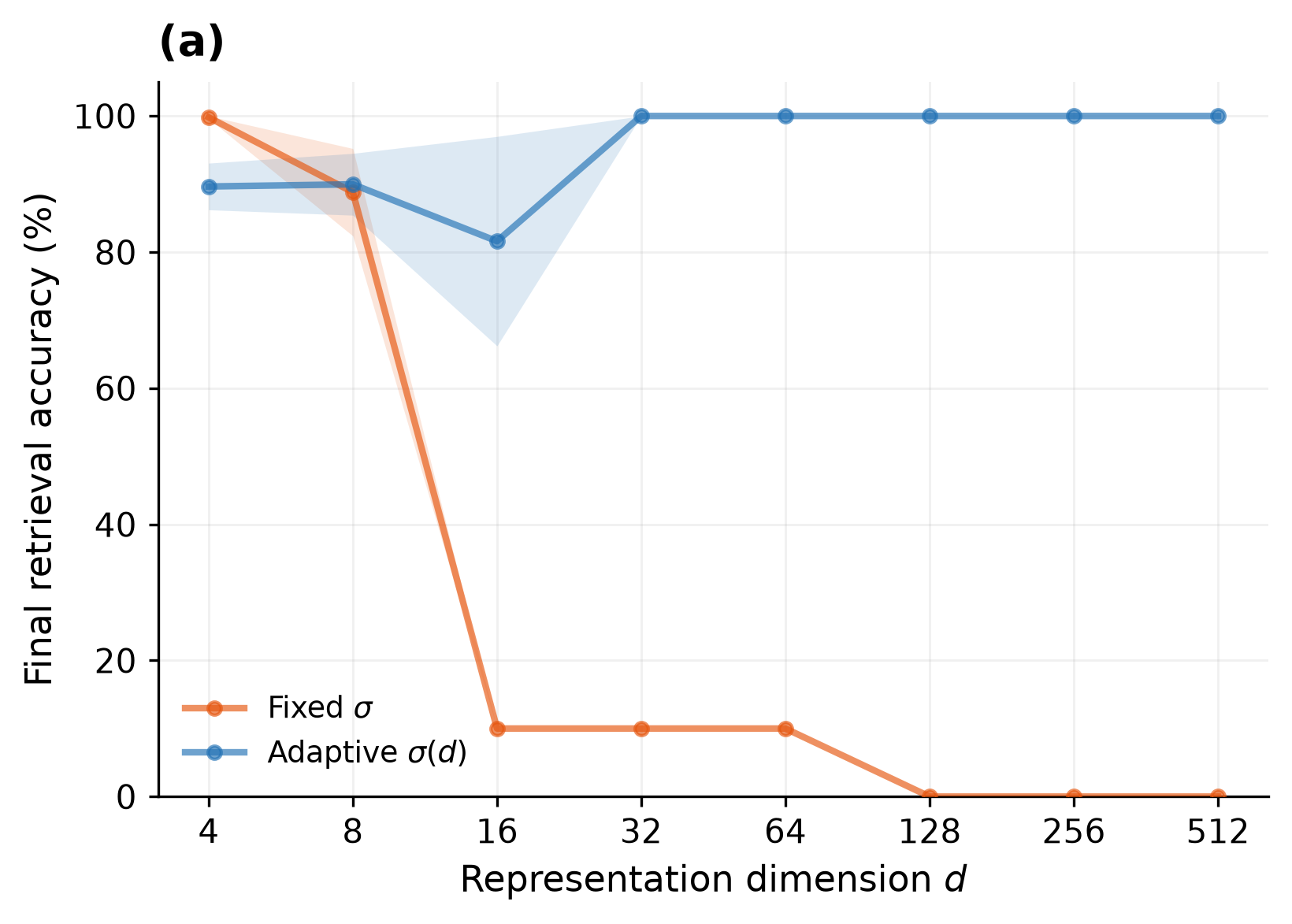}
    \end{subfigure}
    \hfill
    \begin{subfigure}[t]{0.325\textwidth}
        \centering
        \includegraphics[width=\linewidth,draft=false]
        {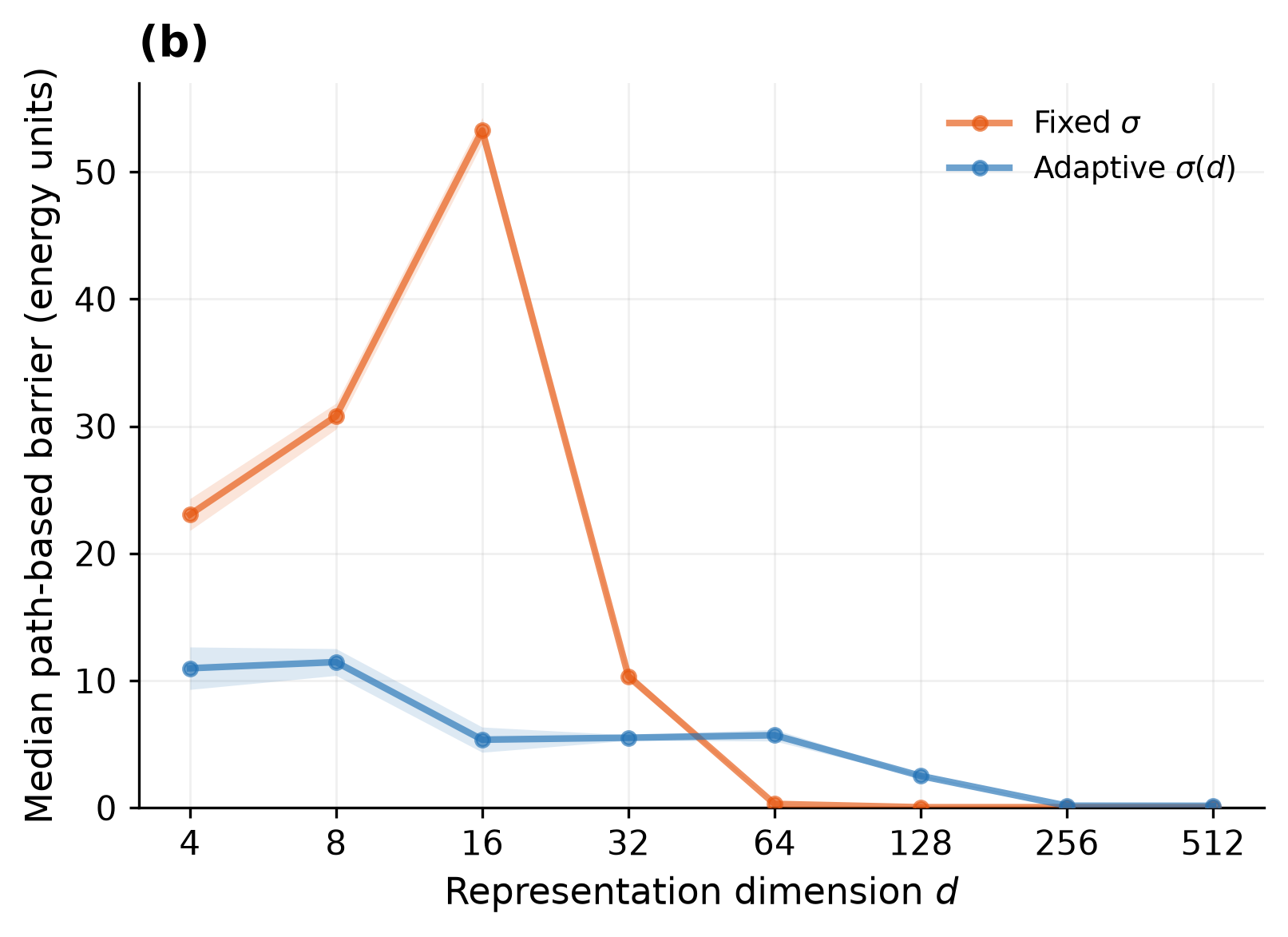}
    \end{subfigure}
    \hfill
    \begin{subfigure}[t]{0.325\textwidth}
        \centering
        \includegraphics[width=\linewidth,draft=false]
        {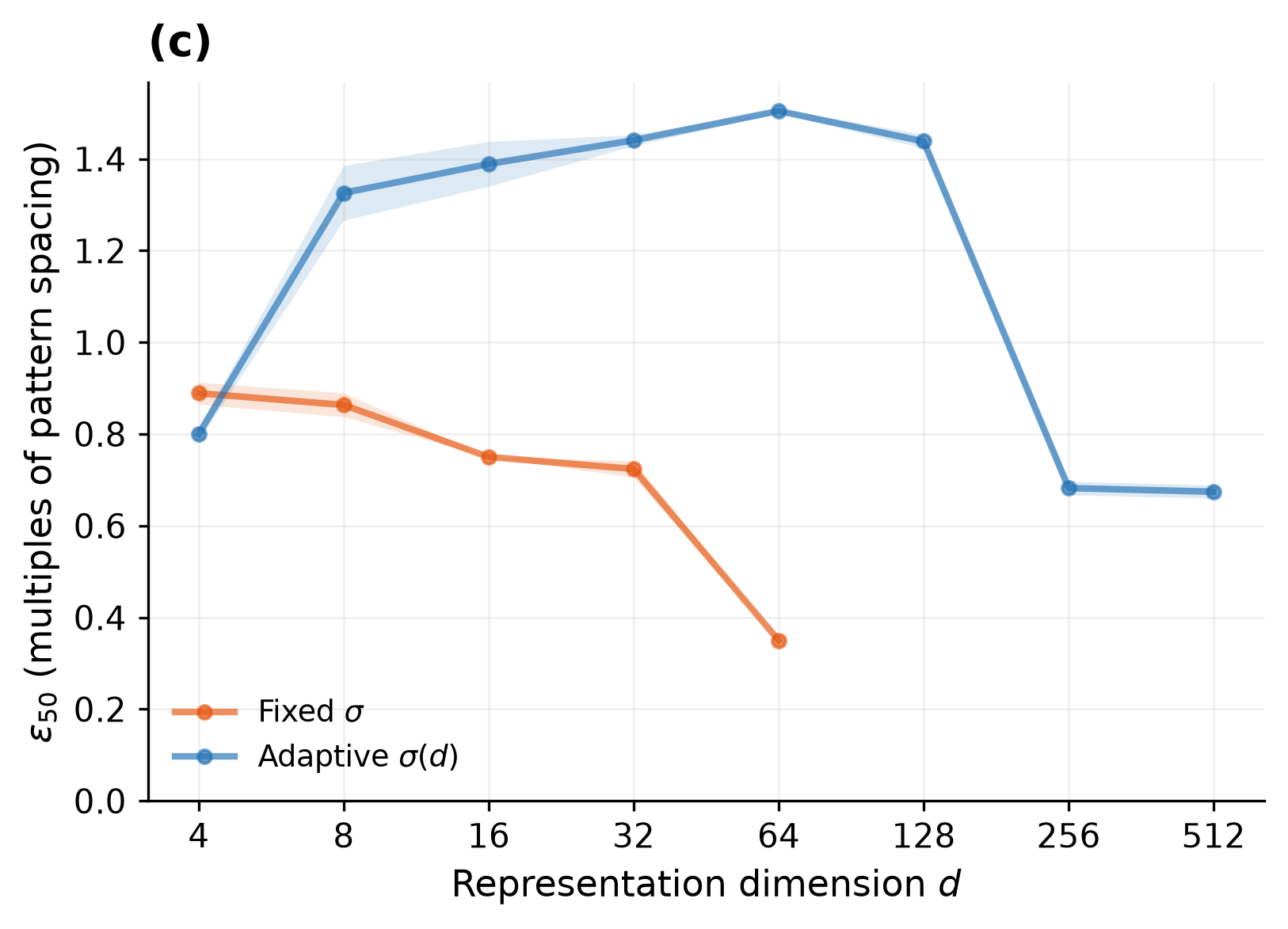}
    \end{subfigure}

    \caption{
    Continual associative-memory performance across
    representation dimensions $d$ after ten sequential
    tasks ($50$ target memories, $\rho=0.95$).
    \textbf{(a)} Final retrieval accuracy.
    \textbf{(b)} Median path-based energy-barrier proxy
    between learned minima.
    \textbf{(c)} Noise robustness $\epsilon_{50}$,
    defined as the perturbation level at which
    conditional retrieval success falls to $50\%$,
    normalized by median nearest-neighbor
    pattern spacing.
    Curves show mean $\pm$ standard deviation
    across five random seeds.
    The fixed-width configuration uses
    $\sigma=0.20$ and the original allocation rule;
    the adaptive configuration uses
    $\sigma(d)=\min(0.20\sqrt{d/2},0.60)$
    and noise-aware allocation.
    Values of $\epsilon_{50}$ are omitted when
    no exclusive memories exist.
    }
    \label{fig:sigma_continual}
\end{figure*}

\paragraph{Continual memory accumulation.}
Table~\ref{tab:continual_memory} compares the fixed
and adaptive configurations across representation
dimensions $d$ after ten sequential tasks.
We report the number of allocated Gaussian centers
$M$, the number of memories assigned to exclusive
attractors, final retrieval accuracy, and the
survival rate of previously obtained retrieval
states between the final two tasks.

Both configurations achieve high retrieval accuracy
at $d=4,8$. At higher dimensions, retrieval deteriorates
in the fixed configuration and falls to zero at
$d\geq128$. The adaptive configuration, in contrast,
recovers all 50 memories for $d\geq32$.

Survival of previous retrieval states remains
high in both configurations, even when retrieval
accuracy is low.
The adaptive configuration, however, maintains
successful retrieval at higher dimensions.
\paragraph{Dimensional scaling of the energy landscape.}
Figure~\ref{fig:sigma_continual} shows how retrieval,
estimated energy barriers, and perturbation robustness
vary with dimensionality. Consistent with
Table~\ref{tab:continual_memory}, the retrieval curves
in Fig.~\ref{fig:sigma_continual}(a) show similar
performance at low dimensions and a clear advantage
of the adaptive configuration at higher dimensions.

Figure~\ref{fig:sigma_continual}(b) characterizes
the energetic separation between detected minima
using a path-based barrier proxy, while
Fig.~\ref{fig:sigma_continual}(c) measures
the conditional perturbation tolerance of
exclusively represented memories.

For the adaptive configuration, $\epsilon_{50}$
increases from $0.800\pm0.014$ at $d=4$ to
$1.504\pm0.004$ at $d=64$, before decreasing to
$0.674\pm0.014$ at $d=512$.
Despite perfect retrieval at $\epsilon=0.2$ for
$d\geq32$, conditional perturbation tolerance
therefore varies substantially with dimensionality.
The fixed configuration exhibits declining
robustness and has no exclusively represented
memories at $d\geq128$, leaving $\epsilon_{50}$
undefined.

These results show that adapting Gaussian bandwidth
and the allocation threshold to dimensionality and
noise can substantially improve memory retrieval.
\paragraph{Hessian spectrum and local curvature.}

As a complementary analysis, we examine the local
curvature of the energy landscape after the final
learning task. Evaluating the Hessian of the autonomous
energy (Eq.~\eqref{eq:app_md_energy}) at each detected
minimum $z^*$, Eq.~\eqref{eq:app_md_hessian} gives
\begin{equation}
	H(z^*)=
	\left(\kappa+
	\frac{\sum_j w_j\phi_j(z^*)}{\sigma^2}\right)I_d
	-\frac{1}{\sigma^4}
	\sum_j w_j\phi_j(z^*)
	(z^*-c_j)(z^*-c_j)^\top.
\end{equation}
We report the smallest and largest eigenvalues,
$\lambda_{\min}$ and $\lambda_{\max}$, and the
spectral condition number
$\kappa_H=\lambda_{\max}/\lambda_{\min}$.

\begin{table*}[t]
	\centering
	\caption{
		Local Hessian geometry of detected stable minima after
		ten sequential learning tasks.
		Values are mean $\pm$ standard deviation over five seeds,
		with eigenvalue statistics first averaged over minima
		within each run.
		$\kappa_H=\lambda_{\max}/\lambda_{\min}$ denotes
		the spectral condition number.
		The table characterizes local curvature, not retrieval
		accuracy or functional memory capacity.
	}
	\label{tab:hessian_continual}
	\begingroup
	\scriptsize
	\setlength{\tabcolsep}{5pt}
	\renewcommand{\arraystretch}{1.15}
	\begin{adjustbox}{max width=\textwidth}
		\begin{tabular}{@{}c|cc|cc|cc@{}}
			\toprule
			& \multicolumn{2}{c|}{$\lambda_{\min}$}
			& \multicolumn{2}{c|}{$\lambda_{\max}$}
			& \multicolumn{2}{c}{$\kappa_H$} \\
			\cmidrule(lr){2-3}
			\cmidrule(lr){4-5}
			\cmidrule(lr){6-7}
			$d$ & Fixed & Adaptive
			& Fixed & Adaptive
			& Fixed & Adaptive \\
			\midrule
			
			4
			& $658.16\pm17.88$ & $383.39\pm16.99$
			& $912.75\pm6.25$ & $527.08\pm1.72$
			& $1.505\pm0.045$ & $1.632\pm0.163$ \\
			
			8
			& $536.74\pm16.12$ & $188.33\pm8.14$
			& $823.22\pm20.51$ & $261.95\pm3.37$
			& $1.547\pm0.049$ & $1.858\pm0.430$ \\
			
			16
			& $909.49\pm17.29$ & $66.07\pm6.37$
			& $1081.76\pm21.62$ & $137.91\pm2.74$
			& $1.158\pm0.004$ & $2.577\pm0.255$ \\
			
			32
			& $181.60\pm5.01$ & $58.15\pm1.47$
			& $226.80\pm6.04$ & $88.89\pm0.76$
			& $1.212\pm0.010$ & $1.612\pm0.050$ \\
			
			64
			& $6.08\pm0.22$ & $38.84\pm0.73$
			& $8.94\pm0.25$ & $46.57\pm0.17$
			& $1.398\pm0.020$ & $1.229\pm0.030$ \\
			
			128
			& $1.333\pm0.004$ & $12.990\pm0.210$
			& $1.923\pm0.004$ & $14.097\pm0.220$
			& $1.445\pm0.004$ & $1.101\pm0.010$ \\
			
			256
			& $1.169\pm0.010$ & $1.215\pm0.050$
			& $1.855\pm0.004$ & $1.379\pm0.050$
			& $1.591\pm0.010$ & $1.164\pm0.010$ \\
			
			512
			& $1.167\pm0.004$ & $1.141\pm0.020$
			& $1.854\pm0.004$ & $1.296\pm0.020$
			& $1.591\pm0.004$ & $1.150\pm0.004$ \\
			
			\bottomrule
		\end{tabular}
	\end{adjustbox}
	\endgroup
\end{table*}
Table~\ref{tab:hessian_continual} shows that local
curvature generally decreases with dimensionality
in both configurations. At $d=256,512$, the Hessian
eigenvalues are comparable, despite retrieval accuracy
being $0\%$ in the fixed configuration and $100\%$
in the adaptive configuration. Thus, local curvature
alone cannot explain the differences in associative
memory performance.

\subsection{Robustness of Associative Memory}
\label{sec:memory_robustness}

\paragraph{Basin-of-attraction robustness.}
Using the fixed and adaptive configurations from
the preceding continual memory experiment, we
perform a complementary robustness evaluation
after ten sequential tasks.
Unlike the preceding retrieval analysis, which
combines input-conditioned and autonomous
relaxation, this experiment uses autonomous
relaxation directly from perturbed memories.
It therefore characterizes recovery within the
learned energy landscape without input conditioning.

Each target memory $x_i\in\mathbb{R}^d$
is perturbed along a random unit direction $u$:
\begin{equation}
	\tilde{x}_i=x_i+\epsilon\Delta u,
	\qquad \|u\|_2=1,
\end{equation}
where $u$ is sampled uniformly from the unit sphere
$\mathbb{S}^{d-1}$, $\Delta$ is the median
nearest-neighbor distance between target memories,
and $\epsilon$ determines the relative perturbation
magnitude. We consider
$\epsilon\in\{0,0.05,0.10,0.15,0.20,0.30,
0.40,0.50,0.75,1.0\}$, using 20 random directions
per memory, shared across configurations and
perturbation levels.

Clean relaxation endpoints with gradient norm
below or equal to $10^{-4}$ are grouped using a
distance-based merging tolerance. A memory is
considered exclusively represented if it is the
only memory assigned to its group.
Recovery succeeds if autonomous relaxation from
the perturbed cue returns to within the merging
tolerance of the corresponding clean endpoint.

At each $\epsilon$, recovery is averaged over all
50 target memories and sampled directions,
counting memories without exclusive endpoints
as retrieval failures.
We integrate the resulting recovery curve over
$\epsilon\in[0,1]$ to obtain the normalized AUC.
We also report $\epsilon_{50}$, the first $50\%$
crossing of the recovery curve restricted to
exclusively represented memories.
Both metrics are computed per seed and reported
as mean $\pm$ standard deviation.
Because the relaxation procedure, recovery
criterion, and perturbation sampling differ
from those in Appendix~\ref{sec:continual_learning},
the resulting $\epsilon_{50}$ estimates are
reported separately.

Table~\ref{tab:basin_robustness} shows that the
adaptive configuration achieves substantially
higher recovery AUC at $d\geq16$.
Its AUC is highest at $d=32$ and $64$ and
decreases at higher dimensions.
Thus, perfect conditioned retrieval at the
reference perturbation level does not necessarily
imply equally robust autonomous recovery.

\begin{table}[b]
	\centering
	\scriptsize
	\setlength{\tabcolsep}{3pt}
	\renewcommand{\arraystretch}{1.1}
	\caption{
		Retrieval robustness under random perturbations
		after ten sequential tasks.
		AUC denotes the normalized area under the recovery
		curve over $\epsilon\in[0,1]$, with recovery
		averaged over all 50 target memories.
		$\epsilon_{50}$ denotes the relative perturbation
		magnitude at which recovery among exclusive
		memories first drops to $50\%$.
		Values are mean $\pm$ SD over five seeds.
		A dash denotes no $50\%$ crossing within
		the tested perturbation range.
	}
	\label{tab:basin_robustness}
	\begin{tabular}{@{}cccc@{}}
		\toprule
		$d$ & Fixed AUC & Adaptive AUC
		& Adaptive $\epsilon_{50}$ \\
		\midrule
		4   & $.744\pm.023$ & $.627\pm.032$ & $.683\pm.022$ \\
		8   & $.753\pm.067$ & $.809\pm.045$ & -- \\
		16  & $.063\pm.002$ & $.767\pm.145$ & -- \\
		32  & $.045\pm.000$ & $.983\pm.002$ & -- \\
		64  & $.029\pm.001$ & $.997\pm.000$ & -- \\
		128 & $.000\pm.000$ & $.913\pm.003$ & $.929\pm.006$ \\
		256 & $.000\pm.000$ & $.614\pm.015$ & $.503\pm.079$ \\
		512 & $.000\pm.000$ & $.565\pm.020$ & $.450\pm.005$ \\
		\bottomrule
	\end{tabular}
\end{table}
\paragraph{Robustness to Heterogeneous Input Noise.}
\label{sec:heterogeneous_robustness}

We investigate whether Gaussian-energy neurons
retain associative memories under non-Gaussian
input noise. Using the same energy function,
Hebbian plasticity rule, and adaptive basis
allocation, we compare two training conditions:
(i) Gaussian-only noise and
(ii) heterogeneous noise drawn from five
distributions: Gaussian, Laplace, Student-$t_5$,
centered exponential, and uniform.
All distributions are standardized to zero mean
and unit coordinate variance before scaling.

Each neuron learns 50 target memories, with ten
memories assigned to each noise family in the
heterogeneous condition. Both configurations use
the same target memories and training presentation
order. We evaluate dimensions
$d\in\{4,8,16,32,64,128,256,512\}$
over five random seeds, using 1,600 presentations
per memory and Hebbian mixing $\rho=0.95$.
Training observations are generated as
\begin{equation}
	u_i=x_i+\tau(d)\xi,
	\qquad
	\tau(d)=0.06\min\left(1,\sqrt{\frac{256}{d}}\right),
\end{equation}
where $\xi$ is sampled from the assigned noise
distribution.

Both configurations are evaluated under all five
noise distributions using perturbed cues
\begin{equation}
	\tilde{x}_i=x_i+
	\frac{\epsilon\Delta}{\sqrt{d}}\xi,
\end{equation}
where $\xi\in\mathbb{R}^d$ is sampled from the
corresponding standardized noise distribution,
$\Delta$ is the median nearest-neighbor distance
between target memories, and $\epsilon$ controls
the perturbation magnitude.
This normalization ensures that
$\mathbb{E}\|\tilde{x}_i-x_i\|_2^2
=\epsilon^2\Delta^2$
across dimensions and noise distributions.

We consider perturbation levels
$\epsilon\in\{0.05,0.10,0.20,0.30,0.50,0.75,1.0\}$,
with 20 perturbations per memory, noise family,
and perturbation level, shared across training
conditions. Retrieval succeeds if relaxation
returns within the retrieval tolerance of the
corresponding exclusive stable attractor.
Accuracy is computed over all 50 target memories,
counting memories without exclusive stable
attractors as retrieval failures.
Results are aggregated separately for each seed
and reported as mean $\pm$ standard deviation
over five seeds.

\begin{figure*}[t]
	\centering
	\includegraphics[width=\textwidth]{
		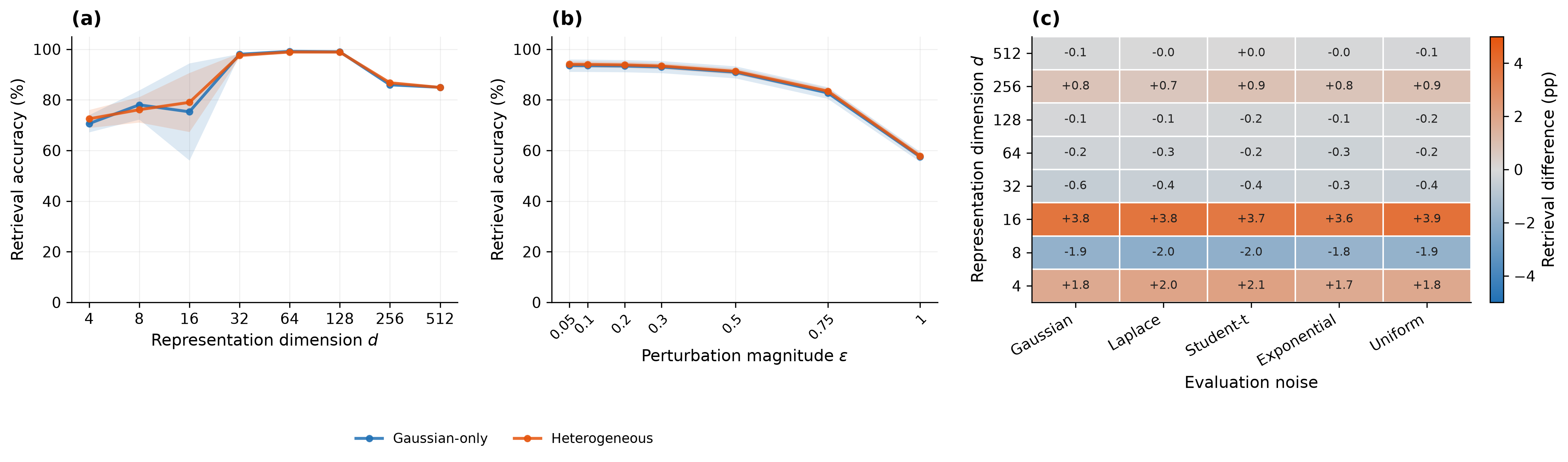
	}
	\caption{
		Associative retrieval under heterogeneous
		input noise.
		(a) Retrieval accuracy versus representation
		dimension, averaged over perturbation levels
		and evaluation noise distributions.
		(b) Retrieval accuracy versus perturbation
		magnitude, averaged over dimensions and
		evaluation noise distributions.
		(c) Paired retrieval difference
		(heterogeneous minus Gaussian-only training),
		averaged over perturbation levels and seeds
		and expressed in percentage points.
		Curves show means over five seeds, with
		shaded bands indicating one standard
		deviation.
	}
	\label{fig:heterogeneous_noise}
\end{figure*}

Figure~\ref{fig:heterogeneous_noise}(a) shows similar
retrieval accuracy for both training conditions,
with the highest accuracy at $d=32$--$128$.
The recovery curves in
Fig.~\ref{fig:heterogeneous_noise}(b) nearly coincide,
with retrieval accuracy decreasing from
approximately $94\%$ at $\epsilon=0.05$
to $58\%$ at $\epsilon=1$.

The retrieval differences in
Fig.~\ref{fig:heterogeneous_noise}(c) vary more
across dimensions than across evaluation noise
distributions. The largest improvement is observed
at $d=16$, reaching approximately four percentage
points across all five noise families.
However, heterogeneous training provides no
consistent advantage across dimensions.
These results suggest that associative retrieval
is largely insensitive to the Gaussianity of
training noise under the considered conditions.

% Required packages:
% \usepackage{booktabs,multirow,graphicx}

\subsection{Continual Associative Memory in Natural Representation Spaces}
\label{sec:natural_representation_memory}

We extend the preceding synthetic experiments to
representations of natural images. Using features
extracted by a frozen pretrained encoder, we
investigate whether a single multidimensional
energy neuron can progressively acquire and retain
associative memories in a high-dimensional
representation space.

\paragraph{Experimental setup.}
We randomly sample $N=50$ images without replacement
from the CIFAR-100 training set
\citep{krizhevsky2009learning} and extract
2048-dimensional feature vectors using a frozen
ResNet-50 encoder \citep{he2016deep} pretrained
on ImageNet \citep{deng2009imagenet}. Let $I_i$ denote the $i$-th sampled image and
$f_{\mathrm{enc}}$ the frozen ResNet-50 encoder,
which maps each image to a 2048-dimensional
feature vector. We normalize each feature vector
to unit Euclidean norm:
\begin{equation}
	x_i = \frac{f_{\mathrm{enc}}(I_i)}
	{\|f_{\mathrm{enc}}(I_i)\|_2},
	\qquad x_i \in \mathbb{R}^{2048}.
\end{equation}
The normalization ensures that $\|x_i\|_2=1$
for all target memories, removing differences
in feature magnitude while preserving their
relative angular geometry.
Neither class balancing nor minimum pairwise separation
between target patterns is imposed.

The target memories are introduced sequentially in
groups of $K=5$, with 200 noisy presentations per
memory in randomly shuffled order within each group.
Previously introduced memories are not replayed. Each presentation
is independently perturbed:
\begin{equation}
	u_i = x_i + \xi,
	\qquad
	\xi \sim \mathcal{N}
	\left(0,\frac{\epsilon^2}{d}I_d\right),
\end{equation}
where $d=2048$ is the representation dimension,
$I_d$ is the $d\times d$ identity matrix, and
$\epsilon=0.06$ unless otherwise specified.
The noise is scaled such that
$\mathbb{E}\|\xi\|_2^2=\epsilon^2$,
so that $\epsilon$ specifies the root-mean-square
Euclidean perturbation magnitude.

\paragraph{Energy landscape and memory allocation.}
We use the energy function defined in
Eq.~\eqref{eq:app_md_energy} and the local Hebbian
plasticity rule in Eq.~\eqref{eq:app_md_hebbian},
with the reinforcement term scaled by $\sigma^2$.
Both configurations are initialized with five Gaussian
centers at the target memories of the first group,
with initial weights $w_j=\sigma^2$.

We compare two configurations:
\begin{itemize}
	\item \textbf{Fixed:} The initial Gaussian centers
	and weights remain unchanged throughout learning.
	
\item \textbf{Hebbian:} New Gaussian centers are
allocated in response to novel inputs, and their
weights are updated through local Hebbian plasticity.
\end{itemize}

Let $M$ denote the number of allocated Gaussian
components, with centers $c_j\in\mathbb{R}^d$ and
weights $w_j$, $j=1,\ldots,M$.
Following the principle of resource-allocating
networks \citep{platt1991resource},
a new Gaussian component centered at the input $u_i$
is allocated in the Hebbian configuration if
\begin{equation}
	\min_j \|u_i-c_j\|_2 > 2\epsilon,
\end{equation}
provided that $M<M_{\max}=256$.
Each new component is initialized with strength
$w_{\mathrm{init}}=\sigma^2$.
The allocation threshold thus increases with the
input noise magnitude.

Unless otherwise specified, we use $\sigma=0.15$,
$\rho=0.95$, $\eta=0.035$, $\gamma=1.2$, $\kappa=0$,
zero weight decay, and a maximum component weight
of $100\sigma^2$.

To perform state relaxation, we set the gradient
of the conditioned energy
(Eq.~\eqref{eq:app_md_conditioned}) to zero.
Rearranging the resulting stationary condition
gives the fixed-point iteration
\begin{equation}
	z^{(t+1)} =
	\frac{
		\displaystyle\sum_{j=1}^{M}
		w_j\phi_j(z^{(t)})c_j+\gamma\sigma^2 u
	}{
		\displaystyle\sum_{j=1}^{M}
		w_j\phi_j(z^{(t)})+(\kappa+\gamma)\sigma^2
	},
	\label{eq:natural_memory_relaxation}
\end{equation}
where $u$ is the input observation, $z^{(t)}$ is
the internal state at iteration $t$, and
\begin{equation}
	\phi_j(z)=
	\exp\left(-\frac{\|z-c_j\|_2^2}{2\sigma^2}\right)
\end{equation}
is the Gaussian basis function centered at $c_j$.

Conditioned relaxation starts from $z^{(0)}=u$,
with $\gamma>0$ coupling the internal state to
the input. Autonomous relaxation uses the same
iteration with $\gamma=0$, allowing the state
to evolve independently of the input.
Each relaxation phase terminates when
$\|z^{(t+1)}-z^{(t)}\|_2<10^{-7}$
or after 100 iterations.

It is important to note that memory acquisition
proceeds without class labels, replay, or
backpropagation, while the pretrained encoder
remains frozen throughout the experiment.

\paragraph{Experimental setup.}
We consider three experiments:
\begin{itemize}
	\item \textbf{Sequential memory acquisition.}
	We compare the fixed and Hebbian configurations
	over ten learning stages at $\sigma=0.15$
	and $\epsilon=0.06$.
	
	\item \textbf{Gaussian bandwidth.}
	We evaluate the Hebbian configuration with
	$\sigma\in\{0.20,0.24,0.28,0.32,0.36,0.40\}$
	at $\epsilon=0.06$ to examine the effect of
	Gaussian overlap on attractor formation.
	
	\item \textbf{Perturbation magnitude.}
	We compare both configurations at $\sigma=0.15$
	with $\epsilon\in\{0.06,0.10,0.15,0.20,0.30,
	0.40,0.50,0.60,0.80,1.00,1.25,1.50\}$.
	Increasing $\epsilon$ has two effects: it increases
	the noise magnitude during both learning and retrieval,
	and raises the novelty threshold $2\epsilon$ required
	to allocate a new Gaussian component.
	The experiment therefore examines the combined effect
	of input noise and a more restrictive allocation
	criterion on associative memory.
\end{itemize}

After each learning stage, we evaluate retrieval
of all memories presented up to that stage using
20 independently perturbed cues per memory.
For each cue, we first perform conditioned
relaxation with $\gamma=1.2$ to guide the internal
state using the noisy observation. We then remove
the input coupling ($\gamma=0$) and continue
relaxation to determine whether the state converges
to a stable attractor of the autonomous energy
landscape. Candidate attractors are obtained by
initializing autonomous relaxation at the Gaussian
centers and target memories. Candidate minima are retained if the gradient norm
does not exceed $10^{-6}$ and the smallest Hessian
eigenvalue exceeds $10^{-8}$.
Candidates within a Euclidean distance of $10^{-4}$
of an already detected minimum are discarded.

Each detected stable minimum is assigned to its
nearest target memory. Retrieval is successful
if the relaxed state lies within a Euclidean
distance of $10^{-3}$ of a detected minimum,
the minimum is assigned to the correct target,
and the correct target is also the nearest
memory to the relaxed state.

A memory is counted as exclusively represented
if at least one retrieval trial succeeds and
all its successful trials reach the same
detected minimum.  All experiments are repeated over five random
seeds , with results reported as
mean $\pm$ sample standard deviation.

\begin{figure*}[t]
	\centering
	\begin{subfigure}[t]{0.325\textwidth}
		\centering
		\includegraphics[width=\linewidth,draft=false]
		{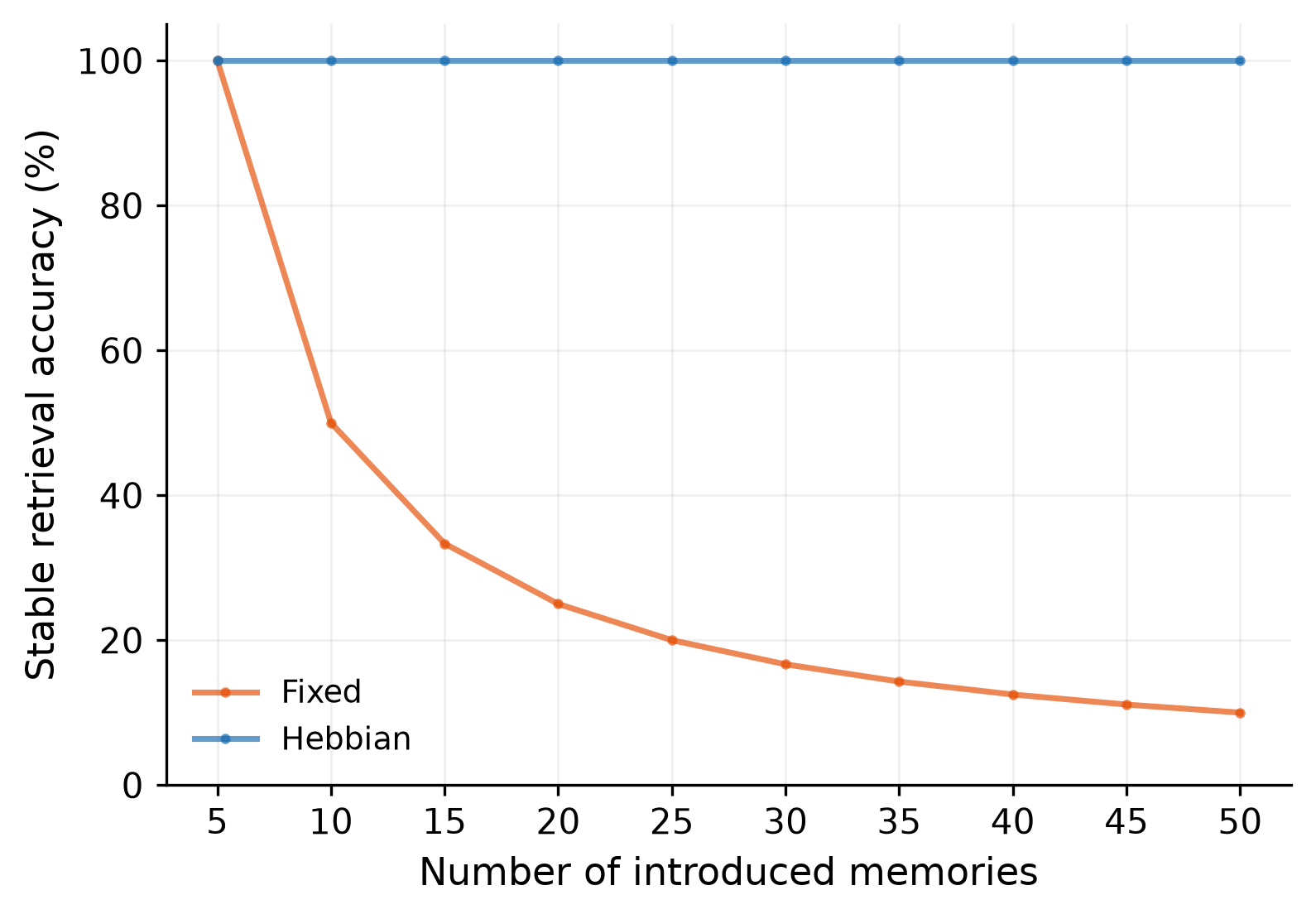}
		\caption{Sequential memory acquisition.}
		\label{fig:natural_memory_sequential}
	\end{subfigure}
	\hfill
	\begin{subfigure}[t]{0.325\textwidth}
		\centering
		\includegraphics[width=\linewidth,draft=false]
		{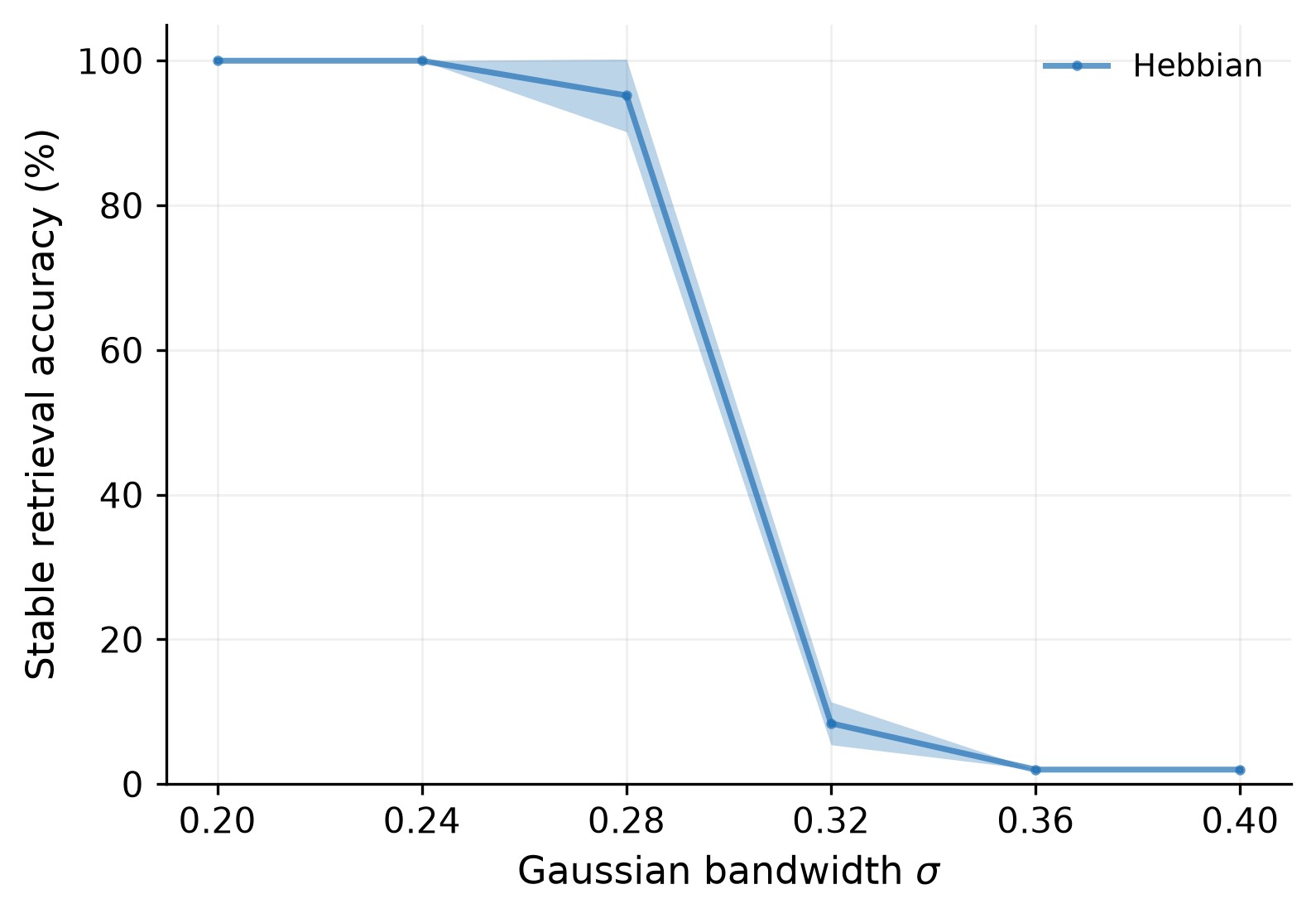}
		\caption{Bandwidth sensitivity.}
		\label{fig:natural_memory_bandwidth}
	\end{subfigure}
	\hfill
	\begin{subfigure}[t]{0.325\textwidth}
		\centering
		\includegraphics[width=\linewidth,draft=false]
		{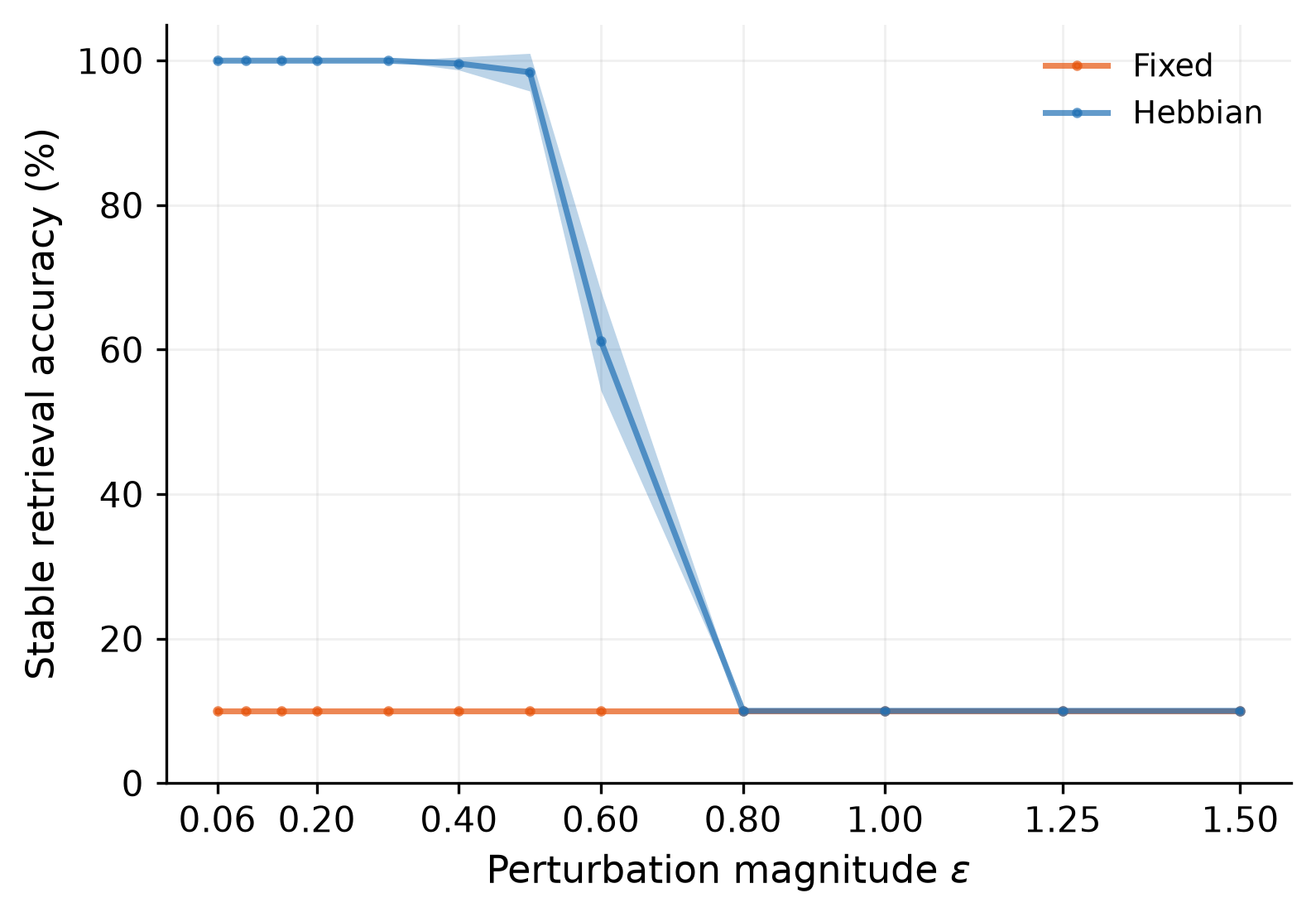}
		\caption{Perturbation sensitivity.}
		\label{fig:natural_memory_noise}
	\end{subfigure}
	\caption{
		Continual associative memory in natural CIFAR-100
		representation space.
		(a) Sequential acquisition of memories without replay
		at $\sigma=0.15$ and $\epsilon=0.06$.
		The adaptive energy landscape maintains perfect
		stable retrieval throughout all acquisition stages.
		(b) Sensitivity to Gaussian bandwidth $\sigma$
		at $N=50$ and $\epsilon=0.06$, revealing a sharp
		reduction in retrieval accuracy associated with
		the loss of distinct stable attractors.
		(c) Sensitivity to perturbation magnitude $\epsilon$
		at $N=50$ and $\sigma=0.15$, revealing a transition
		from successful memory acquisition to suppressed
		component allocation.
		Perturbation magnitude controls both training and
		retrieval noise and the novelty threshold.
		Solid lines represent means, and shaded regions
		indicate one standard deviation across five
		independent seeds.
	}
	\label{fig:natural_representation_memory}
\end{figure*}

\paragraph{Sequential memory acquisition.}
Figure~\ref{fig:natural_representation_memory}(a)
shows retrieval accuracy during sequential memory
acquisition for $\sigma=0.15$ and $\epsilon=0.06$. In the Hebbian configuration, each introduced memory
corresponds to one Gaussian component and one detected
stable attractor. Retrieval accuracy remains at 100\%
throughout all ten learning stages, with no loss of
previously acquired memories despite the absence of replay. The fixed configuration retains its initial five
components and five stable attractors. Its retrieval
accuracy decreases as $5/N$, reaching 10\% after
50 memories have been introduced. Attractor counts and retrieval accuracies are identical
across all five seeds in both configurations.
Under these conditions, adaptive allocation and local
Hebbian plasticity allow new memories to be acquired
without reducing retrieval accuracy for previously
stored memories.
\paragraph{Gaussian bandwidth sensitivity.}
Figure~\ref{fig:natural_representation_memory}(b)
and Table~\ref{tab:natural_memory_sensitivity}
reveal a pronounced dependence of functional memory
capacity on Gaussian bandwidth.

For $\sigma=0.20$ and $\sigma=0.24$, the Hebbian
configuration maintains 50 distinct stable attractors
and achieves 100\% retrieval accuracy.
At $\sigma=0.28$, the number of detected stable
attractors decreases to $47.6\pm2.5$, accompanied
by a reduction in retrieval accuracy to
$95.2\pm5.0\%$.

A substantially sharper deterioration occurs between
$\sigma=0.28$ and $\sigma=0.32$. At $\sigma=0.32$,
only $4.2\pm1.5$ stable attractors remain, with
retrieval accuracy decreasing to $8.4\pm3.0\%$.
For $\sigma=0.36$ and $\sigma=0.40$, the energy
landscape exhibits a single detected stable attractor,
resulting in 2\% retrieval accuracy.
\begin{table}[t]
	\centering
	\scriptsize
	\setlength{\tabcolsep}{3pt}
	\renewcommand{\arraystretch}{1.1}
	\caption{
		Effects of Gaussian bandwidth $\sigma$ and perturbation
		magnitude $\epsilon$ on associative memory in natural
		CIFAR-100 representation space ($N=50$).
		The bandwidth sweep uses $\epsilon=0.06$, while the
		perturbation sweep uses $\sigma=0.15$.
		Six representative perturbation magnitudes are shown.
		The fixed model consistently maintains five centers,
		five stable attractors, and five exclusively represented
		memories throughout the perturbation sweep.
		Results are reported as mean $\pm$ standard deviation
		across five independent seeds.
	}
	\label{tab:natural_memory_sensitivity}
	\begin{tabular}{@{}cccc@{}}
		\toprule
		Parameter & Centers & Attractors & Exclusive \\
		\midrule
		\multicolumn{4}{c}{\textit{Gaussian bandwidth}} \\
		\midrule
		$\sigma=0.20$ & $50.0 \pm 0.0$ & $50.0 \pm 0.0$ & $50.0 \pm 0.0$ \\
		$\sigma=0.24$ & $50.0 \pm 0.0$ & $50.0 \pm 0.0$ & $50.0 \pm 0.0$ \\
		$\sigma=0.28$ & $50.0 \pm 0.0$ & $47.6 \pm 2.5$ & $47.6 \pm 2.5$ \\
		$\sigma=0.32$ & $50.0 \pm 0.0$ & $4.2 \pm 1.5$  & $4.2 \pm 1.5$  \\
		$\sigma=0.36$ & $50.0 \pm 0.0$ & $1.0 \pm 0.0$  & $1.0 \pm 0.0$  \\
		$\sigma=0.40$ & $50.0 \pm 0.0$ & $1.0 \pm 0.0$  & $1.0 \pm 0.0$  \\
		\midrule
		\multicolumn{4}{c}{\textit{Perturbation magnitude}} \\
		\midrule
		$\epsilon=0.06$ & $50.0 \pm 0.0$ & $50.0 \pm 0.0$ & $50.0 \pm 0.0$ \\
		$\epsilon=0.30$ & $50.0 \pm 0.0$ & $50.0 \pm 0.0$ & $50.0 \pm 0.0$ \\
		$\epsilon=0.40$ & $49.8 \pm 0.4$ & $49.8 \pm 0.4$ & $49.8 \pm 0.4$ \\
		$\epsilon=0.50$ & $49.2 \pm 1.3$ & $49.2 \pm 1.3$ & $49.2 \pm 1.3$ \\
		$\epsilon=0.60$ & $30.6 \pm 3.4$ & $30.6 \pm 3.4$ & $30.6 \pm 3.4$ \\
		$\epsilon=0.80$ & $5.0 \pm 0.0$  & $5.0 \pm 0.0$  & $5.0 \pm 0.0$  \\
		\bottomrule
	\end{tabular}
\end{table}
\paragraph{Perturbation sensitivity.}
Figure~\ref{fig:natural_representation_memory}(c)
and Table~\ref{tab:natural_memory_sensitivity}
show the dependence of memory acquisition and
retrieval on perturbation magnitude.

The Hebbian configuration maintains 50 allocated
components, 50 detected stable attractors, and
100\% retrieval accuracy for all tested perturbation
magnitudes up to $\epsilon=0.30$.
Retrieval remains nearly perfect at $\epsilon=0.40$
and $\epsilon=0.50$, reaching $99.6\pm0.9\%$
and $98.4\pm2.6\%$, respectively.

At $\epsilon=0.60$, retrieval accuracy decreases
to $61.2\pm6.9\%$, accompanied by a reduction in
both the number of allocated components and detected
stable attractors to $30.6\pm3.4$.
For all tested perturbation magnitudes
$\epsilon\geq0.80$, the Hebbian configuration
retains only its five initial components and stable
attractors, resulting in 10\% retrieval accuracy.
The fixed configuration maintains five stable
attractors and 10\% retrieval accuracy throughout
the entire perturbation sweep.

Unlike the bandwidth experiment, the reduction in
functional memory capacity is accompanied by a
corresponding reduction in the number of allocated
components. Across all tested perturbation magnitudes,
the number of detected stable attractors matches
the number of allocated components.

This behavior is consistent with the noise-dependent
novelty criterion: increasing $\epsilon$ raises the
minimum distance required for component allocation,
thereby progressively suppressing the acquisition
of new memories.

The persistence of the five initial attractors,
even at the largest tested perturbation magnitude,
further indicates that the failure to acquire new
memories does not necessarily imply the loss of
previously established attractors.

\paragraph{Discussion.}
These experiments show that a single multidimensional
energy neuron can gradually acquire and retain
instance-level memories in a natural high-dimensional
representation space without replay or backpropagation. The parameter sweeps reveal two factors limiting
memory capacity. Increasing the Gaussian bandwidth
leads to fewer distinct attractors even when the
number of allocated components remains unchanged.
Increasing the noise magnitude, together with the
corresponding novelty threshold, reduces the number
of allocated components. Thus, allocating a Gaussian component does not
necessarily result in a new memory. The number of
retrievable memories depends on both component
allocation and the formation of distinct stable
attractors. This explains why structural and
functional memory capacities need not coincide.

\clearpage
\section{Multi-neuron Architecture for Classification}
\subsection{Two Spirals: Integration of Local Plasticity
and Global Optimization}
\label{sec:two_spirals}

\begin{figure}[H]
    \centering

    \begin{subfigure}[c]{0.35\linewidth}
        \centering
        \includegraphics[width=\linewidth,draft=false]
            {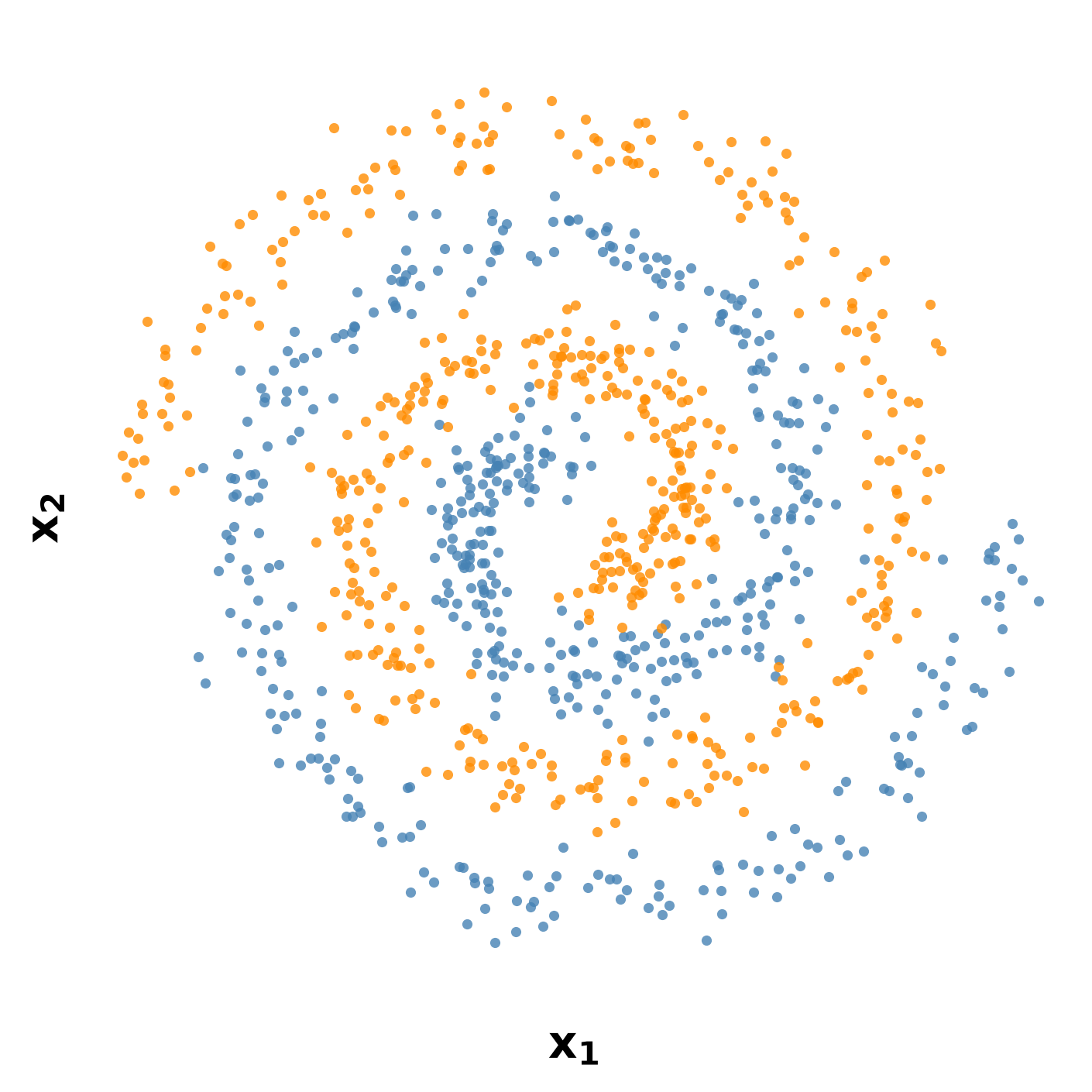}
        \caption{Two Spirals dataset.}
        \label{fig:spirals_dataset}
    \end{subfigure}
    \hfill
    \begin{subfigure}[c]{0.62\linewidth}
        \centering
        \includegraphics[width=\linewidth,draft=false]
            {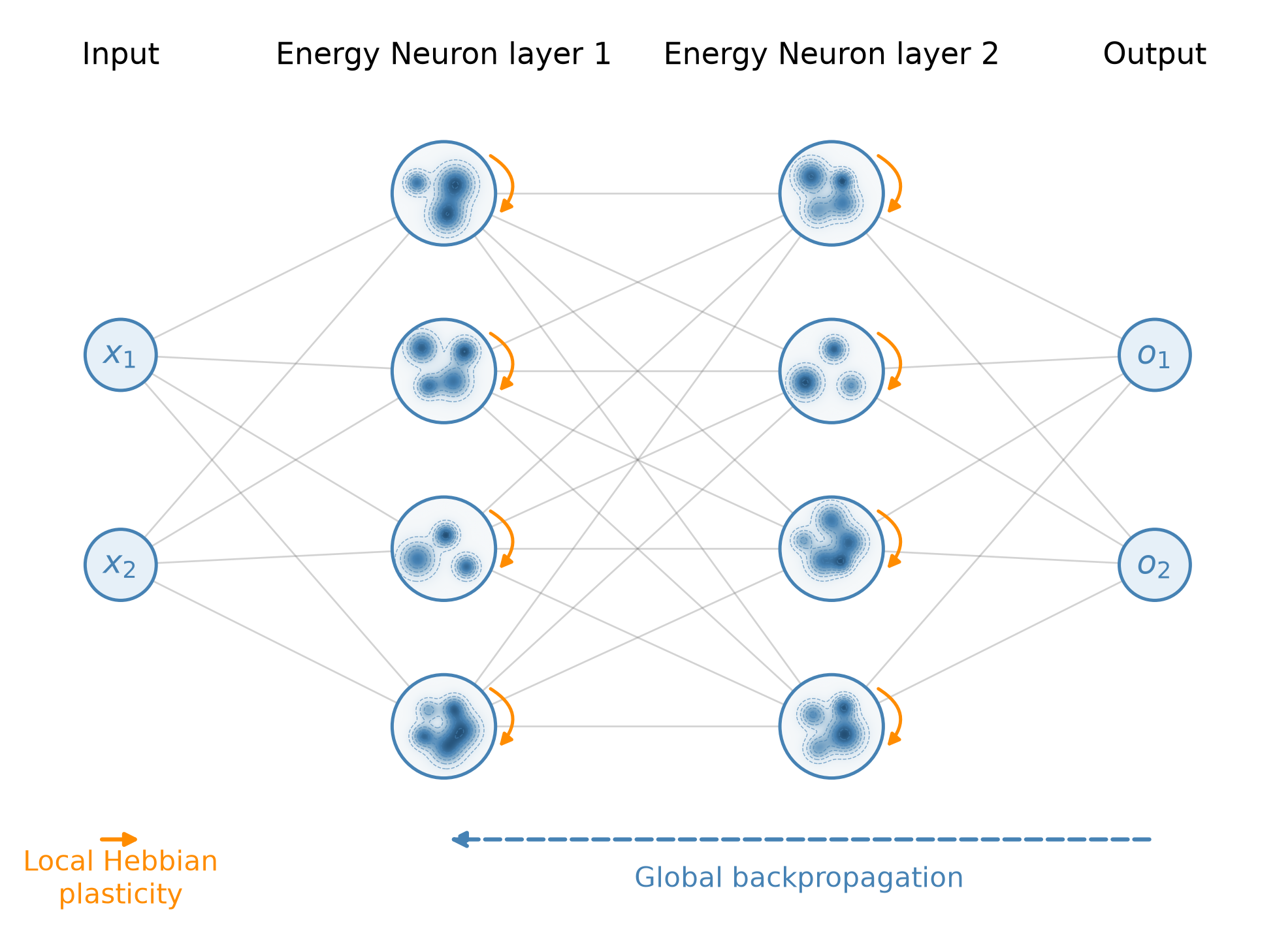}
        \caption{Energy Neuron architecture.}
        \label{fig:spirals_architecture}
    \end{subfigure}

    \caption{
    	Experimental setup for the Two Spirals
    	classification problem.
    	(a) Two interleaved spirals with additive
    	Gaussian noise.
    	(b) Schematic illustration of a fully connected
    	network with two hidden layers of four Energy
    	Neurons each.
    	Shaded contours represent individual neuronal
    	energy landscapes.
    	Orange arrows indicate local Hebbian plasticity,
    	while the dashed blue arrow represents global
    	backpropagation through the relaxation dynamics.
    	The illustration in (b) was generated using
    	ChatGPT (GPT-6.2).
    }
    \label{fig:spirals_setup}
\end{figure}

The preceding experiments show how individual Energy
Neurons acquire and retain associative memories through
local plasticity. The next question is whether such
neurons can operate within a network trained by
backpropagation. We study this question using the
Two Spirals classification problem, focusing on
whether local changes in the energy landscapes
interfere with or contribute to supervised learning.
\paragraph{Experimental setup.}
We consider the classical Two Spirals classification
problem \citep{lang1988learning} as a controlled
setting for investigating the integration of Energy
Neurons into networks trained by backpropagation.
The dataset consists of two interleaved planar spirals
with additive Gaussian noise, forming a binary
classification problem with a nonlinear decision boundary
(Figure~\ref{fig:spirals_setup}a).
For each random seed, we independently generate training
and test sets containing 1,000 samples each, with
500 samples per class and a noise standard deviation
of $0.08$.

We employ a fully connected architecture with two hidden
layers of equal width $N$ and a linear classification
head (Figure~\ref{fig:spirals_setup}b).
Each Energy Neuron maintains an independent
multidimensional energy landscape, whose dimensionality
corresponds to the number of its inputs.
Consequently, neurons in the first hidden layer operate
in a two-dimensional internal space, whereas neurons
in the second hidden layer operate in an
$N$-dimensional internal space.

Given an input representation $\mathbf{u}$, the internal
state of neuron $i$ is initialized as
$\mathbf{z}_i^{(0)}=\mathbf{u}$ and evolves through
$T$ steps of input-conditioned energy relaxation.
State relaxation is implemented using discrete
gradient descent on the input-conditioned energy,
with a neuron-specific step size
\begin{equation}
	h_i=\min\left\{
	0.04,\,
	\left(
	\kappa+\gamma+
	\frac{\sum_j w_{i,j}}{\sigma_i^2}
	\right)^{-1}
	\right\}.
\end{equation}
The step size is recomputed as the internal
energy landscape changes.
The relaxed state is combined with the original input
according to Eq.~\eqref{eq:main_residual}, where
$\alpha$ controls the contribution of relaxation
to the neuronal response.
The resulting representation is projected onto a
scalar output using trainable weights.
Layer normalization is applied to the projected
activations, followed by the scaled nonlinearity
$\tanh(0.6x)$.

\paragraph{Integration of backpropagation and
	Hebbian plasticity.}
Training combines global optimization of the network
parameters $\theta$ with periodic local adaptation
of the energy landscape parameters $\Phi$.
Each mechanism updates its own parameters while
keeping the others fixed:
\begin{equation}
	(\theta,\Phi) \leftarrow
	\begin{cases}
		\bigl(\operatorname{Adam}(\theta,
		\nabla_\theta\mathcal{L}_{\mathrm{CE}}),\Phi\bigr),
		& \text{global}, \\[3pt]
		\bigl(\theta,\mathcal{H}(\Phi;\theta,
		\mathcal{D}_{\mathrm{train}})\bigr),
		& \text{local}.
	\end{cases}
	\label{eq:spirals_training}
\end{equation}
Here, $\mathcal{H}$ denotes Hebbian reinforcement
and novelty-driven component allocation over one
pass through the training dataset.

Backpropagation is performed throughout all 500
training epochs. Under the default adaptation schedule,
the energy landscape parameters remain fixed during
the first 300 epochs.
Local adaptation is then performed every 25 epochs,
starting immediately after epoch 300, for a total
of eight adaptation phases. Each phase is followed
by 25 epochs of global optimization.
Relaxation is performed during every forward pass,
including during the warm-up period.
The effects of warm-up duration and adaptation
frequency are investigated separately in a schedule
ablation.

\paragraph{Model variants.}
We compare three architectures with identical numbers
of gradient-optimized parameters:
\begin{enumerate}
	\item \textbf{MLP:} a standard multilayer perceptron
	without internal energy relaxation.
	
	\item \textbf{Fixed Energy:} a network of Energy
	Neurons whose internal landscapes remain fixed
	after initialization. Learning occurs only through
	backpropagation.
	
	\item \textbf{Hebbian Energy:} a network of Energy
	Neurons whose internal landscapes adapt during
	training through Hebbian reinforcement and the
	allocation of new Gaussian components, alongside
	learning through backpropagation.
\end{enumerate}
The Fixed Energy and Hebbian Energy variants share
identical model and optimizer states until the first
Hebbian adaptation phase, providing a paired comparison
of subsequent training with and without local plasticity.

All models are trained for 500 epochs using Adam \citep{kingma2015adam}
with a learning rate of $10^{-3}$ and a batch size
of 64.
Unless otherwise specified, we use $T=8$ relaxation
steps, $\alpha=0.5$, and a Hebbian learning rate of
$\eta=10^{-4}$. We set $\gamma=1.2$ and $\kappa=0$.
For local adaptation, we use $\nu=2$, $\rho=0.95$,
$\lambda=10^{-4}$, and $M_{\max}=32$.
New Gaussian components are initialized with
strength $w_{\mathrm{init}}=10^{-3}$, and component
strengths are capped at $0.1$.
Gaussian contributions beyond four bandwidths
are ignored during relaxation and local adaptation.
Each experimental configuration is evaluated across
ten random seeds.

\paragraph{Energy landscape initialization.}
Before supervised training, the energy landscapes
are initialized using unlabeled training inputs.
For each neuron $i$, we select $M_0$ Gaussian centers
from its input representations $\mathcal{U}_i$
using farthest-point sampling:
\begin{equation}
	\mathbf{c}_{i,k}
	=
	\arg\max_{\mathbf{u}\in\mathcal{U}_i}
	\min_{j<k}
	\|\mathbf{u}-\mathbf{c}_{i,j}\|_2^2.
\end{equation}
The first center is selected deterministically using
a neuron-dependent index.
The Gaussian bandwidth is defined as
\begin{equation}
	\sigma_i =
	\beta \min_{j\neq k}
	\|\mathbf{c}_{i,j}-\mathbf{c}_{i,k}\|_2,
\end{equation}
where $\beta=0.2$ is chosen to initialize relatively
narrow potential wells.
All Gaussian strengths are initialized uniformly as
$w_{i,k}=W_0/M_0$, with $W_0=0.2$, maintaining
constant total Gaussian strength across configurations
with different initial numbers of components.

Initialization proceeds sequentially through the
network, using raw training inputs for the first
hidden layer and the representations produced by
the initialized first layer for the second hidden
layer.
The number of distinct local minima in each smooth
autonomous energy landscape is estimated numerically
before supervised training.

Both Fixed Energy and Hebbian Energy use the same
initial landscapes and share the training trajectory
until the first Hebbian adaptation phase.

\paragraph{Classification performance.}
Table~\ref{tab:spirals_architecture} compares conventional
MLPs with fixed and Hebbian Energy Networks using
$T=32$ relaxation steps and $\alpha=1$.
Energy relaxation improves classification accuracy
most prominently in narrow networks, with smaller
improvements observed at larger network widths.
The largest improvement is observed at $N=6$,
where the Hebbian Energy Network with $M_0=8$
achieves $86.96\%$ accuracy compared with $75.71\%$
for the MLP.
At $N=10$, the fixed Energy Network with $M_0=8$
achieves $95.12\%$ accuracy, with substantially
lower variability across seeds than the MLP.

Increasing the initial number of Gaussian components
does not necessarily improve classification accuracy.
Configurations with $M_0=4$ or $M_0=8$ generally
perform better than those with $M_0=16$.
Hebbian adaptation substantially increases the number
of active Gaussian components, but does not consistently
improve classification accuracy relative to fixed
energy landscapes.
These results show that internal energy relaxation
can provide effective nonlinear computation even
without a residual connection, but requires significantly more
computation and memory.

\begin{figure*}[t]
	\centering
	\includegraphics[width=\textwidth]
	{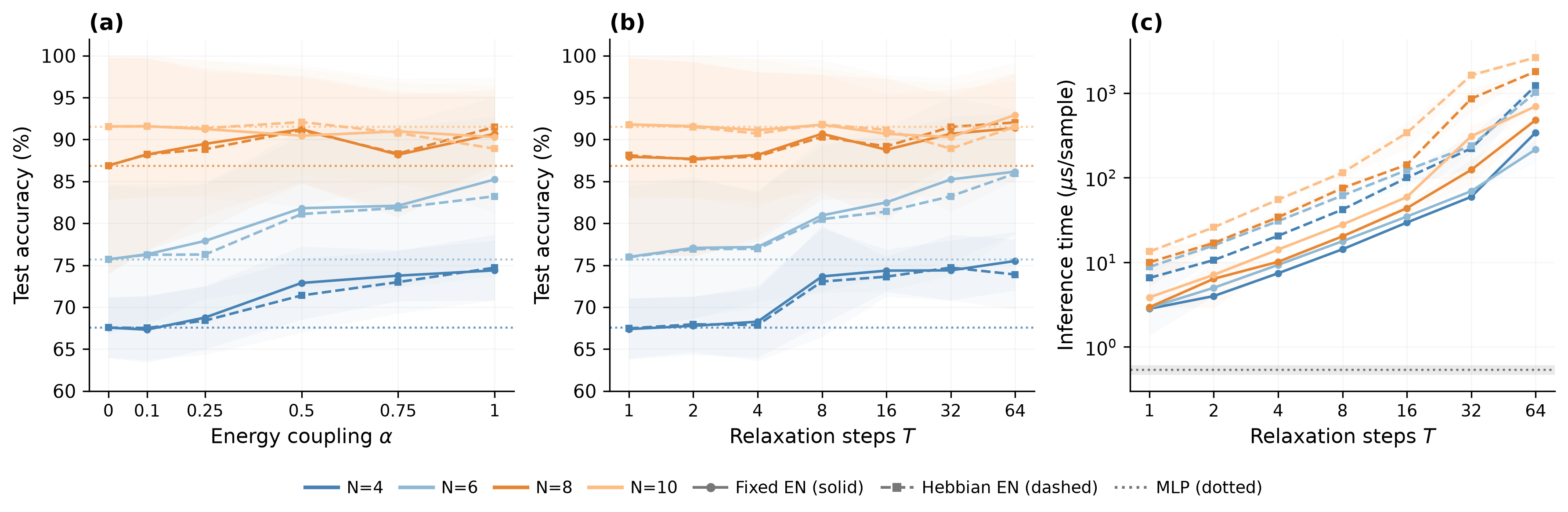}
	\caption{Effect of energy coupling and relaxation depth
		on Two Spirals classification.
		(a) Test accuracy as a function of the energy coupling
		coefficient $\alpha$ with $T=32$ relaxation steps.
		(b) Test accuracy as a function of the number of
		relaxation steps $T$ at $\alpha=1$.
		(c) Corresponding per-sample inference time.
		All Energy Networks are initialized with $M_0=4$
		Gaussian components per neuron.
		Colors indicate network width $N$.
		Solid lines with circular markers denote Fixed ENs,
		dashed lines with square markers denote Hebbian ENs,
		and dotted lines denote MLP baselines.
		Shaded regions represent one sample standard deviation
		across ten seeds, except for the gray band in (c),
		which indicates the range of mean MLP inference times
		across network widths.
		Inference time is measured with a batch size of 64.}
	\label{fig:spirals_ablations}
\end{figure*}

\paragraph{Effect of relaxation steps.}
Table~\ref{tab:spirals_steps} and
Fig.~\ref{fig:spirals_ablations}(b,c) show the
dependence of classification accuracy and inference
latency on relaxation depth $T$ at $\alpha=1$.
For $T\leq4$, classification accuracy remains close
to that of the MLP. Increasing the number of relaxation
steps generally improves accuracy in narrow networks.
At $T=64$, the fixed Energy Networks outperform the
corresponding MLPs by 7.95 and 10.46 percentage points
for $N=4$ and $N=6$, respectively.
The improvement is smaller at $N=8$, while at $N=10$
accuracy remains largely comparable to that of the MLP.
Hebbian adaptation does not consistently improve
classification accuracy relative to fixed energy
landscapes.

Increasing $T$ comes at the expense of inference latency.
For $N=4$, much of the accuracy improvement is already
obtained at $T=8$, whereas for $N=6$, accuracy continues
to improve at larger values of $T$.
These results suggest that iterative relaxation can
partially compensate for limited network width by
allowing neurons to refine their internal states
during inference.
In wider networks, where the feedforward architecture
already provides sufficient capacity for the task,
additional relaxation appears to offer less benefit.
The improvement observed with fixed energy landscapes
also suggests that relaxation itself, rather than
Hebbian adaptation, is the main contributor to this
effect.
This points to a trade-off between network width
and inference-time computation.

\paragraph{Effect of energy coupling.}
Table~\ref{tab:spirals_alpha} shows the effect of
the energy coupling coefficient $\alpha$ on
classification accuracy with $T=32$ relaxation steps.
Stronger energy coupling generally improves accuracy
in narrow networks, with the highest mean accuracy
obtained at $\alpha=1$ for both $N=4$ and $N=6$.
Removing the explicit residual bypass improves mean
test accuracy by 6.83--7.16 percentage points at $N=4$
and by 7.52--9.53 percentage points at $N=6$
relative to the MLP.
At $N=8$, energy relaxation also improves mean accuracy
and reduces variability across seeds, whereas at
$N=10$ its effect on mean accuracy is small.
Hebbian adaptation does not consistently improve
classification accuracy relative to fixed energy
landscapes.
Figure~\ref{fig:spirals_ablations}(a) illustrates
the effect of energy coupling across network widths.

These results suggest that the internal energy dynamics
can support nonlinear computation without relying on
an explicit residual bypass. This is particularly
noticeable in narrow networks, where the limited number
of neurons may restrict the ability of a conventional
MLP to represent the decision boundary. In wider
networks, stronger energy coupling offers less benefit,
possibly because the network already has sufficient
capacity to solve the task. The improvements observed
with fixed energy landscapes also suggest that Hebbian
adaptation is not necessary to obtain these gains.
Although energy relaxation provides a way to improve
accuracy without increasing network width, it comes
at a substantially higher computational cost than
that of the corresponding MLPs.

\begingroup
\setlength{\intextsep}{6pt}
\setlength{\textfloatsep}{8pt}
\setlength{\floatsep}{6pt}

% ============================================================
% ARCHITECTURAL COMPARISON
% ============================================================

\begin{table}[H]
	\centering
	\caption{Classification accuracy and computational costs of MLPs
		and Energy Networks on Two Spirals ($T=32$, $\alpha=1$).
		$N$ denotes hidden-layer width and $M_0$ the initial
		number of components per neuron.
		Active components are summed across both hidden layers.
		Results are mean $\pm$ sample standard deviation over
		ten seeds, with the best accuracy per width in bold.}
	\label{tab:spirals_architecture}
	\scriptsize
	\setlength{\tabcolsep}{4pt}
	\begin{adjustbox}{max width=\textwidth}
		\begin{tabular}{clrrrrrrr}
			\toprule
			$N$ & Model & $M_0$
			& \shortstack{Gradient-trained\\parameters}
			& \shortstack{Active\\components}
			& \shortstack{Test accuracy\\(\%)}
			& \shortstack{Storage\\(B)}
			& \shortstack{Training\\(s)}
			& \shortstack{Inference\\($\mu$s/sample)} \\
			\midrule
			
			\multirow{7}{*}{4}
			& MLP        & -- & 58 & --
			& $67.56\pm3.61$ & 232
			& $11.56\pm0.30$ & $0.5\pm0.0$ \\
			& Fixed EN   & 4  & 58 & 32
			& $74.39\pm3.58$ & 808
			& $219.81\pm2.81$ & $60.4\pm0.9$ \\
			& Hebbian EN & 4  & 58 & $137\pm28$
			& $\mathbf{74.72\pm3.92}$ & 4392
			& $391.87\pm4.37$ & $488.6\pm129.1$ \\
			& Fixed EN   & 8  & 58 & 64
			& $74.71\pm5.29$ & 1320
			& $281.13\pm5.09$ & $128.1\pm60.0$ \\
			& Hebbian EN & 8  & 58 & $250\pm7$
			& $74.19\pm7.43$ & 4392
			& $415.48\pm3.25$ & $522.8\pm227.7$ \\
			& Fixed EN   & 16 & 58 & 128
			& $69.29\pm6.57$ & 2344
			& $398.10\pm6.23$ & $163.6\pm80.2$ \\
			& Hebbian EN & 16 & 58 & 256
			& $69.01\pm5.85$ & 4392
			& $500.17\pm3.96$ & $590.3\pm50.8$ \\
			
			\midrule
			
			\multirow{7}{*}{6}
			& MLP        & -- & 98 & --
			& $75.71\pm8.89$ & 392
			& $11.89\pm0.54$ & $0.7\pm0.3$ \\
			& Fixed EN   & 4  & 98 & 48
			& $85.24\pm9.81$ & 1448
			& $284.82\pm3.06$ & $163.4\pm71.7$ \\
			& Hebbian EN & 4  & 98 & $215\pm34$
			& $83.23\pm9.51$ & 8168
			& $514.76\pm13.96$ & $853.2\pm116.1$ \\
			& Fixed EN   & 8  & 98 & 96
			& $86.89\pm6.28$ & 2408
			& $319.74\pm34.25$ & $231.3\pm72.6$ \\
			& Hebbian EN & 8  & 98 & $377\pm4$
			& $\mathbf{86.96\pm7.06}$ & 8168
			& $513.15\pm31.24$ & $802.2\pm85.3$ \\
			& Fixed EN   & 16 & 98 & 192
			& $80.40\pm9.44$ & 4328
			& $476.79\pm2.48$ & $482.1\pm35.7$ \\
			& Hebbian EN & 16 & 98 & 384
			& $79.96\pm9.47$ & 8168
			& $605.75\pm7.13$ & $767.5\pm67.1$ \\
			
			\midrule
			
			\multirow{7}{*}{8}
			& MLP        & -- & 146 & --
			& $86.90\pm12.88$ & 584
			& $9.82\pm0.91$ & $0.5\pm0.0$ \\
			& Fixed EN   & 4  & 146 & 64
			& $90.68\pm4.49$ & 2248
			& $258.30\pm20.11$ & $99.5\pm59.0$ \\
			& Hebbian EN & 4  & 146 & $294\pm34$
			& $\mathbf{91.50\pm4.45}$ & 13000
			& $505.74\pm13.17$ & $956.8\pm80.7$ \\
			& Fixed EN   & 8  & 146 & 128
			& $87.19\pm7.68$ & 3784
			& $351.41\pm2.07$ & $289.8\pm49.6$ \\
			& Hebbian EN & 8  & 146 & $501\pm13$
			& $87.94\pm7.23$ & 13000
			& $559.78\pm1.85$ & $911.5\pm61.2$ \\
			& Fixed EN   & 16 & 146 & 256
			& $86.52\pm7.21$ & 6856
			& $423.44\pm16.86$ & $232.1\pm100.1$ \\
			& Hebbian EN & 16 & 146 & 512
			& $86.52\pm5.36$ & 13000
			& $522.89\pm17.88$ & $350.2\pm144.8$ \\
			
			\midrule
			
			\multirow{7}{*}{10}
			& MLP        & -- & 202 & --
			& $91.56\pm8.74$ & 808
			& $7.62\pm0.36$ & $0.6\pm0.0$ \\
			& Fixed EN   & 4  & 202 & 80
			& $90.29\pm7.11$ & 3208
			& $237.73\pm3.00$ & $116.7\pm45.0$ \\
			& Hebbian EN & 4  & 202 & $387\pm43$
			& $88.91\pm7.56$ & 18888
			& $527.35\pm8.47$ & $970.8\pm238.6$ \\
			& Fixed EN   & 8  & 202 & 160
			& $\mathbf{95.12\pm2.14}$ & 5448
			& $331.52\pm9.92$ & $141.7\pm1.5$ \\
			& Hebbian EN & 8  & 202 & $631\pm4$
			& $93.89\pm5.29$ & 18888
			& $587.16\pm4.78$ & $979.3\pm166.8$ \\
			& Fixed EN   & 16 & 202 & 320
			& $89.88\pm5.15$ & 9928
			& $545.96\pm4.16$ & $331.3\pm124.4$ \\
			& Hebbian EN & 16 & 202 & 640
			& $89.96\pm4.98$ & 18888
			& $684.55\pm14.16$ & $706.6\pm191.1$ \\
			
			\bottomrule
		\end{tabular}
	\end{adjustbox}
	
	\vspace{2pt}
	\begin{minipage}{0.98\textwidth}
		\footnotesize
		\textit{Notes.}
		All models are trained for 500 epochs.
		Hebbian Energy models undergo eight adaptation
		phases, with a maximum of $M_{\max}=32$
		Gaussian components per neuron.
		Models of the same width have identical numbers of
		gradient-trained parameters.
		Storage includes parameters and persistent buffers.
		Training time includes Hebbian adaptation but excludes
		initialization. Per-sample inference time is obtained
		by dividing the median batch latency by 64.
		Zero standard deviations are omitted except for timing.
		Concurrent runs may affect timing measurements.
	\end{minipage}
\end{table}

\begin{table}[H]
	\centering
	\caption{
		Effect of the energy coupling coefficient $\alpha$
		on Two Spirals classification ($T=32$, $M_0=4$).
		The case $\alpha=0$ corresponds to the MLP reference,
		while $\alpha=1$ removes the residual bypass.
		Test accuracy (\%) is reported as mean $\pm$ standard
		deviation over ten seeds, with the highest mean
		in each column highlighted in bold.
	}
	\label{tab:spirals_alpha}
	\scriptsize
	\setlength{\tabcolsep}{4pt}
	\renewcommand{\arraystretch}{1.2}
	
	\begin{adjustbox}{max width=\textwidth}
		\begin{tabular}{c*{8}{c}}
			\toprule
			& \multicolumn{2}{c}{$N=4$}
			& \multicolumn{2}{c}{$N=6$}
			& \multicolumn{2}{c}{$N=8$}
			& \multicolumn{2}{c}{$N=10$} \\
			\cmidrule(lr){2-3}
			\cmidrule(lr){4-5}
			\cmidrule(lr){6-7}
			\cmidrule(lr){8-9}
			$\alpha$
			& Fixed & Hebbian
			& Fixed & Hebbian
			& Fixed & Hebbian
			& Fixed & Hebbian \\
			\midrule
			
			0.00
			& \multicolumn{2}{c}{$67.56 \pm 3.61$}
			& \multicolumn{2}{c}{$75.71 \pm 8.89$}
			& \multicolumn{2}{c}{$86.90 \pm 12.88$}
			& \multicolumn{2}{c}{$91.56 \pm 8.74$} \\
			\midrule
			
			0.10
			& $67.32 \pm 3.94$
			& $67.52 \pm 3.86$
			& $76.31 \pm 8.37$
			& $76.25 \pm 7.90$
			& $88.21 \pm 11.51$
			& $88.24 \pm 11.47$
			& $\mathbf{91.58 \pm 8.38}$
			& $91.58 \pm 8.45$ \\
			
			0.25
			& $68.76 \pm 3.77$
			& $68.40 \pm 4.08$
			& $77.90 \pm 6.89$
			& $76.28 \pm 8.39$
			& $89.48 \pm 8.53$
			& $88.84 \pm 9.64$
			& $91.25 \pm 8.25$
			& $91.35 \pm 8.00$ \\
			
			0.50
			& $72.89 \pm 4.35$
			& $71.40 \pm 4.44$
			& $81.81 \pm 9.34$
			& $81.11 \pm 9.34$
			& $\mathbf{91.23 \pm 6.43}$
			& $91.10 \pm 6.31$
			& $90.46 \pm 8.43$
			& $\mathbf{92.09 \pm 6.39}$ \\
			
			0.75
			& $73.76 \pm 3.05$
			& $72.99 \pm 3.74$
			& $82.10 \pm 9.75$
			& $81.84 \pm 9.57$
			& $88.19 \pm 7.48$
			& $88.32 \pm 7.00$
			& $90.97 \pm 6.32$
			& $90.78 \pm 5.99$ \\
			
			1.00
			& $\mathbf{74.39 \pm 3.58}$
			& $\mathbf{74.72 \pm 3.92}$
			& $\mathbf{85.24 \pm 9.81}$
			& $\mathbf{83.23 \pm 9.51}$
			& $90.68 \pm 4.49$
			& $\mathbf{91.50 \pm 4.45}$
			& $90.29 \pm 7.11$
			& $88.91 \pm 7.56$ \\
			
			\bottomrule
		\end{tabular}
	\end{adjustbox}
\end{table}

\begin{table}[H]
	\centering
	\caption{
		Effect of relaxation depth $T$ on Two Spirals
		classification and inference latency with full energy
		coupling ($\alpha=1$).
		Test accuracy (\%) is reported as mean $\pm$ standard
		deviation over ten seeds.
		Inference latency (ms/batch, batch size 64) is reported
		as mean $\pm$ standard deviation of per-seed medians.
		Inference timings were measured independently
		for each experimental sweep and may differ across
		tables due to variations in computational load.
		The highest mean accuracy in each column is shown in bold.
	}
	\label{tab:spirals_steps}
	\scriptsize
	\setlength{\tabcolsep}{4pt}
	\renewcommand{\arraystretch}{1.2}
	
	\begin{adjustbox}{max width=\textwidth}
		\begin{tabular}{c*{8}{c}}
			\toprule
			& \multicolumn{2}{c}{$N=4$}
			& \multicolumn{2}{c}{$N=6$}
			& \multicolumn{2}{c}{$N=8$}
			& \multicolumn{2}{c}{$N=10$} \\
			\cmidrule(lr){2-3}
			\cmidrule(lr){4-5}
			\cmidrule(lr){6-7}
			\cmidrule(lr){8-9}
			$T$
			& Fixed & Hebbian
			& Fixed & Hebbian
			& Fixed & Hebbian
			& Fixed & Hebbian \\
			\midrule
			
			\multicolumn{9}{c}{
				\textbf{Test accuracy (\%)}
			} \\
			\midrule
			
			MLP
			& \multicolumn{2}{c}{$67.56 \pm 3.61$}
			& \multicolumn{2}{c}{$75.71 \pm 8.89$}
			& \multicolumn{2}{c}{$86.90 \pm 12.88$}
			& \multicolumn{2}{c}{$91.56 \pm 8.74$} \\
			
			1
			& $67.39 \pm 3.65$
			& $67.47 \pm 3.60$
			& $76.00 \pm 8.86$
			& $75.96 \pm 8.54$
			& $87.94 \pm 11.76$
			& $88.12 \pm 11.58$
			& $91.80 \pm 8.72$
			& $91.78 \pm 8.65$ \\
			
			2
			& $67.77 \pm 3.47$
			& $67.96 \pm 3.33$
			& $77.07 \pm 8.43$
			& $76.93 \pm 8.24$
			& $87.70 \pm 11.62$
			& $87.62 \pm 11.58$
			& $91.60 \pm 8.51$
			& $91.50 \pm 8.52$ \\
			
			4
			& $68.27 \pm 4.27$
			& $67.87 \pm 4.26$
			& $77.18 \pm 6.53$
			& $76.96 \pm 6.98$
			& $88.16 \pm 9.82$
			& $87.98 \pm 10.10$
			& $91.13 \pm 8.56$
			& $90.71 \pm 8.83$ \\
			
			8
			& $73.67 \pm 5.70$
			& $73.06 \pm 6.65$
			& $80.95 \pm 9.10$
			& $80.50 \pm 8.79$
			& $90.69 \pm 7.01$
			& $90.31 \pm 7.46$
			& $91.77 \pm 7.75$
			& $\mathbf{91.81} \pm 6.72$ \\
			
			16
			& $74.36 \pm 2.52$
			& $73.64 \pm 2.39$
			& $82.50 \pm 8.91$
			& $81.40 \pm 9.41$
			& $88.78 \pm 8.51$
			& $89.19 \pm 6.20$
			& $90.68 \pm 7.00$
			& $91.15 \pm 6.10$ \\
			
			32
			& $74.39 \pm 3.58$
			& $\mathbf{74.72} \pm 3.92$
			& $85.24 \pm 9.81$
			& $83.23 \pm 9.51$
			& $90.68 \pm 4.49$
			& $91.50 \pm 4.45$
			& $90.29 \pm 7.11$
			& $88.91 \pm 7.56$ \\
			
			64
			& $\mathbf{75.51} \pm 3.50$
			& $73.90 \pm 4.19$
			& $\mathbf{86.17} \pm 7.42$
			& $\mathbf{85.94} \pm 7.19$
			& $\mathbf{91.37} \pm 6.57$
			& $\mathbf{92.04} \pm 4.90$
			& $\mathbf{92.92} \pm 6.28$
			& $91.53 \pm 6.39$ \\
			
			\midrule
			\multicolumn{9}{c}{
				\textbf{Inference latency (ms/batch)}
			} \\
			\midrule
			
			MLP
			& \multicolumn{2}{c}{$0.0299 \pm 0.0005$}
			& \multicolumn{2}{c}{$0.0333 \pm 0.0008$}
			& \multicolumn{2}{c}{$0.0390 \pm 0.0227$}
			& \multicolumn{2}{c}{$0.0356 \pm 0.0002$} \\
			
			1
			& $0.1812 \pm 0.0935$
			& $0.4189 \pm 0.1894$
			& $0.1858 \pm 0.0028$
			& $0.5642 \pm 0.0825$
			& $0.1886 \pm 0.0012$
			& $0.6405 \pm 0.3108$
			& $0.2469 \pm 0.0105$
			& $0.8574 \pm 0.0265$ \\
			
			2
			& $0.2556 \pm 0.0032$
			& $0.6803 \pm 0.0089$
			& $0.3202 \pm 0.0026$
			& $1.0123 \pm 0.0232$
			& $0.4091 \pm 0.2239$
			& $1.0846 \pm 0.0588$
			& $0.4557 \pm 0.0143$
			& $1.6589 \pm 0.0584$ \\
			
			4
			& $0.4756 \pm 0.0103$
			& $1.3174 \pm 0.0167$
			& $0.5972 \pm 0.0210$
			& $1.9661 \pm 0.0566$
			& $0.6491 \pm 0.0370$
			& $2.1814 \pm 0.3425$
			& $0.9077 \pm 0.0438$
			& $3.5243 \pm 0.1380$ \\
			
			8
			& $0.9138 \pm 0.0259$
			& $2.6929 \pm 0.0519$
			& $1.1373 \pm 0.0130$
			& $3.9426 \pm 0.3224$
			& $1.2988 \pm 0.0477$
			& $4.8291 \pm 0.5726$
			& $1.7921 \pm 0.0671$
			& $7.3521 \pm 0.9109$ \\
			
			16
			& $1.8908 \pm 0.0621$
			& $6.3931 \pm 1.1301$
			& $2.2259 \pm 0.0278$
			& $7.8773 \pm 0.5542$
			& $2.7988 \pm 0.3746$
			& $9.1229 \pm 0.0812$
			& $3.7859 \pm 0.2336$
			& $21.6841 \pm 7.7541$ \\
			
			32
			& $3.8056 \pm 0.0167$
			& $14.2363 \pm 6.1499$
			& $4.4427 \pm 0.2041$
			& $15.2480 \pm 0.1873$
			& $7.9310 \pm 2.6002$
			& $54.9858 \pm 17.0392$
			& $19.7680 \pm 7.2347$
			& $104.0623 \pm 7.8965$ \\
			
			64
			& $21.8721 \pm 6.6386$
			& $78.1932 \pm 3.9219$
			& $13.8303 \pm 4.2665$
			& $65.1022 \pm 13.8532$
			& $30.7175 \pm 2.7577$
			& $115.3617 \pm 2.7407$
			& $44.7405 \pm 3.9510$
			& $168.8911 \pm 11.9871$ \\
			
			\bottomrule
		\end{tabular}
	\end{adjustbox}
\end{table}

% ============================================================
% RELAXATION MIXING ABLATION
% ============================================================

% ============================================================
% RELAXATION DEPTH ABLATION
% ============================================================

\endgroup
\paragraph{Effect of the adaptation schedule.}
We investigate how the timing and frequency of
local adaptation affect classification performance.
We use a network of width $N=6$ with $M_0=4$
initial Gaussian components per neuron, $T=32$
relaxation steps, and $\alpha=1$.
We vary the warmup duration over $\{25,150,300\}$
epochs and the adaptation interval over
$\{1,5,25\}$ epochs, keeping all other training
parameters unchanged.
Table~\ref{tab:spirals_schedule_ablation}
reports test accuracy, total training time,
cumulative time spent on local adaptation, and
the final number of Gaussian components.

Reducing the adaptation interval from 25 to 5
epochs improves mean test accuracy for all three
warmup durations. A warmup of 150 epochs and an
adaptation interval of 5 epochs achieve the
highest mean accuracy of $88.45\%$. 
These results show that Hebbian adaptation can
improve classification performance beyond that
achieved with fixed energy landscapes when
appropriately scheduled.

Earlier and more frequent adaptation generally
increases the number of Gaussian components
and the computational cost of training.
However, combining a short warmup with adaptation
at every epoch substantially degrades classification
performance. Excessive local adaptation may
destabilize global learning when the network has
insufficient time to develop stable representations
between landscape updates.
The effectiveness of Hebbian learning therefore
depends on its balance with global optimization.
\begin{table}[H]
	\centering
	\caption{Effect of the local adaptation schedule
		on Two Spirals classification. Warmup and
		adaptation intervals are measured in epochs.
		Adaptations denotes the number of local
		adaptation events during training.
		Training denotes the total training time,
		while Adaptation denotes the cumulative time
		spent executing local adaptation, including
		Hebbian reinforcement and novelty-driven
		component allocation.
		Adaptation time is included in the total
		training time.
		Components denotes the final total number
		of Gaussian components across the network.
		Results are reported as mean $\pm$ standard
		deviation over ten seeds.
		Timing measurements are obtained from separate
		experimental runs and may differ from those in
		the architectural comparison due to concurrent
		execution and computational load.
		The first row corresponds to the reference
		schedule. Bold indicates the highest mean
		accuracy within each warmup group.}
	\label{tab:spirals_schedule_ablation}
	\scriptsize
	\setlength{\tabcolsep}{4pt}
	\renewcommand{\arraystretch}{1.15}
	\begin{tabular}{rrrcccc}
		\toprule
		Warmup & Interval & Adaptations &
		Accuracy (\%) &
		Training (s) &
		Adaptation (s) &
		Components \\
		\midrule
		300 & 25 & 8
		& $83.23\pm9.51$
		& $147.62\pm4.52$
		& $6.15\pm0.10$
		& $214.9\pm34.2$ \\
		300 & 5 & 40
		& $86.69\pm6.58$
		& $173.76\pm1.35$
		& $31.37\pm0.90$
		& $222.5\pm31.8$ \\
		300 & 1 & 200
		& $\mathbf{87.06\pm5.74}$
		& $279.08\pm8.93$
		& $146.51\pm6.11$
		& $229.4\pm31.8$ \\
		\midrule
		150 & 25 & 14
		& $84.58\pm6.24$
		& $187.86\pm4.96$
		& $10.14\pm0.26$
		& $243.7\pm27.7$ \\
		150 & 5 & 70
		& $\mathbf{88.45\pm5.57}$
		& $237.89\pm3.72$
		& $53.19\pm0.71$
		& $249.1\pm26.5$ \\
		150 & 1 & 350
		& $87.89\pm8.60$
		& $453.64\pm3.01$
		& $267.37\pm2.53$
		& $252.2\pm29.0$ \\
		\midrule
		25 & 25 & 19
		& $86.81\pm8.12$
		& $212.96\pm2.09$
		& $12.90\pm0.18$
		& $261.0\pm17.1$ \\
		25 & 5 & 95
		& $\mathbf{88.09\pm4.93}$
		& $283.46\pm2.39$
		& $69.46\pm0.71$
		& $265.7\pm13.9$ \\
		25 & 1 & 475
		& $81.69\pm9.75$
		& $553.53\pm2.77$
		& $341.16\pm3.03$
		& $269.1\pm17.4$ \\
		\bottomrule
	\end{tabular}
\end{table}
\subsection{Fashion-MNIST classification}
\label{app:fashion_energy}

\paragraph{Experimental setup.}
To investigate Energy Neurons in higher-dimensional
representation spaces, we consider Fashion-MNIST
classification \citep{xiao2017fashion}.
We use a fully connected architecture with layer dimensions
$784 \rightarrow 64 \rightarrow 32 \rightarrow 32
\rightarrow 10$.
The first hidden layer provides a trainable representation
of the input image, while the subsequent two layers each
contain 32 Energy Neurons, with internal dimensionalities
of 64 and 32, respectively.
Each neuron independently relaxes the representation
received from the preceding layer.
The relaxed state is combined with the original input
according to Eq.~\eqref{eq:main_residual}
before scalar projection.
Layer normalization followed by $\tanh(0.6x)$
is applied in all hidden layers.

The energy landscapes are initialized after five epochs
of supervised warm-up.
Four Gaussian centers per neuron are selected by
farthest-point sampling from 1,024 training examples.
The bandwidth of neuron $i$ is determined as
\begin{equation}
	\sigma_i =
	\max\left\{
	\beta \Delta_i,\,
	\frac{1}{2}Q_{0.75}(r_i)
	\right\},
\end{equation}
where $\Delta_i$ is the minimum pairwise distance between
the centers, $Q_{0.75}(r_i)$ is the 75th percentile of
the distances from the initialization cues to their nearest
centers, and $\beta=0.3$.
The initial Gaussian strengths are proportional to
$\sigma_i^2$. This initialization accounts for both the separation
between Gaussian centers and the distances of input
representations to their nearest centers, avoiding
excessively narrow Gaussian components.

We compare the MLP, Fixed Energy, and Hebbian Energy
variants introduced in the preceding subsection.
All models are trained for 50 epochs using Adam with
a learning rate of $10^{-3}$ and a batch size of 128.
For the energy-based variants, we set $\gamma=0.3$
and $\kappa=0$.
As in the Two Spirals experiment, we use a
neuron-specific relaxation step size,
\begin{equation}
	h_i=\min\left\{
	0.2,\,
	\left(
	\gamma+
	\frac{\sum_j w_{i,j}}{\sigma_i^2}
	\right)^{-1}
	\right\}.
\end{equation}
Gaussian contributions beyond four bandwidths
are ignored during relaxation and Hebbian
reinforcement.
We investigate energy coupling coefficients
$\alpha\in\{0,0.25,0.5,0.75,1\}$ using $T=1$
relaxation step.

\begin{table*}[t]
	\centering
	
	% ========================================================
	% TABLE 1: RELAXATION MIXING AND ADAPTATION SCHEDULE
	% ========================================================
	
	\caption{
		Effect of relaxation mixing and Hebbian adaptation
		schedule on Fashion-MNIST classification and internal
		landscape organization.
		All experiments use $T=1$ and report mean $\pm$
		standard deviation over five seeds.
		In panel (a), Hebbian adaptation starts at epoch 10
		and is performed every epoch.
		In panel (b), $\alpha=1$.
		Landscape statistics are measured at the checkpoint
		with the highest validation accuracy.
	}
	\label{tab:fashion_alpha_schedule}
	\scriptsize
	\setlength{\tabcolsep}{5pt}
	\renewcommand{\arraystretch}{1.05}
	
	\begin{tabular}{llrrrrrr}
		\toprule
		\multicolumn{8}{l}{
			\textbf{(a) Relaxation mixing coefficient}
		} \\
		\midrule
		$\alpha$ & Model
		& Test acc. (\%)
		& Train (s)
		& Adapt. (s)
		& Infer. ($\mu$s)
		& Centers
		& Minima \\
		\midrule
		
		0.00 & Fixed
		& $87.97\pm0.25$
		& $15.89\pm0.10$
		& $0.03\pm0.01$
		& $1.21\pm0.05$
		& $256.0\pm0.0$
		& $247.2\pm6.5$ \\
		
		0.00 & Hebbian
		& $87.97\pm0.25$
		& $33.38\pm0.20$
		& $17.50\pm0.23$
		& $1.20\pm0.07$
		& $1024.0\pm0.0$
		& $70.2\pm7.7$ \\
		
		\addlinespace[2pt]
		
		0.25 & Fixed
		& $87.96\pm0.26$
		& $150.96\pm1.15$
		& $0.06\pm0.01$
		& $21.64\pm3.15$
		& $256.0\pm0.0$
		& $249.0\pm4.4$ \\
		
		0.25 & Hebbian
		& $87.95\pm0.25$
		& $428.62\pm6.68$
		& $21.64\pm0.33$
		& $53.56\pm21.62$
		& $1024.0\pm0.0$
		& $70.4\pm7.1$ \\
		
		\addlinespace[2pt]
		
		0.50 & Fixed
		& $87.92\pm0.22$
		& $146.96\pm1.52$
		& $0.04\pm0.01$
		& $17.44\pm5.23$
		& $256.0\pm0.0$
		& $249.4\pm2.9$ \\
		
		0.50 & Hebbian
		& $87.98\pm0.27$
		& $425.81\pm4.23$
		& $22.02\pm0.41$
		& $50.09\pm16.65$
		& $1024.0\pm0.0$
		& $71.4\pm7.0$ \\
		
		\addlinespace[2pt]
		
		0.75 & Fixed
		& $88.00\pm0.25$
		& $145.64\pm1.62$
		& $0.15\pm0.07$
		& $22.74\pm3.53$
		& $256.0\pm0.0$
		& $248.6\pm3.8$ \\
		
		0.75 & Hebbian
		& $87.95\pm0.26$
		& $443.99\pm3.44$
		& $22.19\pm0.84$
		& $52.23\pm21.80$
		& $1024.0\pm0.0$
		& $71.6\pm7.3$ \\
		
		\addlinespace[2pt]
		
		1.00 & Fixed
		& $87.80\pm0.30$
		& $146.70\pm1.56$
		& $0.06\pm0.01$
		& $21.00\pm6.50$
		& $256.0\pm0.0$
		& $247.4\pm3.6$ \\
		
		1.00 & Hebbian
		& $87.95\pm0.22$
		& $427.92\pm3.28$
		& $21.46\pm0.58$
		& $51.75\pm18.47$
		& $1024.0\pm0.0$
		& $71.8\pm7.1$ \\
		
		\midrule
		\multicolumn{8}{l}{
			\textbf{(b) Hebbian adaptation schedule}
		} \\
		\midrule
		
		Start & Interval
		& Test acc. (\%)
		& Train (s)
		& Adapt. (s)
		& Infer. ($\mu$s)
		& Centers
		& Minima \\
		\midrule
		
		10 & 1
		& $87.95\pm0.22$
		& $457.51\pm2.12$
		& $20.56\pm0.58$
		& $57.72\pm16.34$
		& $1024.0\pm0.0$
		& $71.8\pm7.1$ \\
		
		10 & 5
		& $87.80\pm0.33$
		& $420.57\pm2.80$
		& $4.82\pm0.12$
		& $47.83\pm9.36$
		& $1024.0\pm0.0$
		& $123.2\pm20.5$ \\
		
		\addlinespace[2pt]
		
		20 & 1
		& $87.94\pm0.28$
		& $359.09\pm2.65$
		& $16.45\pm0.46$
		& $55.72\pm24.06$
		& $1024.0\pm0.0$
		& $111.8\pm26.8$ \\
		
		20 & 5
		& $87.94\pm0.26$
		& $352.56\pm2.49$
		& $3.72\pm0.20$
		& $47.52\pm14.86$
		& $1023.8\pm0.4$
		& $171.0\pm19.4$ \\
		
		\addlinespace[2pt]
		
		30 & 1
		& $87.78\pm0.25$
		& $287.61\pm4.60$
		& $11.13\pm0.33$
		& $47.68\pm27.94$
		& $870.4\pm343.5$
		& $190.8\pm38.1$ \\
		
		30 & 5
		& $87.78\pm0.28$
		& $289.07\pm1.88$
		& $2.74\pm0.12$
		& $40.13\pm10.55$
		& $870.4\pm343.5$
		& $210.6\pm23.7$ \\
		
		\bottomrule
	\end{tabular}
	
	\par\vspace{3pt}
	
	\begin{minipage}{0.98\textwidth}
		\footnotesize
		\textit{Notes.}
		Start and interval are expressed in epochs.
		Training time includes local adaptation.
		Inference time is reported per sample.
		Center and minimum counts are summed across both
		energy layers.
		At $\alpha=0$, internal relaxation does not
		contribute to the forward response, but local
		landscape adaptation remains enabled in the
		Hebbian model.
	\end{minipage}
	
	\par\vspace{10pt}
	
	% ========================================================
	% TABLE 2: DATA AVAILABILITY AND CLASS COUNT
	% ========================================================
	
	\caption{Dependence of classification performance and
		attractor organization on Hebbian data availability
		and the number of classification classes on Fashion-MNIST.
		Results are reported as mean $\pm$ standard deviation
		over five seeds.}
	\label{tab:fashion_attractor_ablation}
	\scriptsize
	\setlength{\tabcolsep}{3pt}
	\renewcommand{\arraystretch}{1.0}
	
	\begin{tabular}{ccccccccc}
		\toprule
		Setting & Train (\%) & Val. (\%) & Test (\%) &
		\shortstack{Initial\\minima} &
		\shortstack{L1\\minima} &
		\shortstack{L2\\minima} &
		\shortstack{Total\\minima} &
		\shortstack{Minima/\\neuron} \\
		\midrule
		
		\multicolumn{9}{l}{\textit{Hebbian data availability}} \\
		\midrule
		
		10\%
		& $95.70\pm0.33$
		& $88.05\pm0.47$
		& $87.38\pm0.23$
		& $249.40\pm3.36$
		& $34.40\pm2.19$
		& $37.20\pm4.97$
		& $71.60\pm4.72$
		& $1.12\pm0.07$ \\
		
		20\%
		& $95.84\pm0.27$
		& $88.02\pm0.37$
		& $87.41\pm0.24$
		& $249.40\pm3.36$
		& $34.40\pm2.51$
		& $35.80\pm5.76$
		& $70.20\pm6.61$
		& $1.10\pm0.10$ \\
		
		40\%
		& $95.85\pm0.27$
		& $88.12\pm0.38$
		& $87.41\pm0.16$
		& $249.40\pm3.36$
		& $34.40\pm1.82$
		& $37.20\pm4.97$
		& $71.60\pm4.28$
		& $1.12\pm0.07$ \\
		
		80\%
		& $95.79\pm0.32$
		& $88.04\pm0.46$
		& $87.36\pm0.19$
		& $249.40\pm3.36$
		& $34.20\pm2.49$
		& $36.60\pm3.91$
		& $70.80\pm4.71$
		& $1.11\pm0.07$ \\
		
		100\%
		& $95.74\pm0.33$
		& $88.06\pm0.41$
		& $87.32\pm0.32$
		& $249.40\pm3.36$
		& $33.80\pm2.05$
		& $36.80\pm5.89$
		& $70.60\pm6.47$
		& $1.10\pm0.10$ \\
		
		\midrule
		\multicolumn{9}{l}{
			\textit{Number of classification classes}
		} \\
		\midrule
		
		2
		& $100.00\pm0.00$
		& $97.56\pm3.90$
		& $97.48\pm3.75$
		& $256.00\pm0.00$
		& $53.40\pm16.18$
		& $69.60\pm31.03$
		& $123.00\pm46.00$
		& $1.92\pm0.72$ \\
		
		4
		& $99.34\pm0.66$
		& $93.30\pm4.87$
		& $92.73\pm5.11$
		& $255.40\pm1.34$
		& $53.20\pm22.96$
		& $73.60\pm30.97$
		& $126.80\pm50.45$
		& $1.98\pm0.79$ \\
		
		6
		& $98.74\pm0.86$
		& $90.96\pm2.67$
		& $90.29\pm2.77$
		& $254.20\pm4.02$
		& $41.00\pm7.81$
		& $60.00\pm8.22$
		& $101.00\pm14.88$
		& $1.58\pm0.23$ \\
		
		8
		& $97.75\pm1.01$
		& $89.69\pm1.94$
		& $88.98\pm2.24$
		& $251.60\pm6.11$
		& $38.60\pm5.73$
		& $37.40\pm5.94$
		& $76.00\pm10.65$
		& $1.19\pm0.17$ \\
		
		10
		& $95.74\pm0.33$
		& $88.06\pm0.41$
		& $87.32\pm0.32$
		& $249.40\pm3.36$
		& $33.80\pm2.05$
		& $36.80\pm5.89$
		& $70.60\pm6.47$
		& $1.10\pm0.10$ \\
		
		\bottomrule
	\end{tabular}
\end{table*}

Under the default adaptation schedule, Hebbian
updates are performed after each epoch starting
from epoch 10, using 1,000 training examples per
adaptation phase to limit computational cost.
The effects of adaptation timing and frequency
are investigated separately.
We set $M_{\max}=16$, $\nu=2$, $\eta=10^{-3}$,
$\lambda=10^{-4}$, and $\rho=0.95$.
New components are initialized with strength
$0.1\sigma_i^2$.
The Hebbian reinforcement term is additionally
scaled by $\sigma_i^2$, so that the effective
plasticity learning rate for neuron $i$ is
$\eta_i=\eta\sigma_i^2$.
The total number of Gaussian components can therefore
increase from 256 to 1,024 without changing the number
of gradient-trained parameters.

Experiments are conducted over five random seeds,
with 50,000 training, 10,000 validation, and 10,000
test examples.
Alongside classification accuracy and computational cost,
we record the number of Gaussian components and detected
minima in each energy layer.
Minima are identified by center-initialized mean-shift
iterations and verified using the energy gradient and
Hessian positive-definiteness.

\paragraph{Relaxation mixing and adaptation schedule.}
Varying the relaxation mixing coefficient $\alpha$
has little effect on classification accuracy, while
substantially increasing computational cost
(Table~\ref{tab:fashion_alpha_schedule}).
Compared with $\alpha=0$, enabling relaxation increases
training time by approximately one order of magnitude
for both energy-based variants.
Inference time increases by a factor of approximately
17 for Fixed Energy and 43 for Hebbian Energy at
$\alpha=1$.

An interesting observation is that the number of detected
minima remains nearly unchanged across different values
of $\alpha$, but depends strongly on the Hebbian
adaptation schedule.
Although Hebbian adaptation increases the number of
Gaussian components from 256 to 1,024, the number of
detected minima decreases from approximately 248 to 72.
Less frequent and later Hebbian updates result in a
larger number of minima, while classification accuracy
remains nearly unchanged.
In particular, increasing the update interval from one
to five epochs at a starting epoch of 10 increases the
number of detected minima from $71.8$ to $123.2$ without
changing the number of allocated components.

Local plasticity substantially changes the internal
energy landscapes, while classification accuracy
remains nearly unchanged.
This may be because the conventional MLP already
learns representations that are sufficient for this task.
Interestingly, adding more Gaussian components does
not necessarily lead to more attractors.

\paragraph{Data-dependent attractor organization.}
For these experiments, we use $T=8$ relaxation
steps and energy coupling $\alpha=0.25$.
Hebbian adaptation is performed after each epoch
starting from epoch 10, with all remaining
hyperparameters unchanged.
We vary the fraction of training data accessible to
Hebbian plasticity from $10\%$ to $100\%$, keeping
the full training set for backpropagation and fixing
the number of Hebbian presentations per update.
Separately, we vary the number of classes
$K\in\{2,4,6,8,10\}$ while keeping the hidden-layer
architecture and energy hyperparameters unchanged.
For each seed, classes are randomly selected using
nested subsets. The training, validation, and test
sets are restricted to the selected classes.
Training examples are repeatedly shuffled to maintain
50,000 supervised presentations per epoch across
all class counts.

As shown in Table~\ref{tab:fashion_attractor_ablation},
increasing the fraction of training data accessible
to Hebbian plasticity from 10\% to 100\% has little
effect on test accuracy. Across these configurations,
mean test accuracy varies by only $0.09$ percentage points.
The mean number of detected minima remains between
$70.2$ and $71.6$, or approximately $1.1$ minima
per neuron. Increasing the number of classes from four to ten
has a much larger effect.
The mean number of minima decreases by $44.3\%$,
and its standard deviation across seeds decreases
by $87.2\%$.
The changes are larger in the second energy layer.
Within the tested range, the classification task
appears to have a greater influence on attractor
organization than the amount of data available
for Hebbian adaptation.

Overall, the energy networks achieve classification
accuracy comparable to that of the conventional MLP,
while Hebbian plasticity substantially reorganizes
their internal energy landscapes.
The resulting attractor organization depends on the
classification task and remains relatively insensitive
to the amount of data available for local plasticity.

\clearpage
\section{Task-Free Continual Associative Memory}
\label{app:distributed_memory}

The preceding experiments investigate associative memory formation
within individual Energy Neurons and their integration into networks
trained by backpropagation. Here, we consider a different setting
in which a collection of Energy Neurons operates as a distributed
associative memory.

We conduct experiments on Omniglot \citep{lake2015human}
and CIFAR-100 \citep{krizhevsky2009learning} under two
complementary evaluation protocols. For Omniglot, we investigate
instance-level associative retrieval in raw pixel space.
For CIFAR-100, we investigate direct reconstruction of
512-dimensional representations obtained from a frozen
pretrained encoder, without access to a retrieval gallery.

In both settings, observations are presented sequentially
without class labels or task boundaries, and the memory
system is subsequently queried with corrupted observations.

We compare Energy Neurons with nearest-neighbor memory
\citep{cover1967nearest}, radial basis function models
\citep{bishop1995neural}, modern Hopfield networks
\citep{ramsauer2021hopfield}, flexible kernel memory
\citep{nowicki2010flexible}, and autoencoders
\citep{hinton2006reducing} with and without experience
replay \citep{rolnick2019experience}.
We consider both global and local variants of RBF
and Hopfield models and include an identity baseline
that returns the corrupted input without reconstruction.

All memory-based models are evaluated under identical
persistent storage budgets within each experimental setting.
We examine how associative retrieval, reconstruction error,
and forgetting depend on the number of presented observations,
the available storage, and the severity of input corruption.
Additional experiments investigate the contributions of
Hebbian plasticity, iterative relaxation, and the number
of Energy Neurons to associative memory performance.
\subsection{Baseline Algorithms}
\label{app:distributed_baselines}
The following sections describe the implementation
and retrieval procedures of each baseline. All baseline formulations operate on vectors
$\mathbf{x}\in\mathbb{R}^{d}$, representing either
raw image pixels or pretrained image embeddings.
For raw images, $\Omega$ denotes the set of observed
pixel coordinates. For the embedding experiment,
corruption is applied before feature extraction,
and the resulting embedding is treated as fully
observed, with $\Omega=\{1,\ldots,d\}$.

\textit{Identity.}
The corrupted input is returned without modification.
No observations are stored.

\textit{Running mean (Mean).}
We maintain the running mean of all previously
encountered observations using the online update
\begin{equation}
	\boldsymbol{\mu}_n =
	\boldsymbol{\mu}_{n-1}
	+ \frac{1}{n}
	(\mathbf{x}_n-\boldsymbol{\mu}_{n-1}).
\end{equation}
For every query, the reconstruction is given by
$\hat{\mathbf{x}}(\mathbf{u})=\boldsymbol{\mu}_n$,
independently of the corrupted input.
This baseline requires only a mean vector and
an observation counter.

\textit{$k$-nearest neighbors (kNN).}
We adapt distance-weighted nearest-neighbor methods
\citep{cover1967nearest,dudani1976distance}
for associative memory, using Gaussian weights
to reconstruct observations.
Previously encountered observations are retained
using reservoir sampling \citep{vitter1985random}.
Given a corrupted query $u$, the nearest stored
observations are selected according to the mask-aware
squared Euclidean distance
\begin{equation}
	D_\Omega(u,x_j)=
	\frac{d}{\max(1,|\Omega|)}
	\sum_{i\in\Omega}(u_i-x_{j,i})^2,
\end{equation}
where $\Omega$ denotes the set of observed coordinates
and $d$ is the input dimensionality.
The rescaling compensates for the reduced number
of observed coordinates.
Reconstruction is obtained as a normalized
Gaussian-weighted average of the selected observations:
\begin{equation}
	\hat{x}(u)=
	\frac{
		\sum_{j\in\mathcal{N}_k(u)}
		\exp\left(-D_\Omega(u,x_j)/(2\sigma^2d)\right)x_j
	}{
		\sum_{j\in\mathcal{N}_k(u)}
		\exp\left(-D_\Omega(u,x_j)/(2\sigma^2d)\right)
	},
\end{equation}
where $\mathcal{N}_k(u)$ denotes the indices of the
$\min(k,C)$ nearest stored observations, $C$ is the
number of stored observations, and $\sigma\sqrt{d}$
is the effective Gaussian bandwidth.
The number of neighbors $k$ and the bandwidth
parameter $\sigma$ are selected by hyperparameter search.

\textit{Radial basis function memory (RBF).}
We adapt radial basis function networks
\citep{broomhead1988,moody1989fast} for sequential
associative memory, with novelty-driven center
allocation inspired by \citet{platt1991resource}.
Let $d$ denote the input dimensionality, $\sigma>0$
the dimensionless Gaussian bandwidth parameter, and
$\nu>0$ the dimensionless novelty parameter.
Given an incoming observation $\mathbf{x}$, a new
center is allocated at $\mathbf{x}$ if
\begin{equation}
	\min_j \|\mathbf{x}-\mathbf{c}_j\|_2^2
	> \nu^2\sigma^2d,
\end{equation}
provided that an unused memory slot is available.
Otherwise, the nearest center, indexed by
\begin{equation}
	j^\ast =
	\arg\min_j \|\mathbf{x}-\mathbf{c}_j\|_2^2,
\end{equation}
is updated according to
\begin{equation}
	\mathbf{c}_{j^\ast} \leftarrow
	\mathbf{c}_{j^\ast}
	+ \eta(\mathbf{x}-\mathbf{c}_{j^\ast}),
\end{equation}
where $\eta=0.05$ is the fixed center adaptation rate.

Given a corrupted query $\mathbf{u}$, reconstruction
is obtained as a normalized Gaussian-weighted average
of the allocated centers:
\begin{equation}
	\hat{\mathbf{x}}(\mathbf{u})=
	\frac{
		\sum_{j=1}^{C}
		\exp\left(
		-\frac{D_\Omega(\mathbf{u},\mathbf{c}_j)}
		{2\sigma^2d}
		\right)\mathbf{c}_j
	}{
		\sum_{j=1}^{C}
		\exp\left(
		-\frac{D_\Omega(\mathbf{u},\mathbf{c}_j)}
		{2\sigma^2d}
		\right)
	},
\end{equation}
where $C$ denotes the number of allocated centers
and $\sigma\sqrt{d}$ is the effective Gaussian
bandwidth.
Both $\sigma$ and $\nu$ are selected by
hyperparameter search.

\textit{Local radial basis function memory (Local RBF).}
Instead of maintaining a single RBF memory over the
entire input space, we partition the input vector
$\mathbf{x}\in\mathbb{R}^{d}$ into $M$ non-overlapping
blocks of equal dimension $p=d/M$:
\begin{equation}
	\mathbf{x}=
	\left[
	\mathbf{x}^{(1)};
	\ldots;
	\mathbf{x}^{(M)}
	\right],
	\qquad
	\mathbf{x}^{(m)}\in\mathbb{R}^{p}.
\end{equation}
Each block is processed by an independent RBF memory,
with the total storage budget distributed equally
among the $M$ memories.
Each local memory maintains its own set of centers,
using an allocation threshold of $\nu^2\sigma^2p$
and an effective Gaussian bandwidth of $\sigma\sqrt{p}$.
Center allocation, adaptation, and retrieval follow
the preceding RBF formulation and are performed
independently within each block.
The reconstructed input is obtained by concatenating
the local reconstructions:
\begin{equation}
	\hat{\mathbf{x}}(\mathbf{u})=
	\left[
	\hat{\mathbf{x}}^{(1)}(\mathbf{u}^{(1)});
	\ldots;
	\hat{\mathbf{x}}^{(M)}(\mathbf{u}^{(M)})
	\right].
\end{equation}

Both $\sigma$ and $\nu$ are selected by
hyperparameter search.

\textit{Modern Hopfield network (Hopfield).}
We adapt the modern Hopfield network
\citep{ramsauer2021hopfield} to sequential associative
memory under a fixed storage budget, retaining observations
through reservoir sampling \citep{vitter1985random}.
Let $\{\mathbf{x}_j\}_{j=1}^{C}$ denote the stored
observations. Starting from $\mathbf{z}^{(0)}=\mathbf{u}$,
where $\mathbf{u}$ is the corrupted input, we compute
\begin{equation}
	a_j^{(t)}=
	\frac{
		\exp(\mathbf{x}_j^\top\mathbf{z}^{(t)}/(\sigma^2d))
	}{
		\sum_{\ell=1}^{C}
		\exp(\mathbf{x}_\ell^\top\mathbf{z}^{(t)}/(\sigma^2d))
	},
\end{equation}
and reconstruct the state as
\begin{equation}
	\widetilde{\mathbf{z}}^{(t+1)}
	=\sum_{j=1}^{C}a_j^{(t)}\mathbf{x}_j.
\end{equation}
To retain information from the observed coordinates
while allowing for denoising, we combine the Hopfield
reconstruction with the corrupted input through
a soft fidelity update:
\begin{equation}
	z_i^{(t+1)}=
	\begin{cases}
		(\widetilde{z}_i^{(t+1)}+\gamma u_i)/(1+\gamma),
		& i\in\Omega,\\
		\widetilde{z}_i^{(t+1)},
		& i\notin\Omega,
	\end{cases}
\end{equation}
with $\gamma=1.2$.
The reconstruction is given by
$\hat{\mathbf{x}}(\mathbf{u})=\mathbf{z}^{(T)}$.
The similarity scale $\sigma$ and the number of
retrieval iterations $T$ are tuned.

\textit{Local modern Hopfield network (Local Hopfield).}
Following the distributed organization of Local RBF,
we partition the input into $M$ non-overlapping blocks
of equal dimension $p=d/M$, assigning an equal share
of the storage budget to each block.
Previously encountered observations are retained
locally using reservoir sampling.
Each block is reconstructed independently using
the modern Hopfield retrieval rule, with attention
weights given by
\begin{equation}
	a_{mj}^{(t)}=
	\frac{
		\exp\left(
		(\mathbf{x}_j^{(m)})^\top
		\mathbf{z}_m^{(t)}/(\sigma^2p)
		\right)
	}{
		\sum_{\ell=1}^{C_m}
		\exp\left(
		(\mathbf{x}_\ell^{(m)})^\top
		\mathbf{z}_m^{(t)}/(\sigma^2p)
		\right)
	},
\end{equation}
where $C_m$ denotes the number of observations
stored in block $m$.
The intermediate reconstruction is
\begin{equation}
	\widetilde{\mathbf{z}}_m^{(t+1)}
	=\sum_{j=1}^{C_m}a_{mj}^{(t)}
	\mathbf{x}_j^{(m)}.
\end{equation}
The soft fidelity update is applied independently
within each block, using the corresponding observed
coordinates and $\gamma=1.2$.
After $T$ iterations, the local reconstructions
are concatenated:
\begin{equation}
	\hat{\mathbf{x}}(\mathbf{u})=
	\left[
	\mathbf{z}_1^{(T)};
	\ldots;
	\mathbf{z}_M^{(T)}
	\right].
\end{equation}
The similarity scale $\sigma$ and the number of
retrieval iterations $T$ are selected by
hyperparameter search.

\textit{Flexible kernel memory (FKM).}
We adapt the kernel associative memory of
\citet{nowicki2010flexible} for sequential
associative reconstruction under a fixed
storage budget.
Let $X=[\mathbf{x}_1,\ldots,\mathbf{x}_C]$
denote the matrix of stored observations.
We define the Gaussian kernel
\begin{equation}
	K(\mathbf{x},\mathbf{y})=
	\exp\left(
	-\frac{\|\mathbf{x}-\mathbf{y}\|_2^2}
	{2\sigma^2d}
	\right)
\end{equation}
and the corresponding Gram matrix
\begin{equation}
	G_{ij}=K(\mathbf{x}_i,\mathbf{x}_j).
\end{equation}
Observations are retained using reservoir sampling,
with the storage budget accounting for both the
stored observations and the regularized inverse
Gram matrix $(G+\lambda I)^{-1}$.
The inverse is recomputed using Cholesky factorization
before retrieval if the stored observations have changed
since the previous computation.
This computational cost is attributed to acquisition.

Starting from $\mathbf{z}^{(0)}=\mathbf{u}$,
we construct the kernel response vector
\begin{equation}
	\mathbf{k}(\mathbf{z}^{(t)})=
	\left[
	K(\mathbf{z}^{(t)},\mathbf{x}_1),
	\ldots,
	K(\mathbf{z}^{(t)},\mathbf{x}_C)
	\right]^\top.
\end{equation}
The intermediate reconstruction is obtained as
\begin{equation}
	\widetilde{\mathbf{z}}^{(t+1)}
	=X(G+\lambda I)^{-1}
	\mathbf{k}(\mathbf{z}^{(t)}),
\end{equation}
where $\lambda>0$ is a regularization parameter
introduced for numerical stability.
As in the modern Hopfield baseline, a soft fidelity
update is applied to the observed coordinates
after each retrieval iteration.
The final reconstruction is given by
$\hat{\mathbf{x}}(\mathbf{u})=\mathbf{z}^{(T)}$.
The kernel bandwidth $\sigma$ and the number
of retrieval iterations $T$ are selected by
hyperparameter search, while the regularization
parameter is fixed at $\lambda=10^{-3}$.

\textit{Denoising autoencoder (AE).}
We use a simple denoising autoencoder
\citep{vincent2008extracting} with a single fully
connected hidden layer, ReLU activation, and
a linear output layer:
\begin{equation}
	\hat{\mathbf{x}}(\mathbf{u})=
	W_2\operatorname{ReLU}(W_1\mathbf{u}+b_1)+b_2.
\end{equation}
The hidden dimension is determined by the storage
budget and is capped at $256$ units.
The network is trained online using stochastic
gradient descent without momentum, minimizing the
mean squared reconstruction error between the
network output and the original observation.
At each gradient update, the input is corrupted
with additive Gaussian noise of standard deviation
$0.2$, followed by random masking with probability
$0.25$.
Previously encountered observations are not stored.
The learning rate and the number of gradient updates
per observation are tuned.

\textit{Denoising autoencoder with experience replay
	(AE-Replay).}
We extend the denoising autoencoder with experience
replay \citep{rolnick2019experience}, reserving half
of the storage budget for a replay buffer maintained
by reservoir sampling.
For each incoming observation, a training batch is
formed from the current observation and up to $16$
previous observations sampled with replacement from
the buffer.
The same batch is used for all gradient updates,
with input corruption regenerated at each update.
The current observation is considered for insertion
into the buffer after training on the batch.
The learning rate and the number of gradient updates
per observation are tuned independently of the
standard autoencoder.

\subsection{Distributed Energy Neuron Architecture}
\label{app:distributed_architecture}
We extend the previously introduced Energy Neuron
architecture to distributed associative memory under
fixed storage constraints. Unlike the preceding
experiments, this setting requires the sequential
storage and reconstruction of high-dimensional,
potentially incomplete observations. Direct application
of the original formulation presents three challenges:
storing complete observations limits memory capacity,
missing coordinates distort similarity estimates,
and the accumulation of Gaussian components changes
the magnitude of the relaxation dynamics. To address
these limitations, we introduce distributed memory
organization, mask-aware similarity estimation, and
activation normalization, respectively. These
modifications are specific to the associative memory
setting and preserve the original mechanisms of
novelty-driven allocation, Hebbian plasticity,
and iterative state relaxation.

\textit{Distributed architecture.}
As in Local RBF, the input vector
$\mathbf{x}\in\mathbb{R}^{d}$ is divided into $M$
non-overlapping blocks of dimension $p=d/M$, each
processed by an independent Energy Neuron. The storage
budget is distributed equally among the neurons.
Omitting the neuron index for clarity, the local
energy landscape is defined as
\begin{equation}
    E(\mathbf{z}) =
    -\sum_{j=1}^{K}w_j\phi_j(\mathbf{z}),
    \label{eq:distributed_en_energy}
\end{equation}
where
\begin{equation}
    \phi_j(\mathbf{z}) =
    \exp\left(
        -\frac{\|\mathbf{z}-\mathbf{c}_j\|_2^2}
        {2\sigma^2p}
    \right).
\end{equation}
Here, $K$ denotes the number of allocated Gaussian
components, $\mathbf{c}_j$ their centers, and
$w_j>0$ their scalar strengths. The strengths are
initialized upon component allocation and subsequently
adapted through local Hebbian plasticity, rather than
backpropagation. In variants without Hebbian plasticity, the strengths
remain fixed at their initial values.
The Gaussian bandwidth is scaled by $\sqrt{p}$ to
account for the local dimensionality. The quadratic
confinement term is omitted to avoid introducing an
additional attraction towards the origin during
reconstruction. Learning and retrieval are performed
independently within each neuron, without
backpropagation, inter-neuron connections, or
experience replay. The reconstructed blocks are
concatenated to obtain the output vector. This
organization enables the reuse of local patterns,
although dependencies between blocks are not
explicitly represented.

\textit{Local memory formation.}
We retain the novelty-driven allocation and Hebbian
learning mechanisms introduced in
Section~\ref{sec:method}. The allocation criterion
is related to resource-allocating networks
\citep{platt1991resource}. A new well is allocated
at the incoming observation block $\mathbf{u}$ if
\begin{equation}
    \min_j\|\mathbf{u}-\mathbf{c}_j\|_2^2
    > \nu^2\sigma^2p,
    \label{eq:distributed_en_allocation}
\end{equation}
provided that an unused memory slot is available.
The first observation initializes the first well.
New wells have unit strength, and their centers
remain fixed after allocation. Well strengths
are updated according to
\begin{equation}
\begin{split}
    w_j \leftarrow \min\bigl\{10,\,
    w_j &+ \eta\phi_j(\mathbf{u})
    \bigl[\rho\phi_j(\mathbf{u})\\
    &+(1-\rho)\phi_j(\mathbf{z}_T)\bigr]\bigr\},
\end{split}
\label{eq:distributed_en_hebbian}
\end{equation}
where $\mathbf{z}_T$ is the relaxed internal state,
$\eta=0.035$ is the plasticity learning rate, and
$\rho=0.95$ is the Hebbian mixing coefficient.
During memory acquisition, all Hebbian variants
use unnormalized relaxation with full-dimensional
distances. Activation normalization and mask-aware
distances are applied only during retrieval in
the corresponding variants.
This update corresponds to the local plasticity rule
in Section~\ref{sec:method} with $\lambda=0$.
Weight decay is omitted to avoid explicit
time-dependent attenuation of previously acquired
memories, while clipping at $w_j=10$ prevents
unbounded accumulation of well strengths.
Once storage capacity is reached, allocation ceases,
while Hebbian plasticity continues.

\textit{Conditioning and mask-aware distances.}
Let $\mathbf{q}\in\mathbb{R}^{p}$ denote a corrupted
input block and $\mathbf{b}\in\{0,1\}^{p}$ its
observation mask, with $b_i=1$ for observed coordinates.
To prevent missing coordinates from constraining the
internal state towards their initialized values,
we modify the conditioned energy as
\begin{equation}
    E(\mathbf{z}\mid\mathbf{q},\mathbf{b})
    =
    E(\mathbf{z})
    +\frac{\gamma}{2}
    \|\mathbf{b}\odot(\mathbf{z}-\mathbf{q})\|_2^2,
    \label{eq:distributed_en_conditioned}
\end{equation}
where $\odot$ denotes element-wise multiplication.
This soft conditioning permits both reconstruction
of missing coordinates and correction of noise in
observed coordinates. In the raw-image experiment,
the observation mask identifies the available pixel
coordinates. In the embedding experiment, corruption
is applied in image space before feature extraction.
Since missing pixels do not correspond directly to
missing embedding coordinates, we set $b_i=1$ for
all embedding coordinates. Conditioning therefore
acts on the complete corrupted representation.

To prevent missing coordinates from distorting
Gaussian well activations, we introduce the
mask-aware squared distance
\begin{equation}
    D_j^{\mathrm{M}}(\mathbf{z},\mathbf{b})
    =
    \frac{p\sum_{i=1}^{p}b_i(z_i-c_{ji})^2}
    {\max(1,\sum_{i=1}^{p}b_i)},
    \label{eq:en_masked_distance}
\end{equation}
where the rescaling accounts for the number of
observed coordinates. The original distance is
$D_j^{\mathrm{U}}(\mathbf{z})=
\|\mathbf{z}-\mathbf{c}_j\|_2^2$.
For either distance definition, the well activation is
\begin{equation}
    a_j(\mathbf{z}) =
    w_j\exp\left(-\frac{D_j}{2\sigma^2p}\right).
    \label{eq:en_well_activation}
\end{equation}
Although mask-aware activations depend only on
observed coordinates, the resulting attractive
forces act on the complete internal state.

\textit{Normalized well activations.}
As the energy landscape develops through allocation
and Hebbian reinforcement, the total activation of
the wells may change substantially. To reduce its
influence on the magnitude of relaxation updates,
we introduce normalized activations,
\begin{equation}
    \widetilde{a}_j(\mathbf{z})
    =
    \frac{a_j(\mathbf{z})}
    {\sum_{l=1}^{K}a_l(\mathbf{z})}.
    \label{eq:en_normalized_activation}
\end{equation}
Normalization preserves the relative contributions
of individual wells while removing their common
activation scale. For unmasked distances, the
corresponding autonomous energy is
\begin{equation}
    E_{\mathrm{N}}(\mathbf{z})
    =
    -\log\left[
        \sum_{j=1}^{K}w_j\phi_j(\mathbf{z})
    \right].
    \label{eq:en_normalized_energy}
\end{equation}
For $S(\mathbf{z})=\sum_j w_j\phi_j(\mathbf{z})>0$,
the normalized energy satisfies
\begin{equation}
	\nabla E_{\mathrm{N}}(\mathbf{z})
	=
	\frac{1}{S(\mathbf{z})}\nabla E(\mathbf{z}).
\end{equation}
At any stationary point $\mathbf{z}^*$,
\begin{equation}
	\nabla^2 E_{\mathrm{N}}(\mathbf{z}^*)
	=
	\frac{\nabla^2 E(\mathbf{z}^*)}
	{S(\mathbf{z}^*)}.
\end{equation}
Thus, normalization preserves the stationary points
and their local curvature signatures while modifying
the gradient magnitude and finite-step relaxation
dynamics. This equivalence applies to the autonomous
energy with unmasked distances and does not
necessarily extend to the conditioned dynamics.
The normalized attraction is related to mean-shift
dynamics \citep{fukunaga1975estimation,comaniciu2002mean}
and kernel regression
\citep{nadaraya1964estimating,watson1964smooth}.
In contrast to conventional fixed-sample formulations,
the energy landscape is constructed sequentially
through novelty-driven allocation and local Hebbian
reinforcement, while retrieval is conditioned on
the observed input coordinates.

If an entire input block is masked, all mask-aware
distances are zero and the normalized activations
reduce to $\widetilde{a}_j=w_j/\sum_l w_l$.
The state consequently relaxes towards the
strength-weighted average of the stored centers.

\textit{Relaxation dynamics.}
The original and modified formulations are expressed
through a common relaxation direction,
\begin{equation}
\begin{split}
    \mathbf{g}_t
    ={}&
    \frac{1}{\sigma^2p}
    \sum_{j=1}^{K}A_j(\mathbf{z}_t)
    (\mathbf{z}_t-\mathbf{c}_j)\\
    &+\gamma\mathbf{b}\odot(\mathbf{z}_t-\mathbf{q}),
\end{split}
\label{eq:en_distributed_relaxation}
\end{equation}
where $A_j=a_j$ for unnormalized relaxation and
$A_j=\widetilde{a}_j$ for normalized relaxation.
Starting from $\mathbf{z}_0=\mathbf{q}$, the state
is updated as
\begin{equation}
    \mathbf{z}_{t+1}
    =
    \mathbf{z}_t
    -h\,\operatorname{clip}(\mathbf{g}_t,-5,5),
    \label{eq:en_distributed_update}
\end{equation}
where $h=0.1$ and clipping is applied element-wise.
The fidelity coefficient $\gamma$ controls the
strength of conditioning on the corrupted input.
We use $\gamma=1.2$ for the raw-image experiment
and $\gamma=0.3$ for the embedding experiment,
keeping this coefficient fixed across all Energy
Neuron variants within each setting.
The state after $T$ iterations is returned as
the reconstructed block.
Unlike the fixed-point iteration derived in
Appendix~\ref{app:multidimensional_neuron},
the present implementation uses clipped, fixed-step
relaxation. The earlier energy dissipation guarantee
does not directly extend to this implementation,
and monotonic energy dissipation is not guaranteed
for arbitrary configurations.

For unmasked distances, the relaxation direction
corresponds to the gradient of the respective
conditioned energy. The mask-aware variants are
not necessarily equivalent to gradient descent
on a scalar energy function, since well activations
depend only on observed coordinates while attractive
forces act on all coordinates. The masked dynamics
should therefore be understood as an extension of
the original energy relaxation mechanism rather than
exact gradient descent on a masked Gaussian energy.

\textit{Energy Neuron variants.}
We consider five variants to investigate the
contributions of mask-aware distances, normalization,
and Hebbian plasticity:

\begin{itemize}
    \item \textbf{EN}: unnormalized relaxation with
    full-dimensional distances and Hebbian plasticity.
    \item \textbf{EN-M}: EN with mask-aware distances.
    \item \textbf{EN-N}: EN with normalized activations.
    \item \textbf{EN-MN}: EN with mask-aware distances
    and normalized activations.
    \item \textbf{EN-MN-NoHebb}: EN-MN without Hebbian
    plasticity, retaining unit well strengths.
\end{itemize}

All variants share the same distributed architecture,
novelty-driven allocation mechanism, and storage
accounting. The reference EN retains the original
relaxation mechanism, allowing the proposed
modifications to be investigated separately and jointly.

In the embedding experiment, all representation
coordinates are treated as observed. Consequently,
the mask-aware distance in
Eq.~\eqref{eq:en_masked_distance} reduces to the
ordinary squared Euclidean distance,
\begin{equation}
	D_j^{\mathrm{M}}(\mathbf{z},\mathbf{1})
	=
	D_j^{\mathrm{U}}(\mathbf{z}).
\end{equation}
Under identical hyperparameters, EN and EN-M
are therefore equivalent, as are EN-N and EN-MN,
up to numerical precision. We retain all five
variants in the raw-image experiment, while the
embedding experiment distinguishes three effective
configurations: EN, EN-N, and EN-N-NoHebb.
The latter corresponds to EN-MN-NoHebb evaluated
with fully observed embedding coordinates.
\subsection{Experimental Protocol}
\label{app:distributed_protocol}

\textit{Datasets and preprocessing.}
We evaluate task-free continual associative memory
on Omniglot and CIFAR-100 using two complementary
representation spaces.

For Omniglot, we use a collection of 32,460 images.
Each image is resized to a spatial resolution of
$16\times16$ pixels and flattened into a vector
of dimension $d=256$.

For CIFAR-100, we use the training collection of
50,000 RGB images at their original spatial resolution
of $32\times32$ pixels. Images are resized to
$128\times128$ pixels before being processed by
a frozen ResNet-18 encoder \citep{he2016deep}
pretrained on ImageNet \citep{deng2009imagenet}.
We extract the native 512-dimensional representation
from the final global average pooling layer, without
dimensionality reduction or additional training
of the encoder.

In both settings, each representation is rescaled
to satisfy
\begin{equation}
	\|\mathbf{x}\|_2=\sqrt{d},
\end{equation}
where $d=256$ for Omniglot and $d=512$ for
CIFAR-100.

For each experimental seed, $N$ observations
are sampled without replacement and presented
sequentially without class labels or task boundaries.
Images used for hyperparameter selection are
excluded from the final evaluation streams.
All memory-based models operate under a fixed
persistent storage budget $B$.

\textit{Hyperparameter selection.}
Hyperparameters are selected independently for each
model and experimental setting using development
streams of 5,000 observations under a storage budget
of 256~KiB. Development images are excluded from
the final evaluation streams.

For each trainable memory model, we use a two-stage
grid search with 25 candidate configurations.
All configurations are first evaluated using one
development seed. The three best configurations
are then evaluated across three development seeds.
Selection is based on mean retrieval accuracy for
Omniglot and mean recovery rate for CIFAR-100,
averaged over all 30 corruption conditions,
with reconstruction MSE used to break ties.
At the final checkpoint, 500 observations are
evaluated.

For Energy Neuron variants, RBF, Local RBF,
Hopfield, Local Hopfield, and kNN, we consider
Gaussian widths
\[
\sigma\in\{0.05,0.1,0.2,0.3,0.6\}.
\]

For RBF and Local RBF, the novelty coefficient
is selected from
\[
\nu\in\{0.5,1,1.6666667,2.5,4\}.
\]
The same grid is used for Energy Neurons on
Omniglot, whereas for the CIFAR-100 embedding
experiment we consider
\[
\nu\in\{0.25,0.5,1,2,4\}.
\]

The fidelity coefficient of Energy Neurons is
fixed at $\gamma=1.2$ for Omniglot and
$\gamma=0.3$ for CIFAR-100.

For Hopfield, Local Hopfield, and FKM, we vary
the number of retrieval iterations
$T\in\{1,4,8,16,32\}$.
For FKM, the CIFAR-100 bandwidth grid is
\[
\sigma\in\{0.1,0.25,0.5,1,2\},
\]
while the Omniglot experiment uses the standard
bandwidth grid.

For AE and AE-Replay, we search over learning
rates $\{0.001,0.003,0.01,0.03,0.1\}$ and
numbers of optimization updates $\{1,2,4,8,16\}$.
For kNN, we vary the number of neighbors
$\{1,3,5,10,20\}$.

Identity and the running-mean baseline require
no hyperparameter selection.

The selected hyperparameters are reported in
Table~\ref{tab:memory_hyperparameters} and kept
fixed throughout subsequent experiments unless
explicitly varied.
\textit{Query corruption.}
Associative memory is evaluated by reconstructing
previously encountered observations from corrupted
queries. Corruption is applied in image space
in both experimental settings.

\textit{Omniglot.}
For an observation $\mathbf{x}$, the corrupted
query is constructed as
\begin{equation}
	\mathbf{q}
	=
	\mathbf{b}\odot
	(\mathbf{x}+\boldsymbol{\epsilon}),
	\label{eq:memory_query_corruption}
\end{equation}
where $\odot$ denotes element-wise multiplication,
\begin{equation}
	\boldsymbol{\epsilon}
	\sim
	\mathcal{N}(0,\sigma_{\mathrm{noise}}^2 I_d),
\end{equation}
and the binary mask coordinates are independently
sampled as
\begin{equation}
	b_j\sim
	\operatorname{Bernoulli}(1-r_{\mathrm{mask}}).
\end{equation}
The binary mask is retained for methods supporting
mask-aware retrieval.

We consider six Gaussian noise intensities,
\begin{equation}
	\sigma_{\mathrm{noise}}
	\in\{0,0.5,1,1.5,2,3\},
\end{equation}
and five masking probabilities,
\begin{equation}
	r_{\mathrm{mask}}
	\in\{0,0.5,0.75,0.9,0.95\},
\end{equation}
yielding 30 corruption conditions, including
uncorrupted observations, isolated noise and
masking, and their combinations.

\textit{CIFAR-100.}
For the embedding experiment, corruption is applied
to the original RGB image before resizing and
feature extraction.

Let $\mathbf{v}\in[0,1]^{3\times32\times32}$
denote the original image and $\phi$ the frozen
ResNet-18 encoder, including image resizing and
ImageNet input normalization.
The clean representation is given by
\begin{equation}
	\mathbf{x}
	=
	\sqrt{d}\,
	\frac{\phi(\mathbf{v})}
	{\|\phi(\mathbf{v})\|_2}.
\end{equation}

The corrupted image is constructed as
\begin{equation}
	\tilde{\mathbf{v}}
	=
	\mathbf{b}\odot
	\operatorname{clip}
	\left(
	\mathbf{v}
	+\sigma_{\mathrm{noise}}s_{\mathrm{pix}}
	\boldsymbol{\epsilon},
	0,1
	\right),
\end{equation}
where $\boldsymbol{\epsilon}$ contains independent
standard Gaussian samples and $s_{\mathrm{pix}}$
is the root mean square pixel intensity estimated
from 4,096 development images.

The binary mask is sampled independently for
each spatial location with masking probability
$r_{\mathrm{mask}}$ and shared across the three
RGB channels.

The corrupted query is then obtained as
\begin{equation}
	\mathbf{q}
	=
	\sqrt{d}\,
	\frac{\phi(\tilde{\mathbf{v}})}
	{\|\phi(\tilde{\mathbf{v}})\|_2}.
\end{equation}

Neither the original pixel mask nor the clean
representation is provided to the memory model
during retrieval. All embedding coordinates are
treated as observed.

Since the nonlinear encoder changes the relationship
between pixel corruption and representation error,
we calibrate corruption intensities independently
of the raw-image experiment.

Calibration is performed using the Identity
baseline on 200 queries from a development stream
of 5,000 observations. Nonzero noise and masking
levels are selected to span a range of recovery
rates, avoiding predominantly trivial or
unrecoverable queries.

The resulting Gaussian noise intensities are
\begin{equation}
	\sigma_{\mathrm{noise}}
	\in\{0,0.02,0.025,0.03,0.04,0.05\},
\end{equation}
and the masking probabilities are
\begin{equation}
	r_{\mathrm{mask}}
	\in\{0,0.001,0.0025,0.005,0.0075\}.
\end{equation}

Their Cartesian product defines 30 corruption
conditions. The corruption protocol is fixed
before memory-model hyperparameter selection
and final evaluation.

We conduct three complementary investigations
to examine associative retrieval, memory capacity,
computational efficiency, and the contributions
of individual architectural mechanisms.

\textit{Associative retrieval and robustness.}
All baselines and Energy Neuron variants are
compared under the reference configuration
\begin{equation}
	N=5000,\qquad
	B=256~\mathrm{KiB},
	\qquad M=16,\qquad T=8,
\end{equation}
where $M$ denotes the number of local memory
units for distributed models and $T$ denotes
the relaxation depth for Energy Neurons.
Performance is evaluated across all 30
corruption conditions.

\textit{Memory capacity and storage efficiency.}
To investigate retention under increasing
memory load, we vary the number of acquired
observations,
\begin{equation}
	N\in\{1000,2000,5000,10000\},
\end{equation}
while maintaining a fixed storage budget of
$B=256$~KiB.
Conversely, to examine the effect of available
memory resources, we vary
\begin{equation}
	B\in\{64,128,256,512\}~\mathrm{KiB},
\end{equation}
at fixed $N=5000$.
Both investigations retain the reference
partitioning and relaxation depth.
\textit{Mechanistic investigation.}
We compare EN, EN-M, EN-N, EN-MN, and
EN-MN-NoHebb to examine the contributions
of mask-aware distances, activation
normalization, and Hebbian plasticity.
In the embedding experiment, the equivalence
of EN and EN-M, and of EN-N and EN-MN,
allows us to focus on normalization and
Hebbian plasticity.

On both datasets, we additionally vary the number
of local memory units,
\[
M\in\{1,4,16,64\},
\]
for all five Energy Neuron variants, Local RBF,
and Local Hopfield, and the relaxation depth,
\[
T\in\{1,4,8,16,32\},
\]
for all five Energy Neuron variants and Local Hopfield.
These experiments examine how distributed
memory organization and iterative relaxation
affect retrieval and computational cost.

\textit{Storage accounting.}
We measure persistent storage in bytes, using
32-bit floating-point values for model parameters
and stored observations.

\textit{Energy Neurons, Local RBF, and Local Hopfield.}
The memory consists of $M$ local units of
dimension $p=d/M$. Each slot stores a center
and a weight, and each unit has a 64-bit
allocation counter. Given a storage budget $B$,
the maximum number of slots per unit and total
storage are
\begin{align}
	K_{\max}
	&=
	\left\lfloor
	\frac{B-8M}{4M(p+1)}
	\right\rfloor,\\
	B_{\mathrm{memory}}
	&=
	4MK_{\max}(p+1)+8M.
\end{align}

\begin{table}[t]
	\centering
	\caption{
		Selected hyperparameters for associative memory
		models on Omniglot (raw pixels) and CIFAR-100
		(pretrained embeddings).
		Hyperparameters are selected independently
		for each experimental setting using development
		streams of $N=5000$ observations under a storage
		budget of $256$~KiB.
		Only parameters varied during hyperparameter
		selection are reported.
	}
	\label{tab:memory_hyperparameters}
	\scriptsize
	\setlength{\tabcolsep}{4pt}
	\begin{tabular}{llcc}
		\toprule
		Model & Parameters & Omniglot & CIFAR-100 \\
		& & (Pixels) & (Embeddings) \\
		\midrule
		kNN
		& $(\sigma,k)$
		& $(0.30,20)$ & $(0.10,1)$ \\
		
		RBF
		& $(\sigma,\nu)$
		& $(0.05,0.5)$ & $(0.05,1)$ \\
		
		Local RBF
		& $(\sigma,\nu)$
		& $(0.20,0.5)$ & $(0.10,1.6666667)$ \\
		
		Hopfield
		& $(\sigma,T)$
		& $(0.30,1)$ & $(0.20,1)$ \\
		
		Local Hopfield
		& $(\sigma,T)$
		& $(0.60,1)$ & $(0.60,1)$ \\
		
		FKM
		& $(\sigma,T)$
		& $(0.30,1)$ & $(2.00,16)$ \\
		
		AE
		& $(\eta_{\mathrm{AE}},U)$
		& $(0.01,16)$ & $(0.10,4)$ \\
		
		AE-Replay
		& $(\eta_{\mathrm{AE}},U)$
		& $(0.03,16)$ & $(0.10,8)$ \\
		
		\midrule
		
		EN
		& $(\sigma,\nu)$
		& $(0.10,1.6666667)$ & $(0.20,2)$ \\
		
		EN-M
		& $(\sigma,\nu)$
		& $(0.10,1)$ & $(0.20,2)$ \\
		
		EN-N
		& $(\sigma,\nu)$
		& $(0.60,1)$ & $(0.30,2)$ \\
		
		EN-MN
		& $(\sigma,\nu)$
		& $(0.30,1)$ & $(0.30,2)$ \\
		
		EN-MN-NoHebb
		& $(\sigma,\nu)$
		& $(0.30,0.5)$ & $(0.30,2)$ \\
		
		\bottomrule
	\end{tabular}
	
	\vspace{3pt}
	\begin{minipage}{0.98\columnwidth}
		\footnotesize
		\textit{Notes.}
		$\sigma$ denotes the similarity bandwidth,
		$\nu$ the novelty threshold, $k$ the number
		of nearest neighbors, $T$ the number of
		retrieval iterations, $\eta_{\mathrm{AE}}$
		the autoencoder learning rate, and $U$
		the number of gradient updates per observation.
		Identity and Running Mean have no tuned
		hyperparameters.
		The fidelity coefficient of Energy Neurons
		is fixed at $\gamma=1.2$ for Omniglot and
		$\gamma=0.3$ for CIFAR-100.
		In the embedding experiment, EN and EN-M
		are equivalent, as are EN-N and EN-MN,
		because all embedding coordinates are
		treated as observed.
	\end{minipage}
\end{table}
\textit{kNN, RBF, and Modern Hopfield.}
These models use global rather than local
memories. For the same slot representation,
their storage is obtained by setting $M=1$.

\textit{Flexible Kernel Memory (FKM).}
FKM stores $C$ observations, the inverse
regularized Gram matrix, and a 64-bit counter.
Its storage and maximum capacity are
\begin{align}
	B_{\mathrm{FKM}}
	&=4(Cd+C^2)+8,\\
	C_{\max}
	&=
	\left\lfloor
	\frac{\sqrt{d^2+B-8}-d}{2}
	\right\rfloor.
\end{align}

\textit{Autoencoder (AE).}
For an autoencoder with hidden dimension $H$,
storage consists of the encoder and decoder
weights and biases:
\begin{equation}
	B_{\mathrm{AE}}=4(2dH+H+d).
\end{equation}

\textit{AE-Replay.}
Half of the budget is reserved for the replay
buffer. Its capacity and total model storage are
\begin{align}
	K_{\mathrm{replay}}
	&=\left\lfloor\frac{B}{8d}\right\rfloor,\\
	B_{\mathrm{AE\text{-}Replay}}
	&=B_{\mathrm{AE}}+4dK_{\mathrm{replay}}.
\end{align}

\textit{Identity.}
The identity baseline does not store observations
or trainable parameters.

We count all allocated slots, including empty
ones, but exclude temporary tensors, evaluation
data, and framework overhead. The budget $B$
therefore limits persistent storage, not peak
memory usage.

For CIFAR-100, the frozen feature extractor
is shared across all methods and excluded
from the associative memory budget.
The budget therefore measures the additional
persistent storage required for continual
associative memory rather than the total
storage of the image-processing system.

\textit{Evaluation procedure.}
We evaluate memory performance at checkpoints
after
\begin{equation}
	n\in\{100,250,500,750,1000,2000,5000,10000\}
\end{equation}
observations, depending on the stream length.

For $n\leq500$, we evaluate all observations
seen so far. For $n>500$, we evaluate the first
250 observations and 250 randomly selected
later observations.

Each selected observation is evaluated under
all 30 corruption conditions.
For each observation and corruption condition,
the same corrupted query is reused at successive
evaluation checkpoints. For Omniglot, the evaluation gallery contains
all observations seen up to the current
checkpoint and is accessible only during
evaluation.

For CIFAR-100, no evaluation gallery is used.
The reconstructed representation is compared
directly with the corresponding clean embedding.
The clean target is available only for metric
computation and is not provided to the memory
model during retrieval.
\textit{Evaluation metrics.}
We evaluate associative memory using a measure
of successful retrieval or recovery, mean squared
reconstruction error (MSE), and forgetting.

For Omniglot, successful retrieval is defined
through instance identification in an evaluation
gallery. For CIFAR-100, successful recovery is
defined directly through reconstruction fidelity
in the embedding space.

These metrics characterize complementary aspects
of associative memory and are not directly
comparable across the two experimental settings.

\textit{Instance retrieval accuracy (Omniglot).}
Retrieval is considered successful if the
original observation is the nearest neighbor
of the reconstructed query in the evaluation
gallery:
\begin{equation}
	\hat{i}
	=
	\arg\min_{1\leq j\leq n}
	\|\hat{\mathbf{x}}_i-\mathbf{x}_j\|_2^2.
\end{equation}
Let $\mathcal{Q}_n$ denote the set of observation
indices evaluated after $n$ observations, and
let $\hat{\mathbf{x}}_i$ denote the reconstruction
obtained from the corrupted query of observation $i$.

Retrieval accuracy is defined as
\begin{equation}
	A_n
	=
	\frac{1}{|\mathcal{Q}_n|}
	\sum_{i\in\mathcal{Q}_n}
	\mathbb{I}[\hat{i}=i].
\end{equation}

\textit{Gallery-free recovery rate (CIFAR-100).}
In the absence of an evaluation gallery,
we define successful recovery using the
reconstruction error of the individual
representation,
\begin{equation}
	e_i(n)
	=
	\frac{1}{d}
	\|\hat{\mathbf{x}}_i-\mathbf{x}_i\|_2^2.
\end{equation}

A representation is considered successfully
recovered if its reconstruction error does not
exceed a fixed threshold $\tau=0.1$.
The recovery rate is defined as
\begin{equation}
	R_n
	=
	\frac{1}{|\mathcal{Q}_n|}
	\sum_{i\in\mathcal{Q}_n}
	\mathbb{I}[e_i(n)\leq\tau].
	\label{eq:gallery_free_recovery}
\end{equation}

The threshold is fixed before corruption
calibration and hyperparameter selection
and is shared across all models.

Unlike gallery-based retrieval, this metric
does not require access to other previously
encountered observations during evaluation.
The Identity baseline measures the extent
to which the original representation remains
recoverable from the corrupted input without
associative reconstruction.

\textit{Reconstruction error.}
Reconstruction fidelity is measured using
the mean squared error per input coordinate:
\begin{equation}
	\mathrm{MSE}_n
	=
	\frac{1}{d|\mathcal{Q}_n|}
	\sum_{i\in\mathcal{Q}_n}
	\|\hat{\mathbf{x}}_i-\mathbf{x}_i\|_2^2.
\end{equation}
Low reconstruction error does not necessarily
imply successful instance retrieval, since
a reconstruction may be close to the original
observation while remaining closer to another
observation in the gallery.

\textit{Forgetting.}
Let $a_i(n)\in\{0,1\}$ indicate successful
retrieval of observation $i$ at checkpoint $n$,
and let $\mathcal{H}_i(n)$ denote the set of
preceding checkpoints at which this observation
was evaluated.
Forgetting is defined as
\begin{equation}
	F_n
	=
	\frac{1}{|\mathcal{R}_n|}
	\sum_{i\in\mathcal{R}_n}
	\max\left(
	0,
	\max_{s\in\mathcal{H}_i(n)}
	a_i(s)-a_i(n)
	\right),
\end{equation}
where $\mathcal{R}_n\subseteq\mathcal{Q}_n$
contains observations evaluated at least once
before checkpoint $n$.
Forgetting is set to zero when
$\mathcal{R}_n$ is empty.
This metric measures the loss of previously
successful retrievals or recoveries.
It should be interpreted alongside retrieval
or recovery rates, since low forgetting may
reflect poor initial performance.

For Omniglot, retrieval becomes more difficult
as the evaluation gallery grows, even for
models without adaptive memory.

For CIFAR-100, the recovery criterion does not
depend on the number of observations in the
stream. With fixed corrupted queries and clean
targets, forgetting reflects changes in the
reconstructions produced by the memory system.
\textit{Computational efficiency.}
Computational cost is measured using mean
acquisition time per observation and mean
evaluation time per query.

Acquisition time characterizes the cost of
online memory adaptation.
Evaluation time is measured at the final
checkpoint across all corruption conditions.

For Omniglot, evaluation includes associative
reconstruction, gallery matching, and metric
computation. For CIFAR-100, evaluation includes
associative reconstruction and direct
reconstruction-error computation.

Clean and corrupted CIFAR-100 embeddings are
computed in advance using the shared frozen
encoder. Feature extraction is excluded from
the reported associative memory timings.

All computational measurements are performed
on a CPU using four computational threads
and an evaluation batch size of 16.
\begin{table}[h]
	\centering
	\caption{
		Associative memory performance under fixed storage
		constraints ($N=5000$, $B=256$~KiB).
		Results are averaged over 30 corruption conditions
		within each seed and reported as mean $\pm$ standard
		deviation across five seeds.
		Acc. denotes Omniglot instance retrieval accuracy,
		Rec. denotes CIFAR-100 gallery-free recovery rate,
		MSE denotes mean squared reconstruction error per
		coordinate, and F. denotes forgetting.
		Accuracy, recovery, and forgetting are expressed
		as percentages.
		Both datasets use independently selected
		hyperparameters.
		Running Mean was evaluated only on CIFAR-100.
		The best and second-best means for retrieval,
		recovery, and MSE, ranked before rounding,
		are indicated in bold and underlined, respectively.
		Equivalent embedding configurations are treated
		as tied.
		Forgetting is not ranked because low forgetting
		does not necessarily imply successful memory
		acquisition.
	}
	\label{tab:reference_memory}
	\scriptsize
	\setlength{\tabcolsep}{2.5pt}
	\renewcommand{\arraystretch}{1.15}
	
	\begin{tabular}{lcccccc}
		\toprule
		& \multicolumn{3}{c}{Omniglot}
		& \multicolumn{3}{c}{CIFAR-100 embeddings} \\
		
		\cmidrule(lr){2-4}
		\cmidrule(lr){5-7}
		
		Model
		& Acc. $\uparrow$ & MSE $\downarrow$ & F. $\downarrow$
		& Rec. $\uparrow$ & MSE $\downarrow$ & F. $\downarrow$ \\
		\midrule
		
		Identity
		& $35.501\pm0.198$ & $1.662\pm0.004$ & $16.526\pm0.766$
		& $33.733\pm0.542$ & $0.214\pm0.004$ & $0.000\pm0.000$ \\
		
		Running Mean
		& -- & -- & --
		& $0.000\pm0.000$ & $0.535\pm0.002$ & $0.000\pm0.000$ \\
		
		kNN
		& $5.860\pm0.514$ & $\mathbf{0.528\pm0.003}$ & $56.078\pm1.563$
		& $3.184\pm1.111$ & $0.667\pm0.011$ & $59.806\pm0.892$ \\
		
		RBF
		& $30.372\pm0.224$ & $\underline{0.574\pm0.005}$ & $8.718\pm0.539$
		& $19.229\pm0.836$ & $0.349\pm0.003$ & $10.408\pm1.637$ \\
		
		Local RBF
		& $32.384\pm0.502$ & $0.692\pm0.007$ & $12.895\pm0.566$
		& $11.233\pm0.374$ & $0.300\pm0.001$ & $13.377\pm0.467$ \\
		
		Hopfield
		& $27.691\pm0.711$ & $0.732\pm0.003$ & $14.958\pm1.405$
		& $17.635\pm0.513$ & $0.192\pm0.002$ & $38.515\pm0.965$ \\
		
		Local Hopfield
		& $26.956\pm0.804$ & $0.812\pm0.007$ & $14.302\pm1.610$
		& $8.663\pm0.485$ & $0.205\pm0.002$ & $4.393\pm0.293$ \\
		
		FKM
		& $36.365\pm0.228$ & $0.928\pm0.002$ & $15.185\pm0.655$
		& $27.453\pm0.443$ & $0.194\pm0.003$ & $15.428\pm0.758$ \\
		
		AE
		& $28.855\pm0.471$ & $0.727\pm0.007$ & $7.934\pm0.695$
		& $0.000\pm0.000$ & $0.448\pm0.012$ & $0.000\pm0.000$ \\
		
		AE-Replay
		& $25.863\pm0.881$ & $0.735\pm0.004$ & $15.438\pm1.005$
		& $0.000\pm0.000$ & $0.474\pm0.004$ & $0.000\pm0.000$ \\
		
		\midrule
		
		EN
		& $35.495\pm0.198$ & $1.662\pm0.007$ & $17.095\pm0.807$
		& $36.005\pm0.692$ & $0.207\pm0.004$ & $0.023\pm0.027$ \\
		
		EN-M
		& $35.740\pm0.141$ & $1.572\pm0.003$ & $13.626\pm0.865$
		& $36.005\pm0.692$ & $0.207\pm0.004$ & $0.023\pm0.027$ \\
		
		EN-N
		& $36.504\pm0.185$ & $1.460\pm0.003$ & $16.154\pm0.812$
		& $\underline{37.101\pm0.682}$
		& $\underline{0.183\pm0.003}$
		& $0.470\pm0.080$ \\
		
		EN-MN
		& $\underline{40.183\pm0.318}$
		& $1.071\pm0.003$ & $14.109\pm0.696$
		& $\underline{37.101\pm0.682}$
		& $\underline{0.183\pm0.003}$
		& $0.470\pm0.080$ \\
		
		EN-MN-NoHebb
		& $\mathbf{40.379\pm0.318}$
		& $1.068\pm0.003$ & $13.718\pm0.727$
		& $\mathbf{37.164\pm0.657}$
		& $\mathbf{0.183\pm0.003}$
		& $0.361\pm0.089$ \\
		
		\bottomrule
	\end{tabular}
\end{table}
Persistent storage and computational timings
are reported separately to distinguish
memory efficiency from computational
efficiency.

\textit{Statistical reporting.}
All experiments are repeated over five
independent random seeds,
$s\in\{0,1,2,3,4\}$, controlling observation
sampling, presentation order, and query
corruption.
For each seed and experimental configuration,
identical observation sequences and corruption
realizations are used across models.

All evaluation metrics are computed separately
for each corruption condition.
Unless otherwise specified, we first average
each metric across the 30 corruption conditions
within each seed and subsequently report
the mean and standard deviation across
the five seeds.
Instance retrieval accuracy, gallery-free
recovery rate, and forgetting are reported
as percentages.

\begin{table*}[t]
	\centering
	\caption{
		Persistent storage and computational costs
		at $N=5000$ and $B=256$~KiB.
		Both datasets use independently tuned
		hyperparameters.
		Update time is reported per acquired observation,
		while evaluation time is reported per query across
		all 30 corruption conditions at the final checkpoint.
		Evaluation includes reconstruction and metric
		computation, with gallery matching only for Omniglot.
		CIFAR-100 uses precomputed embeddings;
		feature extraction time and frozen encoder storage
		are excluded.
		Computational timings are reported as mean
		$\pm$ standard deviation across five seeds.
		Persistent storage is identical across seeds
		for each configuration.
		Identity has no persistent associative storage.
		Running Mean was evaluated only on CIFAR-100.
	}
	\label{tab:memory_efficiency}
	\scriptsize
	\setlength{\tabcolsep}{6pt}
	\renewcommand{\arraystretch}{1.15}
	
	\begin{tabular}{lcccccc}
		\toprule
		& \multicolumn{3}{c}{Omniglot}
		& \multicolumn{3}{c}{CIFAR-100 embeddings} \\
		\cmidrule(lr){2-4}
		\cmidrule(lr){5-7}
		
		Model
		& Storage & Update & Eval.
		& Storage & Update & Eval. \\
		& (KiB) & (ms) & (ms)
		& (KiB) & (ms) & (ms) \\
		\midrule
		
		Identity
		& $0.000$
		& $0.001\pm0.000$ & $0.054\pm0.009$
		& $0.000$
		& $0.000\pm0.000$ & $0.001\pm0.001$ \\
		
		Running Mean
		& -- & -- & --
		& $2.008$
		& $0.007\pm0.001$ & $0.001\pm0.000$ \\
		
		kNN
		& $255.000$
		& $0.006\pm0.000$ & $0.081\pm0.008$
		& $254.504$
		& $0.005\pm0.001$ & $0.014\pm0.001$ \\
		
		RBF
		& $255.000$
		& $0.141\pm0.010$ & $0.066\pm0.005$
		& $254.504$
		& $0.115\pm0.004$ & $0.013\pm0.001$ \\
		
		Local RBF
		& $255.125$
		& $0.339\pm0.017$ & $0.104\pm0.011$
		& $255.875$
		& $0.288\pm0.004$ & $0.020\pm0.002$ \\
		
		Hopfield
		& $255.000$
		& $0.006\pm0.000$ & $0.078\pm0.016$
		& $254.504$
		& $0.004\pm0.000$ & $0.007\pm0.000$ \\
		
		Local Hopfield
		& $255.125$
		& $0.038\pm0.002$ & $0.110\pm0.023$
		& $255.875$
		& $0.028\pm0.000$ & $0.012\pm0.001$ \\
		
		FKM
		& $255.523$
		& $0.007\pm0.002$ & $0.081\pm0.013$
		& $255.898$
		& $0.012\pm0.001$ & $0.052\pm0.003$ \\
		
		AE
		& $255.496$
		& $2.253\pm0.168$ & $0.064\pm0.005$
		& $254.246$
		& $0.526\pm0.020$ & $0.003\pm0.000$ \\
		
		AE-Replay
		& $255.246$
		& $3.474\pm0.082$ & $0.060\pm0.008$
		& $254.121$
		& $2.057\pm0.097$ & $0.002\pm0.000$ \\
		
		\midrule
		
		EN
		& $255.125$
		& $2.438\pm0.146$ & $0.382\pm0.022$
		& $255.875$
		& $1.474\pm0.030$ & $0.134\pm0.011$ \\
		
		EN-M
		& $255.125$
		& $2.502\pm0.145$ & $0.482\pm0.070$
		& $255.875$
		& $1.440\pm0.027$ & $0.152\pm0.007$ \\
		
		EN-N
		& $255.125$
		& $2.936\pm0.365$ & $0.575\pm0.152$
		& $255.875$
		& $1.488\pm0.100$ & $0.155\pm0.010$ \\
		
		EN-MN
		& $255.125$
		& $2.646\pm0.161$ & $0.612\pm0.099$
		& $255.875$
		& $1.496\pm0.047$ & $0.172\pm0.011$ \\
		
		EN-MN-NoHebb
		& $255.125$
		& $0.298\pm0.042$ & $0.499\pm0.017$
		& $255.875$
		& $0.199\pm0.014$ & $0.165\pm0.008$ \\
		
		\bottomrule
	\end{tabular}
\end{table*}

\begin{figure*}[!t]
	\centering
	
	\includegraphics[width=\textwidth]{
		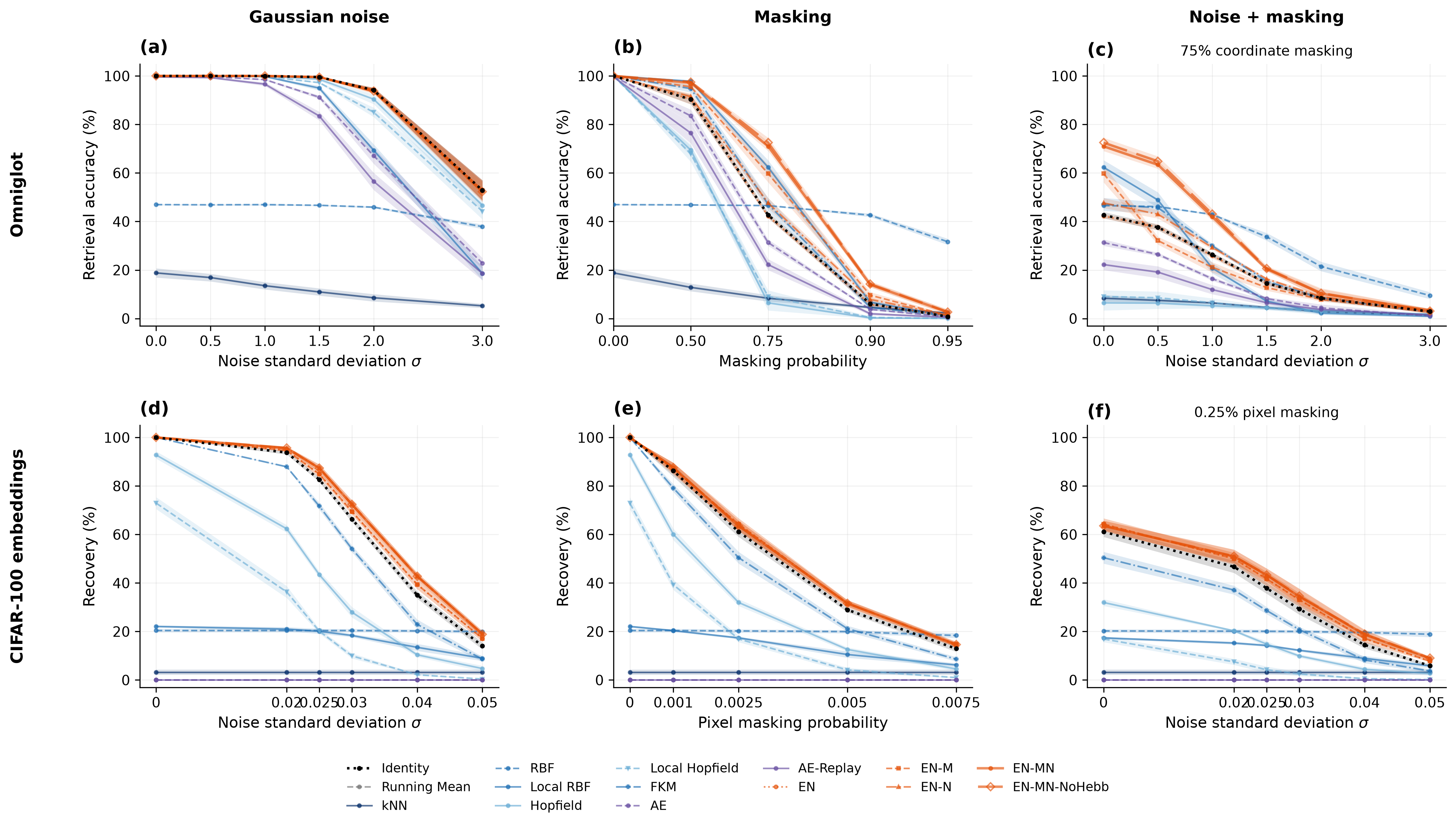
	}
	\caption{
		Associative memory robustness under fixed storage
		constraints ($N=5000$, $B=256$~KiB).
		The upper row (a--c) shows Omniglot instance
		retrieval accuracy, while the lower row (d--f)
		shows gallery-free recovery of CIFAR-100 embeddings.
		Panels (a,d) show additive Gaussian noise,
		(b,e) masking, and (c,f) combined noise and masking.
		Corruptions are applied directly to the image
		vectors for Omniglot and to the input images
		before feature extraction for CIFAR-100.
		Combined corruption uses $75\%$ coordinate masking
		for Omniglot and $0.25\%$ spatial pixel masking
		for CIFAR-100.
		The Omniglot masking axis uses
		$-\log_{10}(1-r_{\mathrm{mask}})$,
		with tick labels showing the original masking
		probabilities, while the CIFAR-100 masking axis
		is linear.
		Curves represent means across five seeds,
		with shaded regions indicating one standard
		deviation.
	}
	\label{fig:reference_robustness}
\end{figure*}

\subsection{Associative Retrieval and Robustness}
\label{app:distributed_robustness}

Normalized Energy Neurons achieve the highest mean
retrieval accuracy on Omniglot and recovery rate
on CIFAR-100 among the evaluated methods at the
reference storage budget
(Table~\ref{tab:reference_memory}).

On Omniglot, EN-MN and EN-MN-NoHebb outperform
FKM by $3.81$ and $4.01$ percentage points (pp),
respectively. Several conventional associative
memories nevertheless achieve lower reconstruction
errors. This reflects a common distinction between
reconstruction fidelity and retrieval performance:
lower pixel-wise errors do not necessarily imply
more accurate instance retrieval.

On CIFAR-100, EN-MN and EN-MN-NoHebb achieve
gallery-free recovery rates of $37.10\%$ and
$37.16\%$, respectively, compared with $33.73\%$
for Identity and $27.45\%$ for FKM.
EN-MN-NoHebb improves recovery over Identity
by $3.43$~pp and over FKM by $9.71$~pp.
Normalized Energy Neurons also achieve the
lowest mean reconstruction errors among the
evaluated models.

The robustness experiments reveal different
performance profiles across corruption types
(Fig.~\ref{fig:reference_robustness}).
On Omniglot, normalized Energy Neurons remain
competitive across Gaussian noise levels and
benefit from mask-aware reconstruction.
Their advantage is not uniform across all
corruption conditions, with conventional
associative memories remaining competitive
under severe corruption. Identity is a particularly strong control on Omniglot,
where gallery matching can identify corrupted inputs
without associative reconstruction.
On CIFAR-100, improvements over Identity demonstrate
recovery beyond that achieved by the corrupted
representation alone.

On CIFAR-100, normalized Energy Neurons maintain
competitive recovery under additive Gaussian
noise and improve upon Identity across several
masking and combined corruption conditions.
These improvements are obtained without access
to the original pixel mask or an external
gallery of clean representations.

The Identity baseline plays different roles
in the two evaluation protocols.
In gallery-based retrieval, the corrupted
observation is matched against previously
encountered clean observations.
Under unmasked isotropic additive Gaussian noise,
Euclidean gallery matching of the corrupted input
implements maximum-likelihood instance retrieval.

In gallery-free recovery, Identity instead
measures the extent to which the corrupted
representation already satisfies the recovery
criterion.
Improvements over Identity therefore indicate
that associative reconstruction can improve
recovery beyond that achieved by the corrupted
representation alone.

The similar performance of EN-MN and
EN-MN-NoHebb suggests that continued Hebbian
reinforcement offers little additional benefit
under the evaluated conditions.

Overall, distributed Energy Neurons can acquire
and retrieve memories in both pixel and pretrained
representation spaces. In the latter, they achieve
higher recovery rates and lower reconstruction
errors than the evaluated baselines without
relying on an external retrieval gallery.

\subsection{Memory Capacity and Computational Efficiency}
\label{app:distributed_efficiency}

\begin{figure*}[!t]
	\centering
	
	\includegraphics[width=\textwidth]{
		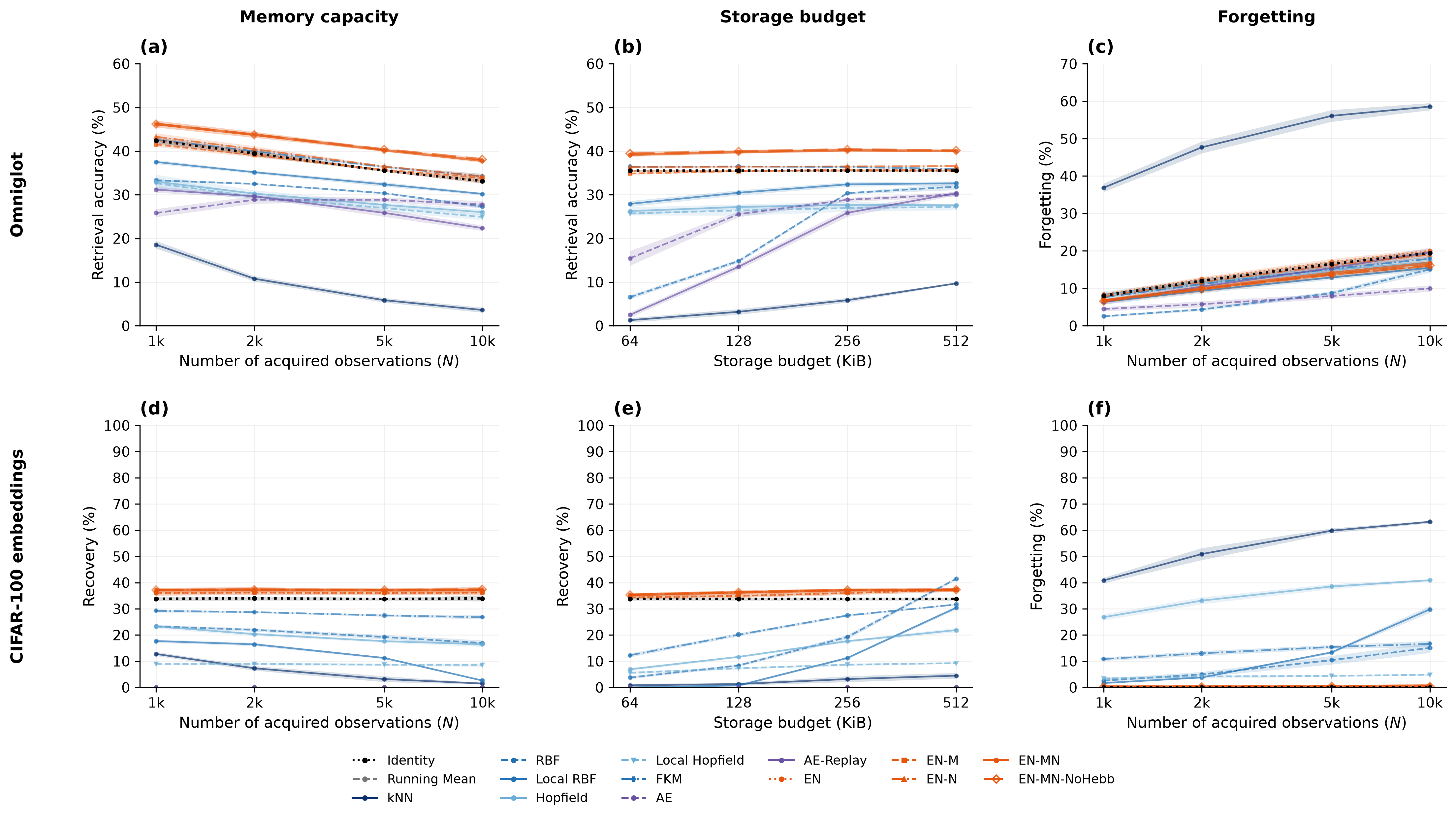
	}
	\caption{
		Memory capacity and storage efficiency on
		Omniglot (a--c) and CIFAR-100 embeddings (d--f).
		Panels (a,d) show performance as a function
		of the number of acquired observations $N$,
		(b,e) as a function of the storage budget $B$,
		and (c,f) forgetting as a function of $N$.
		Performance is measured by instance retrieval
		accuracy for Omniglot and gallery-free recovery
		rate for CIFAR-100.
		Results are averaged over 30 corruption conditions
		within each seed.
		Unless varied, $N=5000$, $B=256$~KiB,
		$M=16$, and $T=8$ for Energy Neurons.
		Curves represent means across five seeds,
		with shaded regions indicating one standard
		deviation.
	}
	\label{fig:capacity_memory}
\end{figure*}

Under a fixed storage budget of $256$~KiB,
EN-MN and EN-MN-NoHebb remain competitive as
the number of acquired observations increases
from $1000$ to $10000$
(Fig.~\ref{fig:capacity_memory}a,d).

On Omniglot, retrieval accuracy gradually
decreases with increasing memory load.
Nevertheless, both variants maintain an
advantage over conventional associative
memory baselines across the evaluated
stream lengths.

On CIFAR-100, the recovery rates of normalized
Energy Neurons remain relatively stable as
the number of acquired observations increases.
This suggests that the distributed energy
landscapes can retain useful reconstruction
capabilities even when the number of acquired
observations substantially exceeds the number
of available memory components.

The two datasets also exhibit different
forgetting profiles
(Fig.~\ref{fig:capacity_memory}c,f).
On Omniglot, forgetting generally increases
with memory load, without a consistent
advantage for Energy Neurons over all
conventional baselines.
On CIFAR-100, Energy Neurons exhibit
substantially lower forgetting than most
memory-based baselines while maintaining
competitive recovery rates. Low forgetting alone does not establish
successful memory retention.
Identity and models with poor initial
recovery can also exhibit little or no
measured forgetting.
Forgetting must therefore be interpreted
jointly with retrieval or recovery performance.

Energy Neurons exhibit relatively small
performance changes across an eightfold
increase in the persistent storage budget,
from $64$ to $512$~KiB
(Fig.~\ref{fig:capacity_memory}b,e).
In contrast, several conventional associative
memories benefit substantially from additional
storage. This suggests that the effective capacity of
Energy Neurons may depend more on component
allocation and attractor formation than on
storage alone. Further investigation is needed
to understand the mechanisms underlying this
behavior.

On Omniglot, EN-MN and EN-MN-NoHebb outperform
Identity even at the smallest evaluated
storage budget.
On CIFAR-100, EN-MN-NoHebb achieves a recovery
rate of $35.32\%$ at $64$~KiB, compared with
$37.30\%$ at $512$~KiB.
At $64$~KiB, its recovery rate exceeds that
of FKM at $512$~KiB ($31.65\%$).
However, RBF achieves the highest mean
recovery rate at $512$~KiB ($41.43\%$),
indicating that the relative advantage of
Energy Neurons depends on the available
storage budget.

These results suggest that distributed energy
landscapes are particularly competitive under
tight storage constraints, rather than
uniformly superior across memory budgets.

The improved associative memory performance
comes at an increased computational cost
(Table~\ref{tab:memory_efficiency}).
Compared with our FKM implementation,
EN-MN requires substantially more acquisition
time on both datasets.
Its evaluation time is approximately $7.6$
times that of FKM on Omniglot and $3.3$
times that of FKM on CIFAR-100 embeddings.

Disabling Hebbian reinforcement reduces
acquisition time by factors of approximately
$8.9$ on Omniglot and $7.5$ on CIFAR-100
relative to EN-MN, while maintaining
comparable retrieval or recovery performance.

The acquisition cost of EN-MN-NoHebb is
comparable to that of Local RBF on Omniglot
and lower on CIFAR-100 embeddings.
Iterative relaxation nevertheless remains
more computationally demanding during
evaluation.

Under the reference configuration, mean
evaluation time remains below $0.7$~ms per
query on Omniglot and $0.2$~ms per query
on CIFAR-100 embeddings for all Energy
Neuron variants.
The latter measurements exclude frozen
encoder inference and therefore characterize
associative memory computation rather than
end-to-end image processing.

Overall, distributed Energy Neurons provide
a favorable trade-off between persistent
storage and associative memory performance,
particularly at small memory budgets.
Further improving computational efficiency
remains an important direction for future work.

\subsection{Asymptotic Computational Complexity}
\label{app:distributed_complexity}
To complement the empirical timings reported
in Table~\ref{tab:memory_efficiency}, we examine
how the computational costs of Energy Neurons
scale with input dimensionality, memory size,
and relaxation depth.

Let $d$ denote the input dimensionality, $M$ the
number of Energy Neurons, and $K_i$ the number
of reserved Gaussian slots in neuron $i$.
For equally sized, disjoint input partitions,
each neuron operates in a subspace of
dimensionality $k=d/M$, with a total capacity of
$K=\sum_{i=1}^{M}K_i$ Gaussian slots.
Our implementation evaluates all reserved slots
and masks inactive components.
The computational complexity therefore depends
on the reserved capacity rather than solely on
the number of active Gaussian components.

Memory acquisition involves evaluating center
activations, detecting novelty, and updating
local memory parameters, whereas retrieval
requires evaluating the energy gradient over
$T$ relaxation steps.
Assuming dense center evaluation, acquisition
with Hebbian plasticity includes $T$ relaxation
steps per observation. The acquisition complexity,
retrieval complexity, and persistent storage
complexity are therefore
\begin{align}
	\mathcal{C}_{\mathrm{acq}}
	&= \mathcal{O}(TKd/M), \\
	\mathcal{C}_{\mathrm{ret}}
	&= \mathcal{O}(TKd/M), \\
	\mathcal{C}_{\mathrm{space}}
	&= \mathcal{O}(Kd/M).
\end{align}
Without Hebbian plasticity, acquisition requires
only novelty detection and component allocation,
reducing its complexity to $\mathcal{O}(Kd/M)$.

For an average number of reserved slots per neuron
$\bar{K}=K/M$, these expressions reduce to
$\mathcal{O}(T\bar{K}d)$,
$\mathcal{O}(T\bar{K}d)$, and
$\mathcal{O}(\bar{K}d)$, respectively.
The retrieval complexity describes associative
reconstruction independently of the evaluation
protocol.

For Omniglot, external gallery matching adds
$\mathcal{O}(Nd)$ operations per query for a
gallery of $N$ observations.

For CIFAR-100, gallery-free evaluation requires
only $\mathcal{O}(d)$ additional operations
to compute the reconstruction error and
determine successful recovery.
Consequently, evaluation does not introduce
an additional dependence on the number of
previously encountered observations.

Mask-aware dynamics and activation normalization
preserve the asymptotic complexity.
At fixed relaxation depth, Hebbian adaptation
increases the acquisition cost without changing
its asymptotic dependence on memory size and
representation dimensionality.
Thus, at fixed relaxation depth, differences
in execution time among Energy Neuron variants
reflect differences in the operations performed
rather than in asymptotic scaling.

Under a fixed persistent storage budget $B$,
assuming fixed-precision storage, the total number
of reserved center coordinates satisfies
$Kk=\mathcal{O}(B)$.
Consequently, dense relaxation has complexity
$\mathcal{O}(TB)$.
In the gallery-free setting, the total
per-query evaluation complexity is
$\mathcal{O}(TB+d)$, excluding feature extraction.
In the gallery-based setting, it is
$\mathcal{O}(TB+Nd)$.

Thus, under a fixed storage budget and relaxation
depth, the computational cost of associative
reconstruction does not grow with the number of
previously encountered observations.

\subsection{Mechanistic Investigation}
\label{app:distributed_mechanisms}

We investigate how mask-aware distances,
activation normalization, Hebbian plasticity,
memory partitioning, and relaxation depth
influence distributed associative memory.

\begin{figure*}[!t]
	\centering
	
	\includegraphics[width=\textwidth]{
		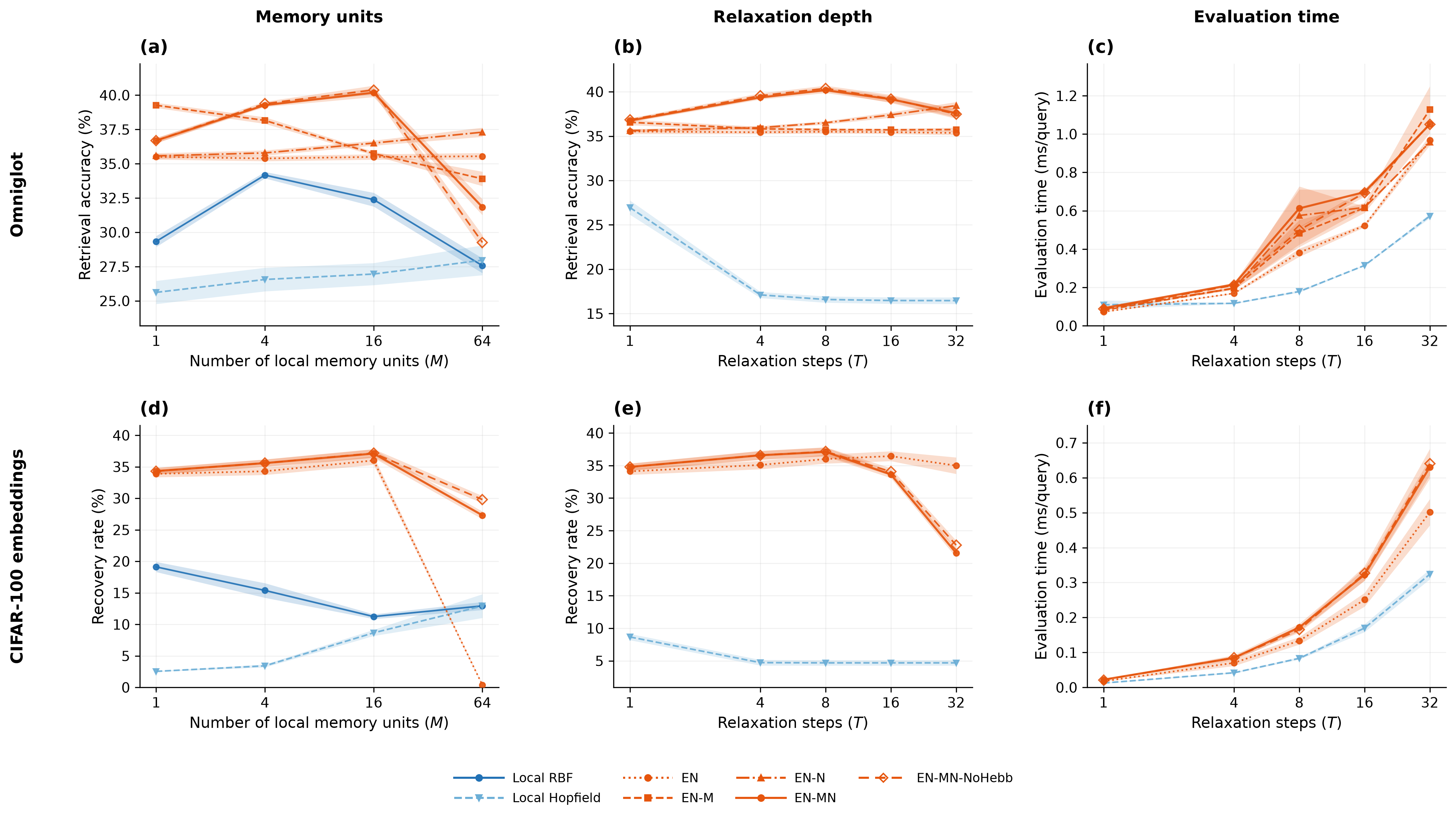
	}
	\caption{
		Effect of memory partitioning $M$ (a,d)
		and relaxation depth $T$ (b,e) on retrieval
		accuracy for Omniglot (top row) and
		gallery-free recovery rate for CIFAR-100
		embeddings (bottom row).
		Panels (c,f) show evaluation time as a
		function of relaxation depth.
		Unless varied, $N=5000$, $B=256$~KiB,
		$M=16$, and $T=8$.
		Curves represent means across five seeds,
		with shaded regions indicating one standard
		deviation.
	}
	\label{fig:mechanism_memory}
	
	\vspace{2em}
	
	\begin{minipage}{\textwidth}
		\centering
		
		\captionof{table}{
			Mechanistic comparison of Energy Neuron variants
			relative to EN on Omniglot and CIFAR-100
			($N=5000$, $B=256$~KiB, $M=16$, $T=8$).
			Mask, Norm., and Hebb indicate mask-aware distances,
			activation normalization, and Hebbian plasticity,
			respectively.
			$\Delta$Acc., $\Delta$Rec., and $\Delta$MSE
			denote changes in retrieval accuracy,
			recovery rate, and reconstruction error,
			respectively. Changes in accuracy and
			recovery are expressed in percentage points.
			Update and evaluation times are expressed as
			ratios relative to EN.
			Results are averaged across five seeds and
			30 corruption conditions.
			Variants use independently selected
			hyperparameters on both datasets.
			Bold indicates the best mean value in each column.
		}
		\label{tab:mechanism_memory}
		
		\vspace{0.5em}
		
		\scriptsize
		\setlength{\tabcolsep}{3.5pt}
		\renewcommand{\arraystretch}{1.15}
		
		\begin{tabular}{lccc|cccc|cccc}
			\toprule
			& & & &
			\multicolumn{4}{c|}{Omniglot} &
			\multicolumn{4}{c}{CIFAR-100 embeddings} \\
			
			\cmidrule(lr){5-8}
			\cmidrule(lr){9-12}
			
			Model & Mask & Norm. & Hebb
			& $\Delta$Acc. $\uparrow$
			& $\Delta$MSE $\downarrow$
			& Update $\downarrow$
			& Eval. $\downarrow$
			& $\Delta$Rec. $\uparrow$
			& $\Delta$MSE $\downarrow$
			& Update $\downarrow$
			& Eval. $\downarrow$ \\
			
			& & & &
			(pp) & & ($\times$) & ($\times$) &
			(pp) & & ($\times$) & ($\times$) \\
			
			\midrule
			
			EN
			& N & N & Y
			& $0.000$ & $0.000$
			& $1.000$ & $\mathbf{1.000}$
			& $0.000$ & $0.000$
			& $1.000$ & $\mathbf{1.000}$ \\
			
			\midrule
			
			EN-M
			& Y & N & Y
			& $+0.245$ & $-0.090$
			& $1.026$ & $1.263$
			& -- & -- & -- & -- \\
			
			EN-N
			& N & Y & Y
			& $+1.009$ & $-0.202$
			& $1.204$ & $1.507$
			& -- & -- & -- & -- \\
			
			EN-MN
			& Y & Y & Y
			& $+4.688$ & $-0.591$
			& $1.086$ & $1.605$
			& $+1.096$ & $-0.023$
			& $1.015$ & $1.285$ \\
			
			EN-MN-NoHebb
			& Y & Y & N
			& $\mathbf{+4.884}$ & $\mathbf{-0.594}$
			& $\mathbf{0.122}$ & $1.307$
			& $\mathbf{+1.159}$ & $-0.023$
			& $\mathbf{0.135}$ & $1.235$ \\
			
			\bottomrule
		\end{tabular}
	\end{minipage}
\end{figure*}

On Omniglot, introducing mask-aware distances
or activation normalization individually
improves retrieval accuracy over EN by
$0.25$ and $1.01$~pp, respectively.
Combining both modifications in EN-MN
increases the improvement to $4.69$~pp
(Table~\ref{tab:mechanism_memory}).
All modified variants also reduce mean
reconstruction error relative to EN.

For CIFAR-100 embeddings, mask-aware and
ordinary distances are equivalent because
all representation coordinates are observed.
Consequently, only three functionally
distinct Energy Neuron configurations
are considered in this comparison.

EN-MN improves gallery-free recovery over
EN by $1.10$~pp, while EN-MN-NoHebb
improves recovery by $1.16$~pp.
Both normalized variants also reduce
reconstruction error relative to EN.

Disabling Hebbian reinforcement maintains
comparable retrieval and recovery while
substantially reducing acquisition costs.
Relative to EN-MN, EN-MN-NoHebb reduces
acquisition time by factors of approximately
$8.9$ on Omniglot and $7.5$ on CIFAR-100
embeddings.
Since variants use independently selected
hyperparameters, these comparisons are
descriptive rather than controlled
single-factor ablations.

\paragraph{Memory partitioning.}
The effect of memory partitioning depends
on the organization of the local energy
landscapes
(Fig.~\ref{fig:mechanism_memory}a,d).
Among the evaluated configurations,
EN-MN and EN-MN-NoHebb achieve their highest
mean retrieval and recovery rates at $M=16$
on both datasets.

Partitioning allows local memory units to
represent observations within lower-dimensional
subspaces. Under a fixed storage budget,
it also changes the number of Gaussian
components available per unit.
However, excessive partitioning may limit
the ability to capture dependencies between
representation coordinates.

On CIFAR-100, increasing the number of
memory units from $16$ to $64$ reduces
the recovery rate of EN from approximately
$36\%$ to below $1\%$.
Normalized Energy Neurons are less sensitive
to this increase, retaining recovery rates
of approximately $27$--$30\%$ at $M=64$.

These results suggest that activation
normalization can partially compensate for
the limitations of excessive partitioning.
Overall, an intermediate number of local
memory units appears to offer a better
balance between local memory capacity
and the preservation of information across
representation coordinates.
Further investigation is needed to understand
the mechanisms underlying this trade-off.

\paragraph{Relaxation depth.}

Increasing relaxation depth improves
retrieval and recovery for normalized
Energy Neurons up to $T=8$ on both
datasets
(Fig.~\ref{fig:mechanism_memory}b,e).

On Omniglot, increasing relaxation depth beyond
$T=8$ moderately reduces retrieval accuracy.
The effect is more pronounced on CIFAR-100,
where increasing $T$ from $8$ to $32$ reduces
the recovery rate of normalized Energy Neurons
from approximately $37\%$ to $22$--$23\%$.

These results show that longer relaxation
does not necessarily improve associative
reconstruction. The state produced by additional relaxation need
not be closer to the original observation.
Excessive relaxation may suppress
instance-specific information preserved
in the corrupted input. At the same time, evaluation becomes more
computationally expensive as relaxation
depth increases
(Fig.~\ref{fig:mechanism_memory}c,f).
Additional relaxation steps can therefore
reduce retrieval performance while increasing
computational cost.

Overall, the results favor moderate memory
partitioning and limited relaxation depth.
Among the evaluated configurations,
$M=16$ and $T=8$ provide a favorable balance
between associative memory performance
and computational cost on both datasets.

\clearpage
\phantomsection
\addcontentsline{toc}{section}{References}

\bibliographystyle{icml2027}
\bibliography{references}

@article{hopfield1982,
  author  = {Hopfield, John J.},
  title   = {Neural Networks and Physical Systems with
             Emergent Collective Computational Abilities},
  journal = {Proceedings of the National Academy of Sciences},
  volume  = {79},
  number  = {8},
  pages   = {2554--2558},
  year    = {1982},
  doi     = {10.1073/pnas.79.8.2554}
}

@incollection{mccloskey1989,
	author    = {McCloskey, Michael and Cohen, Neal J.},
	title     = {Catastrophic Interference in Connectionist
	Networks: The Sequential Learning Problem},
	booktitle = {Psychology of Learning and Motivation},
	volume    = {24},
	pages     = {109--165},
	publisher = {Academic Press},
	year      = {1989},
	doi       = {10.1016/S0079-7421(08)60536-8}
}

@article{parisi2019,
  author  = {Parisi, German I. and Kemker, Ronald and
             Part, Jose L. and Kanan, Christopher and
             Wermter, Stefan},
  title   = {Continual Lifelong Learning with Neural Networks:
             A Review},
  journal = {Neural Networks},
  volume  = {113},
  pages   = {54--71},
  year    = {2019},
  doi     = {10.1016/j.neunet.2019.01.012}
}

@article{broomhead1988,
  author  = {Broomhead, David S. and Lowe, David},
  title   = {Multivariable Functional Interpolation and
             Adaptive Networks},
  journal = {Complex Systems},
  volume  = {2},
  number  = {3},
  pages   = {321--355},
  year    = {1988}
}

@book{hebb1949organization,
  author = {Hebb, Donald O.},
  title = {The Organization of Behavior: A Neuropsychological Theory},
  publisher = {Wiley},
  year = {1949}
}

@article{hopfield1984neurons,
  author = {Hopfield, John J.},
  title = {Neurons with graded response have collective computational properties like those of two-state neurons},
  journal = {Proceedings of the National Academy of Sciences},
  volume = {81}, number = {10}, pages = {3088--3092}, year = {1984},
  doi = {10.1073/pnas.81.10.3088}
}

@inproceedings{ba2016fast,
  author = {Ba, Jimmy and Hinton, Geoffrey E. and Mnih, Volodymyr and Leibo, Joel Z. and Ionescu, Catalin},
  title = {Using Fast Weights to Attend to the Recent Past},
  booktitle = {Advances in Neural Information Processing Systems}, volume = {29}, year = {2016}
}

@inproceedings{miconi2018differentiable,
  author = {Miconi, Thomas and Stanley, Kenneth and Clune, Jeff},
  title = {Differentiable plasticity: Training plastic neural networks with backpropagation},
  booktitle = {Proceedings of the 35th International Conference on Machine Learning},
  series = {Proceedings of Machine Learning Research}, volume = {80}, pages = {3559--3568}, publisher = {PMLR}, year = {2018},
  url = {https://proceedings.mlr.press/v80/miconi18a.html}
}

@article{nowicki2010flexible,
  author = {Nowicki, Dimitri and Siegelmann, Hava},
  title = {Flexible Kernel Memory}, journal = {PLoS ONE},
  volume = {5}, number = {6}, pages = {e10955}, year = {2010},
  doi = {10.1371/journal.pone.0010955}
}

@article{scellier2017equilibrium,
  author = {Scellier, Benjamin and Bengio, Yoshua},
  title = {Equilibrium Propagation: Bridging the Gap between Energy-Based Models and Backpropagation},
  journal = {Frontiers in Computational Neuroscience}, volume = {11}, pages = {24}, year = {2017},
  doi = {10.3389/fncom.2017.00024}
}

@article{scardapane2019kafnets,
	author  = {Scardapane, Simone and
	Van Vaerenbergh, Steven and
	Totaro, Simone and Uncini, Aurelio},
	title   = {{Kafnets}: Kernel-based non-parametric
	activation functions for neural networks},
	journal = {Neural Networks},
	volume  = {110},
	pages   = {19--32},
	year    = {2019},
	doi     = {10.1016/j.neunet.2018.11.002}
}

@inproceedings{bai2019deep,
  author = {Bai, Shaojie and Kolter, J. Zico and Koltun, Vladlen},
  title = {Deep Equilibrium Models},
  booktitle = {Advances in Neural Information Processing Systems}, volume = {32}, year = {2019},
  url = {https://arxiv.org/abs/1909.01377}
}

@article{song2024inferring,
  author = {Song, Yuhang and Millidge, Beren and Salvatori, Tommaso and Lukasiewicz, Thomas and Xu, Zhenghua and Bogacz, Rafal},
  title = {Inferring neural activity before plasticity as a foundation for learning beyond backpropagation},
  journal = {Nature Neuroscience}, volume = {27}, number = {2}, pages = {348--358}, year = {2024},
  doi = {10.1038/s41593-023-01514-1}
}

@article{kirkpatrick2017overcoming,
  author = {Kirkpatrick, James and Pascanu, Razvan and Rabinowitz, Neil and Veness, Joel and Desjardins, Guillaume and Rusu, Andrei A. and Milan, Kieran and Quan, John and Ramalho, Tiago and Grabska-Barwinska, Agnieszka and Hassabis, Demis and Clopath, Claudia and Kumaran, Dharshan and Hadsell, Raia},
  title = {Overcoming catastrophic forgetting in neural networks},
  journal = {Proceedings of the National Academy of Sciences}, volume = {114}, number = {13}, pages = {3521--3526}, year = {2017},
  doi = {10.1073/pnas.1611835114}
}

@inproceedings{rolnick2019experience,
  title     = {Experience Replay for Continual Learning},
  author    = {Rolnick, David and Ahuja, Arun and
               Schwarz, Jonathan and Lillicrap, Timothy and
               Wayne, Gregory},
  booktitle = {Advances in Neural Information
               Processing Systems},
  volume    = {32},
  year      = {2019}
}

@article{rusu2016progressive,
  author = {Rusu, Andrei A. and Rabinowitz, Neil C. and Desjardins, Guillaume and Soyer, Hubert and Kirkpatrick, James and Kavukcuoglu, Koray and Pascanu, Razvan and Hadsell, Raia},
  title = {Progressive Neural Networks}, journal = {arXiv preprint arXiv:1606.04671}, year = {2016},
  url = {https://arxiv.org/abs/1606.04671}
}

@inproceedings{lang1988learning,
	title     = {Learning to Tell Two Spirals Apart},
	author    = {Lang, Kevin J. and Witbrock, Michael J.},
	booktitle = {Proceedings of the 1988 Connectionist
	Models Summer School},
	editor    = {Touretzky, David S. and Hinton, Geoffrey E.
	and Sejnowski, Terrence J.},
	pages     = {52--59},
	year      = {1988},
	publisher = {Morgan Kaufmann}
}

@inproceedings{he2016deep,
  title     = {Deep Residual Learning for Image Recognition},
  author    = {He, Kaiming and Zhang, Xiangyu and
               Ren, Shaoqing and Sun, Jian},
  booktitle = {Proceedings of the IEEE Conference on
               Computer Vision and Pattern Recognition},
  pages     = {770--778},
  year      = {2016}
}

@techreport{krizhevsky2009learning,
  title={Learning Multiple Layers of Features from
         Tiny Images},
  author={Krizhevsky, Alex},
  institution={University of Toronto},
  year={2009}
}

@article{xiao2017fashion,
	title   = {{Fashion-MNIST}: A Novel Image Dataset
	for Benchmarking Machine Learning Algorithms},
	author  = {Xiao, Han and Rasul, Kashif and Vollgraf, Roland},
	journal = {arXiv preprint arXiv:1708.07747},
	year    = {2017}
}

@article{mensink2013distance,
  title   = {Distance-Based Image Classification:
             Generalizing to New Classes at Near-Zero Cost},
  author  = {Mensink, Thomas and Verbeek, Jakob and
             Perronnin, Florent and Csurka, Gabriela},
  journal = {IEEE Transactions on Pattern Analysis
             and Machine Intelligence},
  volume  = {35},
  number  = {11},
  pages   = {2624--2637},
  year    = {2013},
  publisher = {IEEE},
  doi     = {10.1109/TPAMI.2013.83}
}

@inproceedings{buzzega2020dark,
  title     = {Dark Experience for General Continual Learning:
               A Strong, Simple Baseline},
  author    = {Buzzega, Pietro and Boschini, Matteo and
               Porrello, Angelo and Abati, Davide and
               Calderara, Simone},
  booktitle = {Advances in Neural Information
               Processing Systems},
  volume    = {33},
  pages     = {15920--15930},
  year      = {2020}
}

@inproceedings{aljundi2019task,
	title     = {Task-Free Continual Learning},
	author    = {Aljundi, Rahaf and Kelchtermans, Klaas
	and Tuytelaars, Tinne},
	booktitle = {Proceedings of the IEEE/CVF Conference
	on Computer Vision and Pattern Recognition},
	pages     = {11254--11263},
	year      = {2019},
	doi       = {10.1109/CVPR.2019.01151}
}

@inproceedings{chrysakis2023simulating,
	title     = {Simulating Task-Free Continual Learning
	Streams From Existing Datasets},
	author    = {Chrysakis, Aristotelis and Moens,
	Marie-Francine},
	booktitle = {Proceedings of the IEEE/CVF Conference
	on Computer Vision and Pattern Recognition
	Workshops},
	pages     = {2516--2524},
	year      = {2023}
}

@inproceedings{krotov2016dense,
  title={Dense Associative Memory for Pattern Recognition},
  author={Krotov, Dmitry and Hopfield, John J.},
  booktitle={Advances in Neural Information Processing Systems},
  volume={29},
  year={2016}
}

@inproceedings{ramsauer2021hopfield,
	title     = {{Hopfield} Networks is All You Need},
	author    = {Ramsauer, Hubert and
	Sch{\"a}fl, Bernhard and
	Lehner, Johannes and
	Seidl, Philipp and
	Widrich, Michael and
	Adler, Thomas and
	Gruber, Lukas and
	Holzleitner, Markus and
	Kreil, David and
	Kopp, Michael and
	Klambauer, G{\"u}nter and
	Brandstetter, Johannes and
	Hochreiter, Sepp},
	booktitle = {International Conference on Learning
	Representations},
	year      = {2021},
	url       = {https://openreview.net/forum?id=tL89RnzIiCd}
}

@book{kanerva1988sparse,
  title={Sparse Distributed Memory},
  author={Kanerva, Pentti},
  publisher={MIT Press},
  year={1988}
}

@article{carpenter1987massively,
  title={A Massively Parallel Architecture for a
         Self-Organizing Neural Pattern Recognition Machine},
  author={Carpenter, Gail A. and Grossberg, Stephen},
  journal={Computer Vision, Graphics, and Image Processing},
  volume={37},
  number={1},
  pages={54--115},
  year={1987},
  doi={10.1016/S0734-189X(87)80014-2}
}

@article{kohonen1982self,
  title={Self-Organized Formation of Topologically
         Correct Feature Maps},
  author={Kohonen, Teuvo},
  journal={Biological Cybernetics},
  volume={43},
  number={1},
  pages={59--69},
  year={1982},
  doi={10.1007/BF00337288}
}

@inproceedings{fritzke1995growing,
	title     = {A Growing Neural Gas Network Learns Topologies},
	author    = {Fritzke, Bernd},
	booktitle = {Advances in Neural Information Processing Systems},
	editor    = {Tesauro, Gerald and Touretzky, David S.
	and Leen, Todd K.},
	volume    = {7},
	pages     = {625--632},
	publisher = {MIT Press},
	year      = {1995}
}

@article{graves2014neural,
  title={Neural Turing Machines},
  author={Graves, Alex and Wayne, Greg and Danihelka, Ivo},
  journal={arXiv preprint arXiv:1410.5401},
  year={2014}
}

@article{graves2016hybrid,
	title   = {Hybrid Computing Using a Neural Network
	with Dynamic External Memory},
	author  = {Graves, Alex and
	Wayne, Greg and
	Reynolds, Malcolm and
	Harley, Tim and
	Danihelka, Ivo and
	Grabska-Barwi{\'n}ska, Agnieszka and
	G{\'o}mez Colmenarejo, Sergio and
	Grefenstette, Edward and
	Ramalho, Tiago and
	Agapiou, John and
	Puigdom{\`e}nech Badia, Adri{\`a} and
	Hermann, Karl Moritz and
	Zwols, Yori and
	Ostrovski, Georg and
	Cain, Adam and
	King, Helen and
	Summerfield, Christopher and
	Blunsom, Phil and
	Kavukcuoglu, Koray and
	Hassabis, Demis},
	journal = {Nature},
	volume  = {538},
	number  = {7626},
	pages   = {471--476},
	year    = {2016},
	doi     = {10.1038/nature20101}
}

@article{lake2015human,
  title   = {Human-level concept learning through
             probabilistic program induction},
  author  = {Lake, Brenden M. and
             Salakhutdinov, Ruslan and
             Tenenbaum, Joshua B.},
  journal = {Science},
  volume  = {350},
  number  = {6266},
  pages   = {1332--1338},
  year    = {2015},
  doi     = {10.1126/science.aab3050}
}

@article{cover1967nearest,
  title={Nearest Neighbor Pattern Classification},
  author={Cover, Thomas M. and Hart, Peter E.},
  journal={IEEE Transactions on Information Theory},
  volume={13},
  number={1},
  pages={21--27},
  year={1967},
  doi={10.1109/TIT.1967.1053964}
}

@article{dudani1976distance,
  title={The Distance-Weighted k-Nearest-Neighbor Rule},
  author={Dudani, Sahibsingh A.},
  journal={IEEE Transactions on Systems, Man, and Cybernetics},
  volume={SMC-6},
  number={4},
  pages={325--327},
  year={1976},
  doi={10.1109/TSMC.1976.5408784}
}

@article{vitter1985random,
  title={Random Sampling with a Reservoir},
  author={Vitter, Jeffrey S.},
  journal={ACM Transactions on Mathematical Software},
  volume={11},
  number={1},
  pages={37--57},
  year={1985},
  doi={10.1145/3147.3165}
}

@article{moody1989fast,
  title={Fast Learning in Networks of Locally-Tuned
         Processing Units},
  author={Moody, John and Darken, Christian J.},
  journal={Neural Computation},
  volume={1},
  number={2},
  pages={281--294},
  year={1989},
  doi={10.1162/neco.1989.1.2.281}
}

@inproceedings{vincent2008extracting,
  title={Extracting and Composing Robust Features
         with Denoising Autoencoders},
  author={Vincent, Pascal and Larochelle, Hugo
          and Bengio, Yoshua and Manzagol,
          Pierre-Antoine},
  booktitle={Proceedings of the 25th International
             Conference on Machine Learning},
  pages={1096--1103},
  year={2008},
  doi={10.1145/1390156.1390294}
}

@article{platt1991resource,
  title   = {A Resource-Allocating Network for Function
             Interpolation},
  author  = {Platt, John},
  journal = {Neural Computation},
  volume  = {3},
  number  = {2},
  pages   = {213--225},
  year    = {1991},
  doi     = {10.1162/neco.1991.3.2.213}
}

@article{fukunaga1975estimation,
  title   = {The Estimation of the Gradient of a Density
             Function, with Applications in Pattern
             Recognition},
  author  = {Fukunaga, Keinosuke and Hostetler, Larry D.},
  journal = {IEEE Transactions on Information Theory},
  volume  = {21},
  number  = {1},
  pages   = {32--40},
  year    = {1975},
  doi     = {10.1109/TIT.1975.1055330}
}

@article{comaniciu2002mean,
  title   = {Mean Shift: A Robust Approach Toward
             Feature Space Analysis},
  author  = {Comaniciu, Dorin and Meer, Peter},
  journal = {IEEE Transactions on Pattern Analysis
             and Machine Intelligence},
  volume  = {24},
  number  = {5},
  pages   = {603--619},
  year    = {2002},
  doi     = {10.1109/34.1000236}
}

@article{nadaraya1964estimating,
  title   = {On Estimating Regression},
  author  = {Nadaraya, E. A.},
  journal = {Theory of Probability and Its Applications},
  volume  = {9},
  number  = {1},
  pages   = {141--142},
  year    = {1964},
  doi     = {10.1137/1109020}
}

@article{watson1964smooth,
  title   = {Smooth Regression Analysis},
  author  = {Watson, Geoffrey S.},
  journal = {Sankhy{\=a}: The Indian Journal of Statistics,
             Series A},
  volume  = {26},
  number  = {4},
  pages   = {359--372},
  year    = {1964}
}

@article{nowicki2013modeling,
	title={Modeling Reconsolidation in Kernel Associative Memory},
	author={Nowicki, Dimitri and Verga, Patrick and Siegelmann, Hava},
	journal={PLOS ONE},
	volume={8},
	number={8},
	pages={e68189},
	year={2013},
	doi={10.1371/journal.pone.0068189}
}

@book{beck2017first,
	title     = {First-Order Methods in Optimization},
	author    = {Beck, Amir},
	year      = {2017},
	publisher = {SIAM},
	doi       = {10.1137/1.9781611974997}
}

@article{carreira2000mode,
	title   = {Mode-Finding for Mixtures of {Gaussian}
	Distributions},
	author  = {Carreira-Perpi{\~n}{\'a}n, Miguel {\'A}.},
	journal = {IEEE Transactions on Pattern Analysis
	and Machine Intelligence},
	volume  = {22},
	number  = {11},
	pages   = {1318--1323},
	year    = {2000},
	doi     = {10.1109/34.888716}
}

@article{carreira2007gaussian,
	title   = {{Gaussian} Mean-Shift Is an {EM} Algorithm},
	author  = {Carreira-Perpi{\~n}{\'a}n, Miguel {\'A}.},
	journal = {IEEE Transactions on Pattern Analysis
	and Machine Intelligence},
	volume  = {29},
	number  = {5},
	pages   = {767--776},
	year    = {2007},
	doi     = {10.1109/TPAMI.2007.1057}
}

@article{virtanen2020scipy,
	title   = {{SciPy} 1.0: Fundamental Algorithms for
	Scientific Computing in {Python}},
	author  = {Virtanen, Pauli and Gommers, Ralf and
	Oliphant, Travis E. and others},
	journal = {Nature Methods},
	volume  = {17},
	pages   = {261--272},
	year    = {2020},
	doi     = {10.1038/s41592-019-0686-2}
}

@article{oja1982simplified,
	author  = {Oja, Erkki},
	title   = {A Simplified Neuron Model as a
	Principal Component Analyzer},
	journal = {Journal of Mathematical Biology},
	volume  = {15},
	number  = {3},
	pages   = {267--273},
	year    = {1982},
	doi     = {10.1007/BF00275687}
}

@inproceedings{carreiraperpinan2003number,
	title     = {On the Number of Modes of a
	{Gaussian} Mixture},
	author    = {Carreira-Perpi{\~n}{\'a}n, Miguel {\'A}.
	and Williams, Christopher K. I.},
	booktitle = {Scale Space Methods in Computer Vision},
	series    = {Lecture Notes in Computer Science},
	volume    = {2695},
	pages     = {625--640},
	year      = {2003},
	publisher = {Springer},
	doi       = {10.1007/3-540-44935-3_44}
}

@book{vershynin2018high,
	author    = {Vershynin, Roman},
	title     = {High-Dimensional Probability:
	An Introduction with Applications
	in Data Science},
	publisher = {Cambridge University Press},
	series    = {Cambridge Series in Statistical and
	Probabilistic Mathematics},
	volume    = {47},
	year      = {2018},
	doi       = {10.1017/9781108231596}
}

@inproceedings{deng2009imagenet,
	title     = {{ImageNet}: A Large-Scale Hierarchical
	Image Database},
	author    = {Deng, Jia and Dong, Wei and Socher, Richard
	and Li, Li-Jia and Li, Kai and Li, Fei-Fei},
	booktitle = {IEEE Conference on Computer Vision
	and Pattern Recognition},
	pages     = {248--255},
	year      = {2009},
	doi       = {10.1109/CVPR.2009.5206848}
}

@book{bishop1995neural,
	title={Neural Networks for Pattern Recognition},
	author={Bishop, Christopher M.},
	publisher={Oxford University Press},
	year={1995}
}

@article{hinton2006reducing,
	title={Reducing the dimensionality of data
	with neural networks},
	author={Hinton, Geoffrey E. and
	Salakhutdinov, Ruslan R.},
	journal={Science},
	volume={313},
	number={5786},
	pages={504--507},
	year={2006},
	doi={10.1126/science.1127647}
}

@inproceedings{yu2020semantic,
	title     = {Semantic Drift Compensation for
	Class-Incremental Learning},
	author    = {Yu, Lu and Twardowski, Bart{\l}omiej and
	Liu, Xialei and Herranz, Luis and
	Wang, Kai and Cheng, Yongmei and
	Jui, Shangling and van de Weijer, Joost},
	booktitle = {Proceedings of the IEEE/CVF Conference
	on Computer Vision and Pattern Recognition},
	pages     = {6982--6991},
	year      = {2020},
	doi       = {10.1109/CVPR42600.2020.00701}
}

@article{ba2016layer,
	title   = {Layer Normalization},
	author  = {Ba, Jimmy Lei and Kiros, Jamie Ryan
	and Hinton, Geoffrey E.},
	journal = {arXiv preprint arXiv:1607.06450},
	year    = {2016}
}

@inproceedings{kingma2015adam,
	title     = {Adam: A Method for Stochastic Optimization},
	author    = {Kingma, Diederik P. and Ba, Jimmy},
	booktitle = {International Conference on Learning
	Representations},
	year      = {2015}
}

@article{byrd1995limited,
	author  = {Byrd, Richard H. and Lu, Peihuang
	and Nocedal, Jorge and Zhu, Ciyou},
	title   = {A Limited Memory Algorithm for
	Bound Constrained Optimization},
	journal = {SIAM Journal on Scientific Computing},
	volume  = {16},
	number  = {5},
	pages   = {1190--1208},
	year    = {1995},
	doi     = {10.1137/0916069}
}

\clearpage
\phantomsection
\addcontentsline{toc}{section}{AI Disclosure Statement}
\section*{AI Disclosure Statement}

GPT-6.2 (OpenAI) was used to assist with manuscript
polishing and code development. The author takes full
responsibility for all aspects of this work.

\section*{Code Availability}
The source code used in this work is available at
\url{https://github.com/maksimkazanskii/energy_neurons}.
The repository does not include experimental data.

\clearpage
\onecolumn

\setcounter{tocdepth}{2}
\renewcommand{\contentsname}{Table of Contents}
{
	\hypersetup{linkcolor=black}
	\phantomsection
	\addcontentsline{toc}{section}{Table of Contents}
	\tableofcontents
}

\end{document}